%% file: main.tex
\documentclass[10pt,twocolumn,letterpaper]{article}

\usepackage[pagenumbers]{lads}

\input{preamble}

\definecolor{linkblue}{rgb}{0.21,0.49,0.74}
\usepackage[pagebackref,breaklinks,colorlinks,allcolors=linkblue]{hyperref}

\title{\Dataset: A low-SNR Sonar Video Counting Dataset \\ with Weak Inverse-Sampled Labels}

\author{
Suzanne Stathatos$^{1}$\thanks{Corresponding author: {\tt sstathat@caltech.edu}} \enspace
Michael Hobley$^{1}$ \enspace
Henry Gaston$^{1}$ \enspace
Erik Young$^{2}$ \enspace
Sara Beery$^{3}$ \enspace
Pietro Perona$^{1}$\\[0.4em]
$^{1}$Caltech \quad
$^{2}$Skagit Fisheries Enhancement Group \quad
$^{3}$MIT
}

\begin{document}

\maketitle

\begin{abstract}
    Computer vision systems struggle with learning to count moving objects in low-SNR video, while humans can do so with just a few training examples.
    To foster research in this area, we introduce the \textbf{LA}rge long-video \textbf{D}ataset for counting in \textbf{S}onar (\Dataset), which includes a full-season salmon run on the Kenai River recorded over 3 months from 5 sonar sensors. 
    It contains 3{,}622 annotated hours with 440k unique fish. 
    The dataset embodies an important real-world application presenting three challenges. First, the video is low-SNR, typical of sonar and night video. 
    Second, the appearance of the objects (fish) and the background change over the course of the season. 
    Third, the expert annotations are points, not bounding boxes, and in a fifth of the clips the annotators marked only the first $F$ fish and left the rest of the clip uncounted.
    For these clips, the only count information is the time taken to reach the $F$-th fish. We introduce a new kind of learning from time-to-$F$ inverse-sampled count labels.
    We train a counter on these labels that outperforms others trained on stronger point and bounding-box annotations.
    \Dataset enables novel research on weak-to-dense supervision, interval-valued count learning, and generalization in long-form, low-SNR video.
    The dataset is available \href{https://doi.org/10.22002/6882v-g5r61}{here}. The code is \href{https://github.com/suzanne-stathatos/LADS}{here}.
    The project website is \href{https://suzanne-stathatos.github.io/LADS}{here}.
\end{abstract}

\section{Introduction}
\label{sec:intro}

Counting in noisy video is a challenging problem with many monitoring applications, from ecology and fish farming to transportation safety, microscopy, and surveillance.
Humans track and count objects in low-SNR video with ease, while computer vision algorithms struggle \cite{timeblindness2026,motionbench,ilic2022afd}.
Existing benchmarks expose this gap, but they do not reflect how such video is recorded and used.
Most are synthetic, and the real ones are built from curated clips in which the objects to count are always present.
A camera left running records hours with nothing to count and bursts denser than any curated clip.
A deployed counter must handle both.

\begin{figure}[t]
  \centering
  \includegraphics[width=\linewidth]{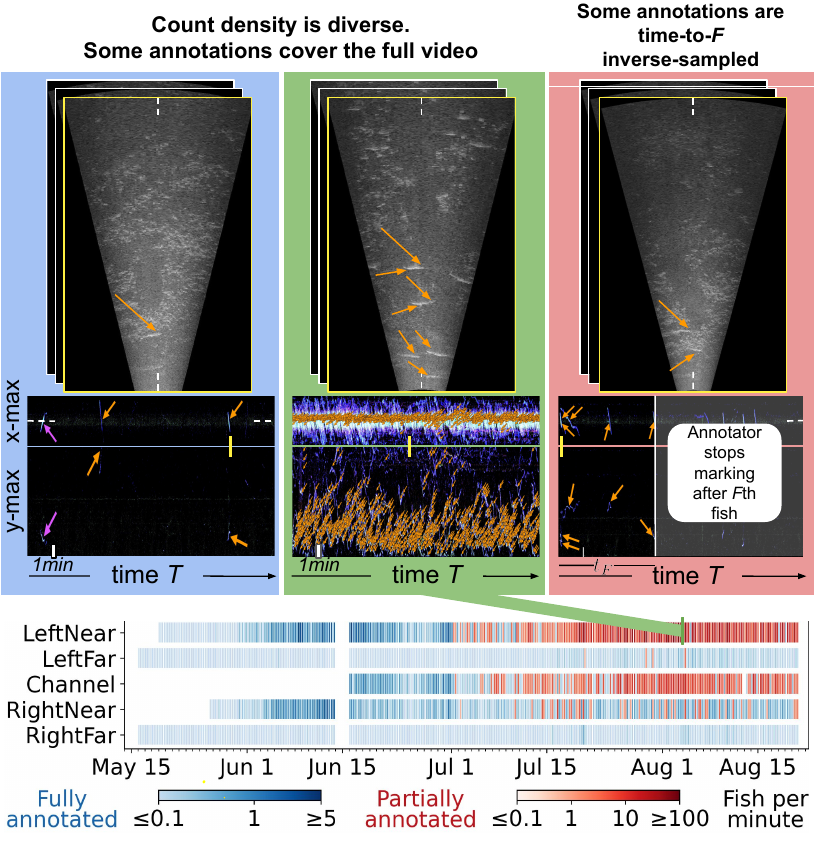}
  \caption{\textbf{\Dataset, a low-SNR counting dataset, includes counts over a full season of sonar video (\cref{sec:dataset}).}
  (Top) Each frame presents a cross-river view, where the sensor is located on the river bank and points toward the middle of the river (\cref{fig:sonar_setup}). 
  (Bottom) \Dataset includes temporal diversity to capture changes in fish density and river background over the season.
  Fish are marked with point annotations by an arrow (\textcolor{figoneup}{upstream} and \textcolor{figonedown}{downstream}).
  The \textcolor{figoneframe}{yellow} border around each frame and the \textcolor{figoneframe}{yellow} tick on each xt-max and yt-max image mark the time of the frame shown.
  Only a subset of dense videos are fully annotated by a second annotator (\textcolor{figonefull}{green}, \cref{sec:scs}).
  Partially annotated dense videos (\textcolor{figonepartial}{red}, \cref{sec:fcap}) are labeled with a time-to-$F$ inverse sampling approach (\cref{sec:fcap-correction}).
  As input to our baseline counter (\cref{sec:methods}), we pre-process the video by aggregating all x positions over time (xt-max) and 
  aggregating all y positions over time (yt-max). In sonar video, the predominant signal is in the temporal dimension \cite{vanbrunt2024echogram,tardis},
  and this representation is meant to exaggerate that.}
  \label{fig:season_density_background}
\end{figure}

Curated benchmarks are also densely labeled.
Detect-then-track counters train on boxes around every object in every frame\cite{kay2022cfc,cfc26}.
Yet practitioners need the \underline{count}, which costs one number per clip or one click per object.
Many monitoring programs already have this data.
DISCount \cite{perez2024discount} argues that human effort may be better spent on estimating the scientific 
outcome directly (counts) than on more detailed annotations to improve a detector.
We take the same view of training labels.
We find that, within a season, a counter trained on weak counts at scale is as effective as one trained on bounding boxes from a separate season (\cref{sec:results}).

Sonar video of migrating fish is uncurated and comes with expert points/counts instead of boxes. 
We use it to introduce our real-world low-SNR counting benchmark.
Fisheries across the Pacific Northwest deploy sonar to estimate the number of salmon swimming up- and downstream for environmental monitoring.
The sonar records over roughly 3 months (\cref{fig:fcap-daily-by-camera}), and trained technicians annotate counts of passing fish (\cref{sec:dataset}).
Existing counting models train over curated clips with known object presence.
We encourage learning from uncurated video.

We introduce the LArge long-video Dataset for counting in Sonar (\Dataset), a dataset and benchmark for 
counting in real low-SNR video. 
It includes 95 continuous recording days, over which time both the background (the riverbed) and the objects (fish densities and morphologies) shift. 
\Dataset has labels from multiple annotators. 
We calculate human-to-human count variability to understand target performance for our model -- what level of error would mimic another human annotator? 
We also analyze the tradeoff between less data with stronger annotations vs. more data with weaker annotations (boxes $>$ points $>$ counts $>$ intervals, \cref{fig:count_targets}).
We also introduce \Method, a count model that reads fish passage across a center line from spatiotemporal images using clip-level counts as labels.

\noindent Our main contributions are:
\begin{enumerate}
    \item \textbf{A large, realistic animal-counting video dataset and benchmark}, including over 440k crossing instances in 22{,}534 low-SNR sonar videos (\cref{sec:dataset}). 
    It is the first sonar dataset that spans a full season and is 100x more frames than any previous sonar dataset. 
    \Dataset is weakly annotated by field experts using inverse sampling after a fixed count (\cref{sec:fcap}, \cref{sec:fcap-correction}) 
    and includes fully sampled line-of-interest counts from a second expert on 7.8\% of the data (\cref{sec:scs}).
    \item \textbf{\Method, a baseline counting method} trained from weak counts and evaluated against existing video-counting baselines (\cref{sec:crosscount}). 
    Trained on weak counts alone, \Method has a per-clip nMAE of $0.28\pm0.02$, compared to human-to-human annotator variability of 0.14.
\end{enumerate}

\section{Related Work}
\label{sec:related}

\noindent\textbf{Counting Benchmarks.}
Counting benchmarks span crowds \cite{idrees2013ucfcc,zhang2015crossscene,sindagi2020jhu,wang2020nwpu}, traffic \cite{guerrero2015trancos}, drones \cite{wen2021dronecrowd}, class-agnostic counting \cite{ranjan2021fsc147,hobley2023learning}, underwater scenes \cite{sun2023ioc}, and more. 
Most score each image or frame with MAE or MSE. 
Video benchmarks \cite{sensecrowd,crohd} add time.
Pedestrian counting work has done line-of-interest counting from temporal slices \cite{ma2013crossing}, from space-time imagery, or from density maps \cite{zhao2016crossing}.
Clips are scored independently and objects are almost always present.
Existing benchmarks do not reveal two errors that matter in continuous monitoring, namely false counts in empty videos and small per-clip biases that add up to a wrong total.
\Dataset measures both.

\noindent \textbf{Sonar (Fish) Counting.}
CFC22 \cite{kay2022cfc} introduced sonar fish counting as multi-object tracking and counting. 
A box detector is trained and a tracker links detections into tracks. They count which tracks crossed the center-line and keep track of their direction (\ie upstream or downstream).
CFC26 \cite{cfc26} extended it to eleven sites on nine rivers, tested generalization to new rivers, and added a count metric, nMANE, that separates the magnitude of undercounting from overcounting.
These datasets consist of short, curated clips from a short window of the season.
\Dataset instead contains every 10-minute clip of a full season on one river.
Deployment requires counting across months of uncurated video, and \Dataset is the first benchmark to test this.

Existing works count from temporal representations of sonar. 
Van Brunt \cite{vanbrunt2024echogram} collapses each clip into a single range-time ($yt$) image (echogram), 
and regresses an upstream and a downstream count per 200-frame window.
TaRDIS \cite{tardis} segments fish passages in an echogram.
TaRDIS and the detect-then-track methods of CFC22 and CFC26 need box annotations with track IDs.
(\textit{Note on contribution difference: 
Unlike \cite{tardis}, which proposes a method trained on box and track annotations from curated clips, this work contributes a dataset of uncurated video, with no box or track annotations, and a model that learns from clip-level counts alone.
})

\noindent \textbf{VLM Zero-Shot Counting.}
Many class-agnostic counters count zero-shot based on a prompt. This prompt may be
a few visual exemplars \cite{ranjan2021fsc147}, a text phrase, or both \cite{countgd}.
We baseline \Dataset with zero-shot detect-then-track counters CountVid \cite{countvid}, SAM3 \cite{sam3}, and CountGD \cite{countgd} with a tracker \cite{bytetrack}.
CountGD \cite{countgd} detects zero-shot.
CountVid extends CountGD to video: per-frame detections become SAM2 \cite{sam2} masks that are propagated through the clip and merged into tracks, which are counted.
SAM3 is a text-promptable segmenter-and-tracker. We fine-tune its detector head on sonar boxes of a past season.
\Dataset tests whether VLMs can use text or exemplars to describe a fish in sonar.

\noindent \textbf{Signal in Motion.}
A fish in sonar has no color, texture, or pose; it is seen mainly through its motion, a low-SNR regime shared by cell and medical video \cite{ctc,visem}.
Motion-only perception is hard for current models. 
When appearance is removed \cite{ilic2022afd} or the signal lives only in time \cite{timeblindness2026}, humans perform well, while zero-shot models fail \cite{motionbench}.
\Dataset is a real-world dataset and benchmark for this regime at a larger scale than existing low-SNR video datasets.

\noindent \textbf{Annotator Variability.}
Counting labels are noisy.
The noise of dot annotations has been modeled in crowd counting \cite{wan2020noisy}.
Label errors can change benchmark conclusions \cite{recht2019imagenet,northcutt2021pervasive}. 
Expert sonar counts vary between reviewers \cite{holmes2006didson,petreman2014observer}, yet most benchmarks treat a single annotation as ground truth.
We report the gap between two human annotators (\cref{sec:annotation}). This is our goal for model counting accuracy.
A counter should be as good as a second annotator.

\noindent \textbf{Imperfect Labels.}
Deep networks are resilient to random label noise when trained on large datasets \cite{rolnick2017massive,mahajan2018limits}.
Work in classification uses losses and sample-selection strategies to correct label noise \cite{natarajan2013noisy,patrini2017loss,han2018coteaching,song2023survey}.
In counting and detection, work has also studied label noise. Dots are displaced or dropped \cite{wan2020noisy,khan2023imperfect,dai2023crosshead}, 
only part of an image is annotated \cite{xu2021partial}, or unlabeled objects are considered background \cite{wu2019softsampling,niitani2019sparse}.
\Dataset's labels are imperfect in a different way.
One annotator intentionally under-samples dense clips, marking only the first 5 crossing fish.
We propose inverse sampling to count these dense clips (\cref{sec:fcap-correction}).

\section{The \Dataset Dataset and Benchmark}
\label{sec:dataset}

Most fish agencies manually count salmon in sonar. On the Kenai, an ADFG technician reviews ten minutes of sonar video per camera per hour and marks each fish that crosses the sonar centerline with its direction and length.
Computer vision counters automate this step, either by detect-then-track \cite{kay2022cfc,cfc26} or by predicting a count for the whole clip.
Existing sonar datasets and benchmarks, though, include short clips cut around fish from a few sampled days (\cref{fig:cfc22_vs_cfc26_vs_lad}).
A real season has quiet days with a few fish and busy days with hundreds in minutes. Moreover, aggregate counts over time matter.
No prior sonar dataset can test whether a counter's totals are right at the seasonal scale, and with one annotator per clip, none can say how much two humans would disagree.
\Dataset closes both gaps. It has every clip of a season with the agency's expert counts, and a subset counted again by a second annotator, so model error can be judged against annotator disagreement (\cref{sec:annotation}). Its splits and metrics score counters over weeks, months, the full season, and across years (\cref{sec:splits}).

\subsection{Dataset scale}
\label{sec:scale}

\Dataset is every clip of the 2021 Kenai run: 22{,}534 ten-minute ARIS clips from five cameras on 95 of the 97 days of the season.
We have annotations for 22{,}519 (99.9\%) of clips, 3{,}622 hours of video, 109.4M frames, and 7.5~TB of raw footage (\cref{tab:datasets}, Supp.~\cref{fig:data_overview}).
In contrast, the Kenai data in CFC26 spans 13.9 hours over 18 days \cite{cfc26}. 
\Dataset has $83\times$ the annotated hours and $5.2\times$ the clips of all of CFC26 (\cref{tab:datasets}).
Because CFC22 and CFC26 recorded the same site and cameras in 2018, their labels and models can be tested on a different year.
\textbf{\Dataset trades per-fish boxes for scale}. It has weak point/count annotations (sometimes imperfect, \cref{sec:fcap}) on every clip, plus exhaustive point annotations on a clip subset (\cref{sec:scs}).

\providecommand{\ken}[1]{\textcolor{green!45!black}{#1}}%
\begin{table}[t]
\centering
\small
\caption{\textbf{\Dataset has more data with more weak supervision for low-SNR counting than the CFC datasets.}
The full season has $5.3\times$ more weakly annotated fish and a drifting background. 
Black values cover all rivers and \ken{green} the Kenai only (all\,/\,\ken{Kenai}).
Fully annotated clips have CVe clicks (\cref{sec:scs}) or an exact ADFG count for the whole clip.
Partially annotated dense clips are ADFG $F$-cap clips (\cref{sec:fcap}). 
Double-annotated clips have both CVe and ADFG annotations.}
\label{tab:datasets}
\setlength{\tabcolsep}{1.5pt}
\begin{tabular}{@{}lrrr@{}}
\toprule
 & CFC22\cite{kay2022cfc} & CFC26\cite{cfc26} & \Dataset (ours) \\
\midrule
Rivers (All)            & 3        & 9                  & 1 \\
\rlap{\# Sensors (All)}       & 7        & 13                 & 5 \\
Year (\ken{Kenai})       & \ken{2018}     & \ken{2018}               & \ken{2021} \\
\rlap{Unique days (\ken{Kenai})} & \ken{18} & \ken{18} & \ken{95}\\
Clips             & 1{,}567\,/\,\ken{1{,}272} & 4{,}363\,/\,\ken{1{,}419}            & 22{,}534 \\
Hours              & 17.07\,/\,\ken{12.94} & 43.66\,/\,\ken{13.93} & 3{,}623 \\
Frames            & 527{,}215\,/\,\ken{406{,}322} & 1{,}140{,}587\,/\,\ken{434{,}594} & 109{,}415{,}728 \\
\midrule
\multicolumn{4}{@{}l}{\emph{Clips}} \\
All              & 1{,}567  & 4{,}363            & 22{,}534 \\
\rlap{Fully annotated} & 1{,}567  & 4{,}363            & 18{,}011 \\
\rlap{Partially annotated dense} & 0     & 0                  & 4{,}508 \\
\rlap{Double-annotated} & 0 & 0 & 1{,}744\\
\midrule
\multicolumn{4}{@{}l}{\emph{Annotation}} \\
\rlap{Unique fish tracks (All)} & 8{,}252  & 14{,}072           & 74{,}882 \\
\rlap{MOT boxes (All)}       & 515{,}933 & 1{,}007{,}877 & -- \\
\rlap{ADFG pt. anns} & -- & -- & 55{,}003\\
CVe pt. anns & -- & -- & 27{,}661\\

\bottomrule
\end{tabular}
\end{table}

\subsection{Physical setup}

Sonar is used by the Alaska Department of Fish and Game (ADFG) on the Kenai River. Alaska accounts for 45\% of the world's wild salmon harvest \cite{mckinley2024ues}.
Five sonar (ARIS) sensors at River Mile 13.7 cover the two banks and a side channel (Supp.~\cref{fig:sonar_setup}): LeftNear (LN), LeftFar (LO), RightNear (RN), RightFar (RO), and Channel (CH).

\subsection{Two annotation procedures}
\label{sec:annotation}

Nearly all videos in \Dataset have one authoritative expert annotation (\textbf{ADFG}).
A subset, stratified by count and week, has a second point annotation (\textbf{CVe}, from a computer-vision expert).
Two different annotators reviewed these clips.
CVe labels every clip in full, while ADFG labels sparse clips in full and dense clips only partially (\cref{fig:fcap-correction-effect}a).
The annotators largely agree per clip on fully annotated clips (\cref{fig:fcap-correction-effect}c-Left), yet differ on dense clips late in the season (\cref{fig:fcap-correction-effect}b).
Both are $x,y,t$ clicks, where and when a fish (roughly) crossed. 
ADFG also records lengths $\ell$.

\subsubsection{Expert (ADFG) annotation and $F$-cap clips.}
\label{sec:expert_fce_tracks}
\label{sec:fcap}
ADFG marks each fish that crosses the sonar centerline (Supp.~\cref{fig:cross-protocol}).
During peak season, when clips contain hundreds of fish, ADFG annotators deliberately undercount.
According to the ADFG protocol~\cite{riverplan}, annotators stop marking ``small'' ($<75$\,cm) fish after the first $F$ crossing fish. 
They keep marking larger ($\geq75$cm) fish throughout.

This caps workload but biases peak-season clips \cite{barry2015gvfc}. 
ADFG experts knowingly undercount small fish.
4{,}767 videos (21\%) have this $F$-cap. We call them \underline{$F$-cap clips}.

\subsubsection{Additional CVe annotations.}
\label{sec:scs}
CVe is a second set of $x,y,t$ annotations on a subset of clips.
We collect this second set to \textbf{(1)} measure annotator disagreement (\cref{sec:annot-effects}), 
\textbf{(2)} model fish crossings for time-to-$F$ inverse sampling (\cref{sec:fcap-correction}),
\textbf{(3)} build a test set on fully annotated points/counts (\cref{sec:splits}), and
\textbf{(4)} analyze how these annotations affect model performance (\cref{sec:all_results}).

CVe annotations cover 7.8\% of the data (1{,}752 clips).
1{,}744 have corresponding ADFG annotations, and 259 are $F$-cap clips. 
We sampled by count and week.
We have 14 one-week bins indexed from the beginning of the season crossed with five count buckets ($n$=0; 1-2; 3-10; 11-30; 31+).
Details on clip sampling and coverage on the full dataset are in Supp.~\cref{sec:scs_supp,tab:count_samples,fig:sampling}.

The CVe annotator clicks every center-line-crossing fish over roughly 40cm.
A legend indicates length in camera, though no length is recorded.
There is no $F$-cap, and no rule for when a fish is clicked so long as it crosses.
On clips with many fish, clicks may come in bursts (Supp.~\cref{sec:annot-effects_supp}).

\subsubsection{Effects of annotation differences}
\label{sec:annot-effects}
\noindent\textbf{CVe clicks run, on average, 2.3 seconds ahead of ADFG.}
On the 1{,}485 paired clips that did not hit the $F$-cap, we match CVe clicks to ADFG clicks one-to-one by Hungarian assignment on $|\Delta t|$, allowing only same-direction pairs within $\pm$10~s (Supp.~\cref{fig:hungarian}).
This pairs 86\% of the ADFG clicks and 64\% of the CVe clicks.
The CVe click comes before its matched ADFG click by 2.32 seconds on average and comes first in 80\% of pairs, largely because of CVe's burst protocol (Supp.~\cref{sec:annot-effects_supp}).

\noindent\textbf{Annotator agreement on non-$F$-cap clips.}
Fully annotated clips annotated by ADFG and CVe (blue in \cref{fig:fcap-correction-effect}(c)) have $R^2 = 0.960$. With CVe as ground truth, nMAE ($\frac{\sum|\text{ADFG} - \text{CVe}|}{\sum\text{CVe}}$) is 0.14, nMNE is $-0.05$, and nMANE is $-0.09$ (\cref{sec:methods-metrics}).
71\% of clip counts match exactly and 92\% are within two fish (Supp.~\cref{fig:annot-agreement-by-count}).

\subsection{\Correction: Time-to-$F$ Inverse Sampling}
\label{sec:fcap-correction}
The 4,767 $F$-cap clips include the densest part of the season (\cref{sec:fcap}). 
We want our counting models to capture that density.
To train on these clips, we need a count label.

The number of fish in $F$-cap clips, disregarding fish over 75cm, is fixed at $F{=}5$. 
The time of the $F$-th mark ($t_F$) indicates how long $F$ fish took to cross the river.
Time-to-$F$ inverse sampling turns that time into a count.
We need a statistical model for how fish cross to extrapolate the fish count to the unmarked part of each clip. 
To build it, we test whether fish cross independently (Poisson) or in groups.

\noindent\textbf{Fish arrive in groups; roughly 76\% have a cluster-mate.}
Under independent arrivals, crossing times within a clip would be uniform.
We run a Kolmogorov--Smirnov (KS) test \cite{massey1951kolmogorov} (SciPy's \texttt{kstest} \cite{virtanen2020scipy}, on crossing times scaled by clip length) 
to test for uniformity. 
CVe clips with at least 5 fish are tested.
The test rejects uniformity on 41\% (Supp. \cref{fig:uniformity}) of clips.
Across all CVe clicks, 73\% of fish have another fish within 2 seconds.
Crossings cluster.

We model crossings with a geometric cluster model \cite{neyman1958statistical} (Supp. \cref{eq:pi}).
We model group centers as falling uniformly over a clip. 
Each group holds a geometric number of fish.
Each fish crosses as a Gaussian offset from its center.
The offset spread ($\sigma$) comes from measuring how often two clicks in a clip fall $\tau$ seconds apart, relative to independent arrivals.
We estimate this $\sigma$ using a least-squares fit (Supp. \cref{sec:stats_supp}).
On non-$F$-cap clips, the fit gives $\sigma=2.6$s from ADFG marks and 2.4s from CVe clicks, so the annotators agree. 
Including $F$-cap clips, CVe clicks give $\sigma=3.25$s.

Then, we find the fraction of fish that cross with at least one group-mate, $\pi$. 
$\pi=0$ indicates fish cross independently, and $\pi=1$ indicates that no fish crosses alone.
We fit $\pi$ by grid search (step 0.05) on the 899 CVe-annotated clips with at least two fish.
For each $\pi$ we simulate every clip and compare the simulated and observed fraction of fish with a neighbor within $w$ seconds, for $w\in\{2,3,5,7,10\}$.
$\pi{=}0.76$ minimizes the summed error (Supp.~\cref{fig:pi-variation}).

\noindent\textbf{\Correction: time-to-$F$ inverse sampling by simulation.}
Each $F$-cap clip needs a count and a confidence interval.
Each clip gives us two numbers, its length $T$ and the time $t_F$ of the $F$-th mark.
Its rate $\lambda$ is unknown, but $t_F$ is informative. 
An early $t_F$ means a high rate.
\Correction works in two steps.

\textit{Step 1, find the clip cross-rate.}
We generate 13M synthetic clips at 130 fish cross-rates $\lambda$ (log-spaced in [0.001, 10] fish per second) (Supp.~\cref{eq:pi}).
The rates of synthetic clips with the $F$-th fish at $t_F$ are samples from
\begin{equation}
  p(\lambda \mid t_F) \;\propto\; p(t_F \mid \lambda)\, p(\lambda),
  \label{eq:rate-posterior}
\end{equation}
where $p(\lambda)$ is uniform in $\log\lambda$ over the 130 rates.

\textit{Step 2, fill the tail.}
The ADFG annotator did not count small fish in the last $T - t_F$ seconds. We disregard large fish annotated after $t_F$ seconds.
For each kept $\lambda$, we simulate those $T - t_F$ seconds with the geometric cluster model and count the fish, $N_{\text{tail}}$.
This gives one possible clip total,
\begin{equation}
\begin{aligned}
  N &= F + N_{\text{tail}}, \qquad N_{\text{tail}} = \sum_{i=1}^{C} K_i,\\
  C &\sim \text{Poisson}\big(\kappa\,(T - t_F)\big), \quad K_i \sim \text{Geom}(1-q).
\end{aligned}
  \label{eq:tailfill-total}
\end{equation}
$C$ is the number of groups in the tail and $K_i$ is the size of group $i$.
Groups arrive at rate $\kappa = \lambda(1-q)$, so fish arrive at rate $\lambda$, and $q$ follows from $\pi$ at that $\lambda$ (Supp.~\cref{eq:pi}).
The simulation is random, so we repeat it 12 times per kept $\lambda$.
The mean of all totals $N$ is the \Correction count, and the 95\% confidence interval is the \Correction band (Supp.~\cref{sec:stats_supp}).

\begin{figure}[t]
    \centering
    \includegraphics{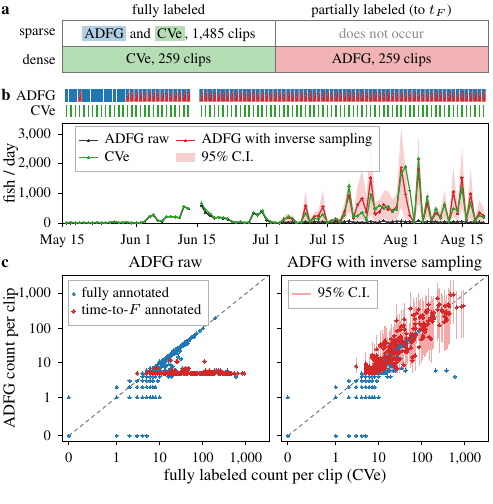}
    \caption{\textbf{Estimating reliable counts from partial annotations with uncertainty.}
    Colors follow \cref{fig:season_density_background}. Fully labeled (ADFG) clips are \textcolor{blue}{blue}, partially labeled (ADFG) clips (stopped at $t_F$, \cref{sec:fcap}) are \textcolor{red}{red} and fully labeled (CVe, \cref{sec:scs}) clips are \textcolor{green}{green}.
    \textbf{(a)} Annotation types by clip density on the 1{,}744 clips with both annotations.
    \textbf{(b)} Annotation types per day and daily totals. A day split along the diagonal has both fully and partially labeled ADFG clips. Raw ADFG counts fall far below CVe once clips get dense in July, and inverse sampling (\Correction, \cref{sec:fcap-correction}) recovers them.
    \textbf{(c)} Counts per clip. Fully annotated clips lie near $y=x$ (\cref{sec:annot-effects}), while raw partially annotated clips show the $F$-cap. 
    These move to the diagonal with inverse sampling.
    }
    \label{fig:fcap-correction-effect}
\end{figure}

\noindent\textbf{Annotator agreement on $F$-cap clips.}
On the 259 CVe $F$-cap clips, the \Correction count loosely tracks the CVe count (\cref{fig:fcap-correction-effect}(b)).
The band covers 91\% of them (Supp.~\cref{fig:fcap-error-bars-calibration,sec:ci_approaches_supp}).
\Correction does not predict direction, so its counts take the majority direction of the $F$ clicks.

Compared to CVe counts, \Correction counts (treated as predictive counts) have nMNE $0.14$ (\cref{sec:methods-metrics}).
The corrected ADFG counts sum to 21{,}360 fish against 19{,}053 for CVe, 12\% more.
Over all 1{,}744 clips with both annotations, nMAE is 0.47, nMNE is $0.04$, and nMANE is $0.02$.

We also apply \Correction to the 259 CVe-annotated $F$-cap clips.
We keep the CVe clicks before the ADFG annotator's $t_F$, fill in the rest of $T$ with \Correction, and compare the CVe full-clip count with that of \Correction.
After $t_F$, the \Correction tail estimates 16\% more fish than CVe counts on $F$-cap clips.
\Correction's band covers the CVe count on 95\% of clips.

We also test \Correction on non-$F$-cap clips, to see how it performs on clips that were not capped (\ie that were not as dense).
We evaluate on ADFG-and-CVe-non-$F$-cap clips with at least 5 clicks.
\Correction estimates 2.8$\times$ the ADFG count, and the band covers 85\%.
These clips are more sparse than \Correction's target clips (median 7, mean 11 fish vs.\ target clips median 23, mean 74 fish).

\subsection{Splits}
\label{sec:splits}

We release multiple split recipes (\cref{fig:splits_camera_date}). 
Training, validation, and testing include information over the entire season.
No dates are shared between splits.
We use the validation split for model selection and the test set for evaluation.

There are 44 days in the training set, 9 in the validation set, and 31 in the test set.
Over these 44 days, we have 3 training sets: 
\textbf{(1)} with CVe annotations (574 clips, CVe-574), 
\textbf{(2)} over the same 574 clips with ADFG annotations, including \Correction counts (ADFG-574), and 
\textbf{(3)} all clips over those days with ADFG annotations (ADFG-11k, 10,568 clips) (Supp.~\cref{fig:trainset-counts}).
The test set has 597 clips across 31 days with 6{,}611 annotated fish, all with CVe annotations (exact, no-$F$-cap annotations).

\subsection{Metrics}
\label{sec:methods-metrics}

We report the three counting metrics of CFC26 \cite{cfc26}.
Let $z^{\mathrm{up}}_i$ and $z^{\mathrm{dn}}_i$ be the true upstream and downstream crossings of clip $i$. 
Let $\hat z$ be predicted crossings. 
Let $s_i = z^{\mathrm{up}}_i + z^{\mathrm{dn}}_i$ and $n_i = z^{\mathrm{up}}_i - z^{\mathrm{dn}}_i$ be the clip's total and net crossings. 
Let
\begin{equation}
\begin{aligned}
  E_i &= |\hat z^{\mathrm{up}}_i - z^{\mathrm{up}}_i|
       + |\hat z^{\mathrm{dn}}_i - z^{\mathrm{dn}}_i|, \\
  D_i &= (\hat z^{\mathrm{up}}_i - z^{\mathrm{up}}_i)
       - (\hat z^{\mathrm{dn}}_i - z^{\mathrm{dn}}_i),
\end{aligned}
\label{eq:clip-errors}
\end{equation}
where $E_i$ is the clip's unsigned count error and $D_i$ the error in its
net movement. Over the $N$ evaluation clips,
\begin{equation}
  \mathrm{nMAE} = \frac{\sum_i E_i}{\sum_i s_i},
  \qquad
  \mathrm{nMNE} = \frac{\sum_i D_i}{\sum_i n_i},
  \label{eq:nmae-nmne}
\end{equation}
\begin{equation}
  \mathrm{nMANE} = \frac{\sum_i \mathrm{sign}(n_i)\,D_i}{\sum_i |n_i|},
  \label{eq:nmane}
\end{equation}
with $\mathrm{sign}(x) = +1$ for $x \geq 0$ and $-1$ otherwise.

nMAE counts every missed or extra fish.
nMNE is the error in net passage, so opposite errors cancel within and across clips.
nMANE \cite{cfc26} removes the cancellation across clips.
A negative nMNE or nMANE means the upstream direction is under-counted.

\section{Method - \Method}
\label{sec:methods}
\label{sec:crosscount}
\Method reads a space-time image instead of individual frames. 
It uses two views of the clip (an $xt$ and a $yt$ image), and each channel holds a per-pixel fish probability.

\noindent \textbf{Probability of pixels as fish}.
We convert every video to 3-channel foreground posteriors, one channel per timescale.
Let $I_t$ be a pixel's smoothed intensity at frame $t$ and $\mu$ its mean. Each channel has evidence $s$,
\textbf{(green)} the instantaneous intensity, $s = I_t$,
\textbf{(red)} short-term motion, $s = |I_t - \mu| + |I_t - I_{t-1}| + |I_t - I_{t+1}|$,
and \textbf{(blue)} longer-term motion, $s = 10\sqrt{\langle I^2\rangle_t - \langle I\rangle_t^2}$, where $\langle x\rangle_t = \alpha\sum_{k\ge 0}(1-\alpha)^k x_{t-k}$ is an exponential average with $\alpha = \tfrac{2}{11}$.
Each channel's background likelihood is a Gaussian on the pixel's mean and standard deviation, re-estimated every 512 frames. 

We assume fish are small and brighter than the background.
We set the foreground prior to $\rho = 10^{-2}$ and the likelihood to $P(s \mid z{=}1) = 10^{-2}$ for $s \in [150, 250)$ and $\varepsilon$ otherwise.
Bayes' rule gives the posterior $P(z{=}1 \mid s)$, 
set to zero where $I_t < \mu$ to ignore shadows (Supp.~\cref{sec:posteriors_supp}).

\noindent \textbf{Model input}.
\label{sec:kymographs}
The counter reads two space-time images of the probability video (Supp.~\cref{fig:kymographs_bayes}): the $xt$ image, a per-channel max-projection along the $y$-axis of each probability frame stacked as columns over time, and the $yt$ image, the max-projection along the $x$-axis.
In the $xt$ image, center-line crossings appear as streaks moving from top to bottom.

\begin{figure}[t]
    \centering
    \includegraphics{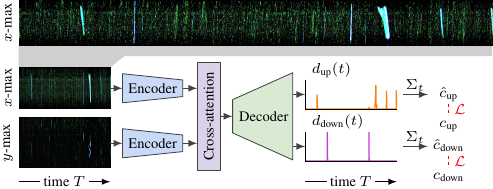}\par\vspace{\baselineskip}
    \caption{\textbf{\Method architecture}. Two compressed representations of a video are input to the model, the $xt$ ($x$-max) and $yt$ ($y$-max) space-time images of \cref{fig:season_density_background}, with time on the horizontal axis.
    As an illustrative example, we zoom in on the $xt$ input image (top). More examples are in Supp.~\cref{fig:kymograph_bayes_supp}.
    Each image has its own encoder and cross-attention fuses the two. The decoder outputs \textcolor{orange}{upstream}
    and \textcolor{ccDn}{downstream} crossing densities over time. This density is summed to a predicted upstream and downstream count.}
    \label{fig:crosscount}
\end{figure}

\noindent \textbf{Model, \cref{fig:crosscount}}.
The $xt$ and $yt$ images feed two identical CNN backbones with an MLP head each. A cross-attention head fuses the two representations.
A two-layer MLP regressor outputs per-frame densities $d_j(t)$, where $j\in\{\text{up},\text{down}\}$. 
The predicted count is $\hat{c}_j=\sum_{t}d_j(t)$.

\noindent \textbf{Loss}.
 We denote $c_j$ as the count label, and use superscripts $xt$ and $yt$ to denote the same quantities from each space-time image branch before fusion.
The count loss is a linear plus a log count-MSE per direction, with the log term weighted twice as much as the linear term. 
We also have two regularizers to encourage smooth motion in crossings ($\lambda_{\text{tv}}$) and cross-view consistency ($\lambda_{\text{mv}}$).
The loss is
\begin{align}
\mathcal{L} &= \mathcal{L}_{\text{count}}
  + \lambda_{\text{mv}}\mathcal{L}_{\text{mv}}
  + \lambda_{\text{tv}}\mathcal{L}_{\text{tv}},
  \label{eq:loss}\\
\mathcal{L}_{\text{count}} &= \tfrac{1}{2}\textstyle\sum_{j}
  \big[\tfrac{1}{2}(\hat{c}_j-c_j)^{2} + \log^{2}\tfrac{1+\hat{c}_j}{1+c_j}\big],
  \label{eq:count}\\
\mathcal{L}_{\text{mv}} &= \tfrac{1}{2T}\textstyle\sum_{j}\sum_{t}
  \big(d_j^{xt}(t)-d_j^{yt}(t)\big)^{2},
  \label{eq:mv}\\
\mathcal{L}_{\text{tv}} &= \tfrac{1}{2(T-1)}\textstyle\sum_{j}\sum_{t<T}
  \big\lvert d_j(t+1)-d_j(t)\big\rvert,
  \label{eq:tv}
\end{align}
with $\lambda_{\text{mv}}=0.1$ and $\lambda_{\text{tv}}=0.05$.

\textit{$F$-cap-clip losses.}
An $F$-cap clip has no full count label, so we train it with one of three targets.
\textbf{(a) \Correction count.} The target $c_j$ in \cref{eq:count} is the \Correction count, the mean estimated count over the whole clip (\cref{sec:fcap-correction}).
\textbf{(b) Count+interval.} The target is the \Correction 95\% confidence interval, and this loss replaces \cref{eq:count} on the clip. Inside the interval the loss is zero. Outside it the loss is the squared distance to the nearest edge in $\log(1+\text{count})$, so that the predicted total (upstream plus downstream) lands inside the interval.
\textbf{(c) Marked fish only.} The target $c_j$ is the $F{=}5$ marked fish, and \cref{eq:count} sums the predicted density only up to $t_F$.

\textit{Count+time and count+$xyt$ losses.}
These losses use the point annotations (when and where each fish crossed).
For count+time, we predict count and point time $t$, and add a per-frame MSE to a 1D Gaussian ($\sigma=1$s, 2.5s on $F$-cap clips).
For count+$xyt$, we predict count and point $xyt$, and add a cross-entropy between the predicted position and a Gaussian around each click ($\sigma=30$cm in space, weighted in time by the count+time Gaussian).
On $F$-cap ADFG clips the time and $xyt$ losses stop at $t_F$, because no fish are clicked after it. 
The count loss still covers the whole clip, with the \Correction count as its target (Supp.~\cref{sec:counter_setup_supp}).

\section{Experiments}
\label{sec:experiments}

We want to answer four questions:
\begin{enumerate}
  \item How do existing baselines count on long sonar video?
  \item Can we train a counter on just count/point labels? 
  \item What is the tradeoff between less data with stronger annotations and more data with weaker annotations?
  \item How do models trained on one season adapt to another?
\end{enumerate}

\noindent \textbf{(1) Existing Baselines}.
We compare \Method with the two families of existing counters reviewed in \cref{sec:related}, scored with the same count metrics nMAE, nMNE, and nMANE. implementation details are in Supp.~\cref{sec:baselines_supp}.

\noindent \underline{Detect-then-track.}
\label{sec:methods-detect-track}
A per-frame detector, a tracker, and a count of tracks crossing the center line.
We run the CFC26 pipeline \cite{cfc26}, a YOLOv5 \cite{yolov5} detector trained on CFC26's boxes with ByteTrack \cite{bytetrack}, and two prompted zero-shot pipelines: CountGD \cite{countgd} detections tracked by ByteTrack, and CountVid \cite{countvid}, which tracks the same detections with SAM2 \cite{sam2}.
CountGD is prompted with text or with three click-based exemplars per camera from \Dataset training clips.
We also run SAM3\cite{sam3}, prompted with the text ``white blob'', with ByteTrack.

\noindent \underline{Video-to-count.}
\label{sec:video-to-count}
Like \Method, these methods regress a count from a space-time image of the clip.
We train the echogram counter of Van Brunt\cite{vanbrunt2024echogram} on \Dataset's training sets.
We also train the TaRDIS\cite{tardis} model, an image-over-time model that requires boxes, on CFC26.

\noindent \textbf{(2) Count model with count/point supervision}.
Given that we have $x{,}y{,}t$ annotations for all non-$F$-cap ADFG-annotated clips, we evaluate count+$x{,}y{,}t$ annotations incrementally:
(i) a count model supervised with upstream (up) and downstream (dn) counts (U, D),
(ii) with up and dn counts and their crossing frame ($U[t_0, t_1,...,t_n]$, $D[t_0, t_1,...,t_m]$),
(iii) with up and dn counts, crossing frame, and spatial location ($U[xyt_0, xyt_1,...,xyt_n]$, $D[xyt_0, xyt_1,...,xyt_m]$),
and (iv) with counts and, for $F$-cap clips, estimated sums of up and dn counts with a confidence interval $[L,H]$ ($U + D \in [L,H]$).
 Supp.~\cref{fig:count_targets} shows these supervision targets.

\noindent \textbf{(3) Label quantity vs. quality (counter)}.
We train count models on CVe-574 and on ADFG-574, the two annotators' labels on the \textit{same 574 clips}, 
and on ADFG-11k, all ADFG-annotated clips of the same 44 train days. ADFG-11k is an order of magnitude larger, but noisy.
On $F$-cap clips, we train with one of three targets from \Correction (\cref{sec:fcap-correction}). 
(i) a count, the mean of the simulated totals; 
(ii) that count with the 95\% confidence interval of the simulated totals; 
(iii) the first $F{=}5$ marked fish only, with the loss after $t_F$ zeroed.

\noindent \textbf{(4) Cross-season performance, S-OOD}.
We evaluate our \Dataset-trained count models on CFC26's Kenai test sets (2021 $\rightarrow$ 2018) and a count model trained on CFC26's Kenai-train sets on \Dataset's test set (2018 $\rightarrow$ 2021).
We convert CFC26's MOT annotations into crossing annotations and follow the space-time image setup (\cref{sec:crosscount}).

\noindent \textbf{Label value (boxes)}.
We baseline the (CFC26 $\rightarrow$ \Dataset) performance with bounding-box detectors trained on [1, 10, 20, 50, 100, all] boxes per track.
For 1 box/track, the one box is that of the crossing fish. All other $N$ boxes/track are uniform across the track indices. 
We evaluate on CFC26's Kenai test set, which is seasonally in-distribution (S-ID), and on \Dataset's test set, which is seasonally out-of-distribution (S-OOD).
This asks two questions: (1) within a season, does error saturate after a certain number of boxes, 
and (2) when practitioners collect data on a new year, should they use box-trained models from a past year, or train a counter as they go on the new one?

\noindent \textbf{Setup.}
\label{sec:counters-setup}
Training details are in Supp. Mat. \cref{sec:counter_setup_supp,sec:baselines_supp}.

\section{Results}
\label{sec:results}

\begin{figure}[t]
    \centering
    \includegraphics{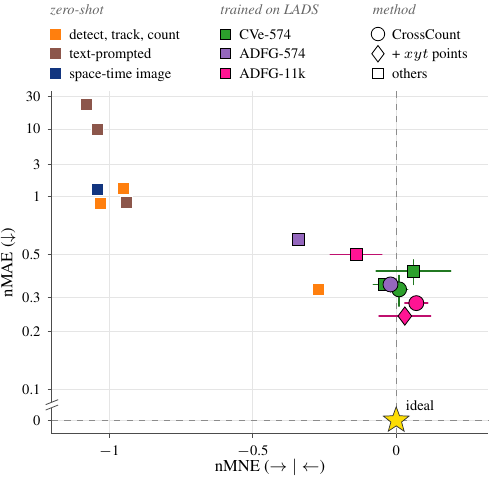}
    \caption{\textbf{\Method beats existing baseline count models' performance on the \Dataset benchmark.} 
    \Method trained on ADFG-11k does best, and training it on the points as well as the counts (diamond) lowers its error further.
    Net error (nMNE) against total error (nMAE) on the \Dataset test set (\cref{sec:methods-metrics}). The star marks a perfect counter, and a negative nMNE is an undercount.
    Circles are \Method and squares are other methods.
    Counters trained on \Dataset are colored by training set as in \cref{fig:v3_exps}.
    They are trained on \Dataset counts or \Dataset points, depending on the method. 
    Zero-shot counters (exemplars, a text prompt, or no training) are colored by family of method.
    The four zero-shot counters near $(-1, 1)$ coincide and are drawn slightly apart.
    Bars are $\pm$ one s.d.\ over three seeds. Points without bars are deterministic runs.
    The nMAE axis is logarithmic from 0.1, compressed above 1, and broken below 0.1 to reach 0.
    The numbers, and the counters trained on CFC26, are in Supp.~\cref{tab:baselines}.}
    \label{fig:baselines}
\end{figure}

\begin{figure}[t]
    \centering
    \includegraphics{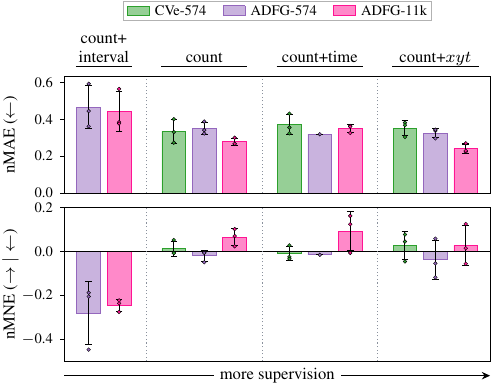}
    \caption{
      \textbf{Training on many rough count labels beats training on fewer exact ones. 
      More supervision (points) does not help past counts for fully annotated training sets, but it 
      does help for larger, weakly annotated training sets.}
    \Method on the \Dataset test set, ordered from least to most supervision, colored by training set.
    CVe-574 is 574 clips with CVe counts (\cref{sec:scs}), ADFG-574 the same clips with ADFG labels and $F$-cap inverse-sampled counts (\cref{sec:fcap-correction}), 
    and ADFG-11k all 10{,}568 training clips with ADFG labels and $F$-cap inverse-sampled counts.
    Top, nMAE (lower is better). Bottom, nMNE (negative is an undercount, best at 0).
    Bars are the mean over three seeds, whiskers $\pm1$ s.d., dots the seeds.
    The count+interval counters train on the clustered-arrival 95\% C.I. (\cref{sec:fcap-correction}) of the $F$-cap clips. 
    The ADFG count bars train on \Correction counts for the $F$-cap clips.
    The ADFG count+time and count+$xyt$ counters also train the count on \Correction\ counts and stop the time and $xyt$ losses at $t_F$.
    }
    \label{fig:v3_exps}
\end{figure}

\noindent \textbf{Training with weaker labels at greater scale improves performance compared to training with fewer exact labels} (\cref{fig:baselines}; Supp.~\cref{sec:baselines_results_supp}).
A counter must count dense videos without hallucinating in empty ones.
Most fish are in the few dense videos (\cref{fig:trainset-counts,fig:testset-composition}). 
Most clips are sparse.
\Method trained on ADFG-11k achieves 15\% lower nMAE than when trained on 
fewer clean labels (CVe-574) (\cref{fig:v3_exps}).
For CSRNet, ADFG-11k-trained models beat ADFG-574-trained models across all metrics, though they are not as close to CVe-574-trained CSRNet methods.

\noindent \textbf{A box detector trained on another year counts dense traffic well but hallucinates fish in an empty river}.
The YOLOv5-ByteTrack pipeline trained on CFC26's 2018 Kenai boxes reads dense traffic better than any count-trained model (Supp.~\cref{tab:density_bins}).
However, it overcounts on sparse clips, particularly downstream (Supp.~\cref{sec:baselines_results_supp}). 

\noindent \textbf{Space-time image counters transfer across years better than box detectors, but still trail same-year-trained counters}.
Two echogram models trained on CFC26's Kenai clips transfer better than the box detectors, but still not well (Supp.~\cref{tab:baselines}).
The echogram counter \cite{vanbrunt2024echogram} has avg. nMNE/nMAE $-0.14/0.79$ and TaRDIS \cite{tardis} $-0.14/0.39$.

\noindent \textbf{Point supervision comes close to count supervision on exact labels, but falls behind on time-to-$F$ inverse-sampled labels.}
CSRNet \cite{csrnet} learns from one click per fish.
With the exact CVe-574 clicks, it counts comparably to \Method (\cref{fig:baselines}).
With ADFG labels, it undercounts more, and training on 11k clips does not close the gap.
ADFG clicks stop at the fifth fish of an $F$-cap clip, so we cut the clip at the fifth fish. 
A dot-supervised model never sees a dense clip labeled in full when trained on ADFG labels.
A count-supervised model trains on the \Correction count of that full clip instead (Supp.~\cref{sec:baselines_results_supp}).

\noindent \textbf{Zero-shot exemplar-prompted VLM counters fail to count}.
Prompted with three exemplars per camera, CountGD \cite{countgd} either floods on speckle noise (below a confidence of 0.99) or finds nothing (above 0.998).
With a threshold chosen per camera, it predicts $\sim$0.1$\times$ the number of upstream fish and $\sim$3$\times$ the number of downstream fish (nMNE $-0.98$, nMAE $1.05$).
On the space-time images, prompted with streak exemplars, it also floods below a confidence of 0.998 and finds almost nothing above it (nMAE $1.02$). 
CountVid \cite{countvid}, built on SAM2 \cite{sam2}, similarly struggles.
More details are in Supp. Mat. \cref{sec:baselines_results_supp}.

\noindent \textbf{Zero-shot text-prompted models recover no net passage. They either hallucinate fish in both directions or find almost none}.
We split the posterior frames of the test set into 30-second chunks, and feed those chunks to Qwen3-VL-8B\cite{qwen3vl}.
The prompt describes the video as a fish-probability map and asks Qwen to 
``count the fish whose blob crosses the vertical center line of the frame'', 
leftward and rightward separately, and output the final answer as JSON (Supp.~\cref{sec:baselines_supp}).
Qwen answers some number between 1 and 5 in each direction for 93\% of chunks.
For the other 7\%, it answers between 0 and 15.
Over \Dataset's test set, Qwen predicts 33{,}574 upstream and 33{,}831 downstream fish.
Predicted net passage is near 0.

We give other text-prompted VLMs \Dataset as 3-channel background-subtracted frames (like CFC26 \cite{cfc26}).
SAM3 \cite{sam3} and CountGD \cite{countgd} are each prompted with the text ``white blob'' and tracked with ByteTrack \cite{bytetrack}.
SAM3 finds upstream and downstream noise, and again net passage near 0.
CountGD predicts nearly nothing.
With a text prompt, the three models either overdetect in both directions (net 0 passage) or miss nearly all crossings (\cref{fig:baselines}, Supp.~\cref{tab:baselines}).

\noindent \textbf{Count labels alone train a counter whose net passage is within 7\% of the truth}.
\Method trained on ADFG-11k, with \Correction counts on $F$-cap clips, slightly overcounts on \Dataset (nMNE 0.07, nMAE 0.28, \cref{fig:baselines}).
\noindent\textbf{Adding \textit{when} or \textit{where} ($xyt$) each fish crossed changes little, but does yield our best-by-nMAE model}  (\cref{fig:v3_exps}, Supp.~\cref{sec:supervision_supp}).
Training on intervals undercounts, as opposed to overcounts, on ADFG-train sets.
On the CVe-574 training set, these terms have effects within noise.
Count+$xyt$, when trained with the count over the full clip for $F$-cap clips (and the spatiotemporal term only up to $t_F$), results in the lowest nMAE for ADFG-11k, 0.24.

\section{Conclusion}
\label{sec:discussion}
\label{sec:conclusion}

\noindent\textbf{Limitations}.
First, \Dataset is one river, one year's season, and one sonar type.
The other year we analyze is CFC26's Kenai 2018 data, whose clips were curated around fish.
When a model trained on one year's season does worse on the other, we cannot tell how much is due to the year and how much to how clips were selected.
Second, the CVe subset over-samples dense clips by design, so metrics include selection bias. 
Third, $F$-cap corrections come from a statistical model, \Correction, whose 95\% bands cover 91\% of CVe counts and err low.
While this is part of our contribution, we also recognize it as a limitation.

\noindent\textbf{Future Work}.
Future directions are
(1) better learning from weak counts,
(2) closing the same-year to cross-year gap (Supp.~\cref{fig:cross_season}), and 
(3) counting dense traffic from count labels as well as a box-trained detector (Supp.~\cref{tab:density_bins}).

\noindent\textbf{Discussion}.
\Dataset moves counting in low-SNR video from curated clips with dense annotations to uncurated clips with weak annotations, and sets the bar at how far two annotators disagree.
Within a year, weak counts at scale train our baseline nearly as well as fewer exact labels.
Across years, no current approach transfers well.
Salmon sonar is one instance of counting in noisy video, alongside traffic, security, ecology and farming.
If counts alone can train a counter, every field with manual counts already has annotations.

\section{LLM Usage Statement}
We used Anthropic's Claude Opus 5.5 model to: 
(1) write code for our experiments, 
(2) create a web application for a second point-annotator to annotate clips,
(3) brainstorm statistical models for modeling fish crossings, 
(4) fix latex errors and write tikz latex, so that the latex and figures would include all results,
and (5) edit sentences in the latex for concision.
We have reviewed/verified the code and all results.

{
    \small

\input{main.bbl}
}
\clearpage

\input{sec/X_suppl}

\end{document}

%% file: preamble.tex
\usepackage{xspace}
\usepackage{booktabs}
\usepackage{makecell}
\usepackage{multirow}
\usepackage{amsmath}
\usepackage{amssymb}
\usepackage{graphicx}

\input{figures/tikz/tikzstyle}

\newcommand{\Dataset}{LADS\xspace}
\newcommand{\Method}{CrossCount\xspace}
\newcommand{\Correction}{TailFill\xspace}

\definecolor{figoneup}{HTML}{FF9900}
\definecolor{figonedown}{HTML}{DD55FF}
\definecolor{figonefull}{HTML}{93C47D}
\definecolor{figonepartial}{HTML}{EA9999}
\definecolor{figoneframe}{HTML}{FFF042}
\definecolor{ccDn}{HTML}{C43BD6}
\definecolor{rawcount}{HTML}{6A3D9A}
\definecolor{tailfill}{HTML}{D9690A}
\newcommand{\rawc}[1]{\textcolor{rawcount}{#1}}
\newcommand{\adjc}[1]{\textcolor{tailfill}{#1}}
\definecolor{tabtwo}{HTML}{1B7F3B}
\newcommand{\tabtwo}[1]{\textcolor{tabtwo}{#1}}

%% file: figures/tikz/tikzstyle.tex
\usepackage{pgfplots}
\usepackage{pgfplotstable}
\pgfplotsset{compat=1.18}
\usepgfplotslibrary{fillbetween,groupplots,statistics,colormaps}
\usetikzlibrary{patterns,calc,shapes.geometric,arrows.meta}

\definecolor{tzCVe574}{HTML}{2CA02C}
\definecolor{tzADFG574}{HTML}{9467BD}
\definecolor{tzADFG11k}{HTML}{FF1493}
\definecolor{tzCFC}{HTML}{1F77B4}
\definecolor{tzNone}{HTML}{7F7F7F}
\definecolor{tzRaw}{HTML}{D62728}
\definecolor{tzTailFill}{HTML}{FF7F0E}
\definecolor{tzCVe}{HTML}{2CA02C}
\definecolor{tzBand}{HTML}{9467BD}
\definecolor{tzCap}{HTML}{D62728}
\definecolor{tzCI}{HTML}{F4A9A8}
\definecolor{tzRawLine}{HTML}{333333}
\definecolor{tzExact}{HTML}{1F77B4}
\definecolor{tzRef}{HTML}{5B6270}
\definecolor{tzDivider}{HTML}{8A919D}
\definecolor{tzTol}{HTML}{ECEDEF}
\definecolor{tzTolEdge}{HTML}{C3C7CD}
\definecolor{tzTolText}{HTML}{8A919D}
\definecolor{tzDivNeg}{HTML}{0E9C94}
\definecolor{tzDivMid}{HTML}{F7F7F7}
\definecolor{tzDivPos}{HTML}{8C510A}
\definecolor{tzSeq}{HTML}{F2B701}
\definecolor{tzSeqText}{HTML}{B8860B}

\pgfplotsset{
  lads axis/.style={
    scale only axis,
    anchor=south west,
    axis line style={line width=0.4pt, black},
    tick style={line width=0.4pt, black},
    major tick length=2pt,
    minor tick length=1.2pt,
    tick align=outside,
    xtick pos=bottom,
    ytick pos=left,
    tick label style={font=\scriptsize},
    label style={font=\footnotesize},
    title style={font=\footnotesize},
    xlabel shift=-2pt,
    ylabel shift=-3pt,
    legend cell align=left,
    legend style={font=\scriptsize, draw=black!30, line width=0.3pt, fill=white, fill opacity=0.9,
                  text opacity=1, draw opacity=1, inner sep=1.5pt, row sep=-2pt, column sep=1pt,
                  /tikz/every odd column/.append style={column sep=1pt}},
    /pgf/number format/1000 sep={,},
  },
  dot legend/.style={legend image code/.code={\draw[##1] plot coordinates {(3pt,0pt)};}},
  short line legend/.style={legend image code/.code={\draw[##1, mark=none] (0pt,0pt) -- (9pt,0pt);}},
  line dot legend/.style={legend image code/.code={\draw[##1, mark indices={2}] plot coordinates {(0pt,0pt) (4.5pt,0pt) (9pt,0pt)};}},
  short area legend/.style={legend image code/.code={\fill[##1] (0pt,-2.2pt) rectangle (9pt,2.2pt);}},
}

\tikzset{
  bl none/.style={mark=*, mark size=1.45pt, mark options={fill=white, draw=tzNone, line width=0.6pt}},
  bl cfc/.style={mark=square*, mark size=1.4pt, mark options={fill=tzCFC, draw=black, line width=0.25pt}},
  bl cve574/.style={mark=*, mark size=1.6pt, mark options={fill=tzCVe574, draw=black, line width=0.25pt}},
  bl adfg574/.style={mark=triangle*, mark size=2pt, mark options={fill=tzADFG574, draw=black, line width=0.25pt}},
  bl adfg11k/.style={mark=diamond*, mark size=2pt, mark options={fill=tzADFG11k, draw=black, line width=0.25pt}},
}

%% file: sec/X_suppl.tex
\clearpage
\setcounter{page}{1}
\maketitlesupplementary

Citation numbers refer to the main paper's references.

\section*{Ethics Statement}
\Dataset is sonar video of fish in a river. It shows no people and contains no personal data.
ADFG recorded the footage for its routine monitoring of the 2021 Kenai salmon run.
Automated counts may inform decisions such as fishery openings and harvest limits, and a miscount could harm a salmon run and the communities that depend on it.
We therefore report net and absolute error at the clip and season scale, compare them with the disagreement between two human annotators, and report how accuracy fluctuates depending on aggregation and
year-to-year generalization.
We intend counters trained on \Dataset to assist scientific counting, but not to replace staff members.

\section{Site and sonar setup}
\label{sec:setup_supp}

\begin{figure}[t]
    \centering
    \includegraphics[width=\linewidth]{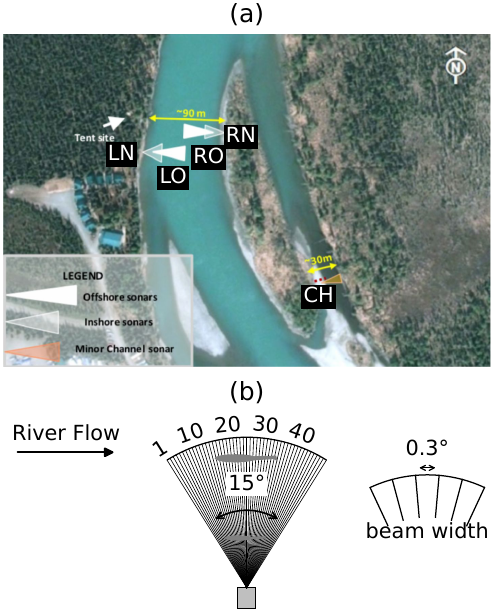}
    \caption{\textbf{Sensor (Transducer) placement at Kenai River Mile 13.7}\cite{riverplan}.
    \textbf{(A)} Five bottom-mounted ARIS units: an inshore/offshore pair per bank
    (LN/LO left, RN/RO right; up to 90\,m combined) and one unit (CH) in the minor channel (30\,m).
    \textbf{(B)} Each beam fan points across the current, so fish cross it laterally,
    which makes the centerline-crossing count of \cref{sec:annotation} well defined.}
    \label{fig:sonar_setup}
\end{figure}

\begin{figure*}[t]
    \centering
    \includegraphics{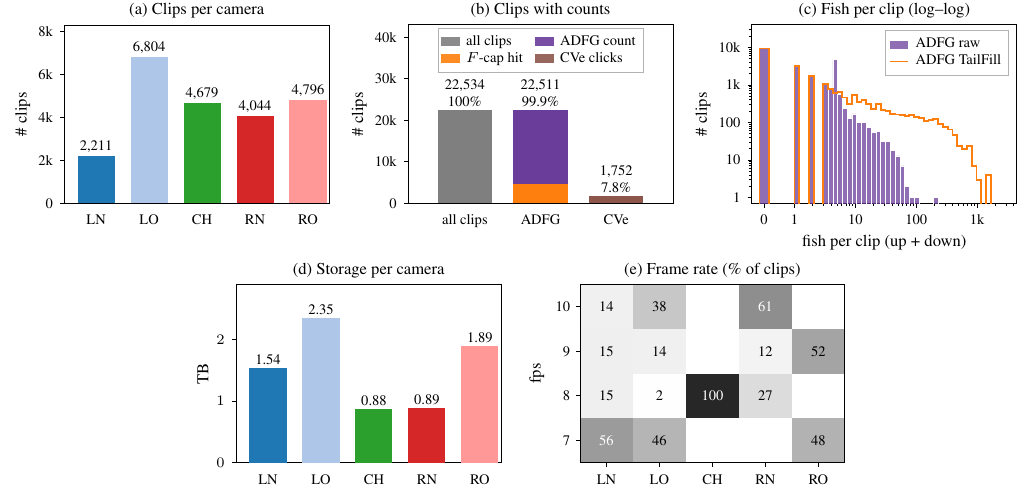}
    \caption{\textbf{A full season of sonar video with an expert count on nearly every clip.}
    \textbf{(a)} All five sensors record the whole season (layout in \cref{fig:sonar_setup}).
    \textbf{(b)} Almost every clip has an expert (ADFG) count; a subset also has exhaustive clicks from a second annotator (CVe), used to measure annotator variation (\cref{sec:annotation}). On $\sim$1/5 clips (orange) the expert hit the $F$-cap.
    \textbf{(c)} Fish per clip range from zero to hundreds. Raw expert counts (purple) undercount the busiest clips. The \Correction counts (orange) (\cref{sec:fcap-correction}) put those clips back in the tail.
    \textbf{(d)} Estimated raw storage per sensor (LN/LO/CH/RN/RO as in \cref{fig:sonar_setup}; .aris sizes of the 766 clips on local disk, the rest imputed with their camera's mean), 7.54~TB over the season.
    \textbf{(e)} Sensors sample at differing native rates (percent of each camera's clips at each rate, to the nearest fps).}
    \label{fig:data_overview}
\end{figure*}

\begin{figure}
    \centering
    \includegraphics[width=0.5\linewidth]{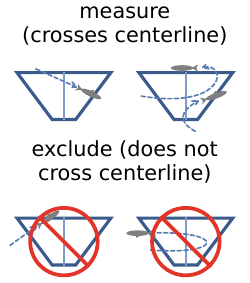}
    \caption{ADFG's official protocol, in \cite{riverplan}, uses a line-based counting protocol to output upstream and downstream fish counts. 
    Fish are not counted if their snout does not cross the center line or if they return in the direction where they came.}
    \label{fig:cross-protocol}
\end{figure}

\begin{figure*}[t]
    \centering
    \includegraphics[width=\linewidth]{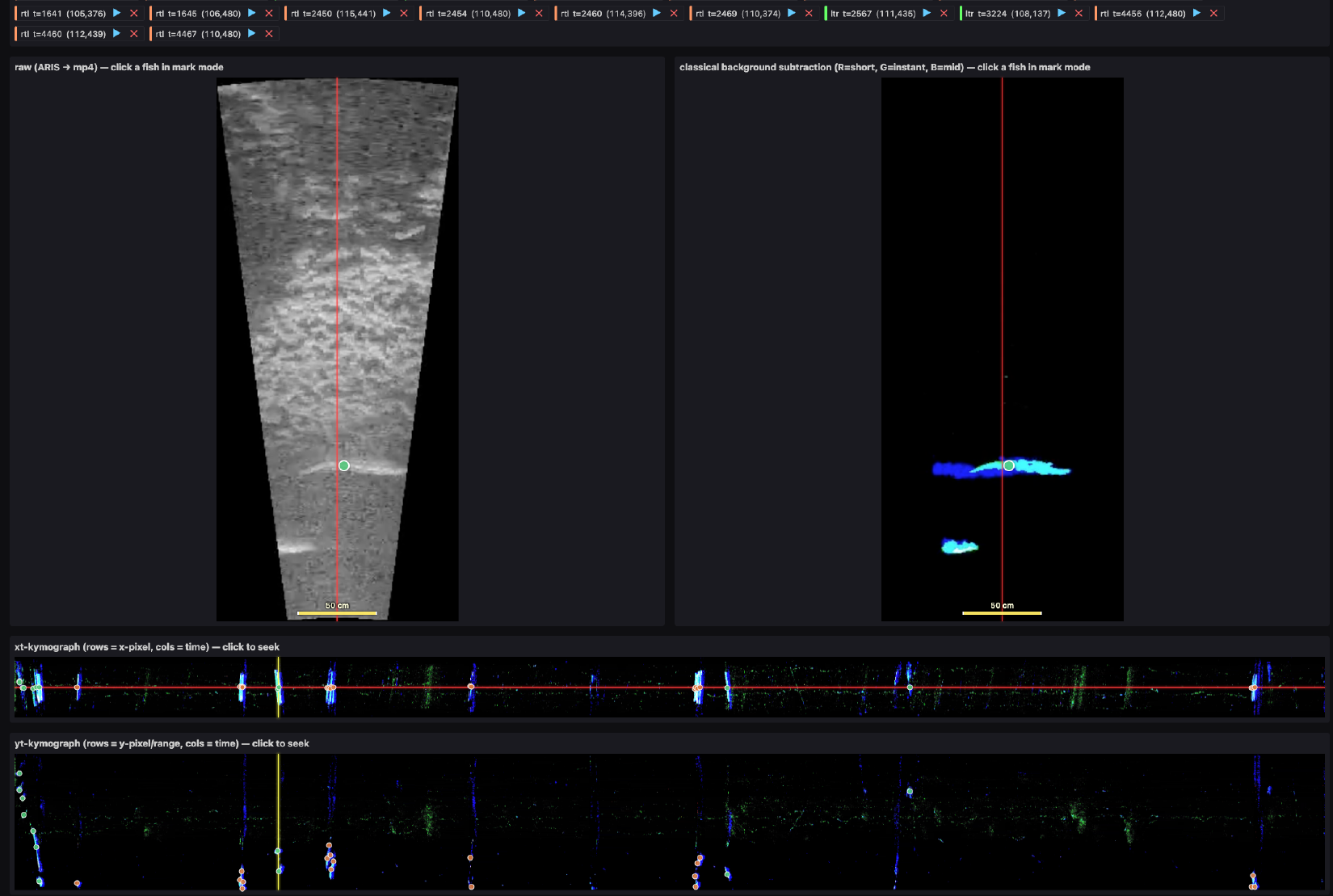}
    \caption{\textbf{The annotation gui for CVe point-annotating fish crossings}. We use the mp4 video frames, 
    mp4s of the 3-channel posteriors (~\cref{sec:crosscount}), and a temporal representation distilled into 
    a space-time image in the $x$ direction and the $y$ direction (~\cref{sec:crosscount}). Each video has the center-line
    in red to see when the fish crosses the center line. You can see this same red line in the $xt$ image. 
    Each video also has a 50cm length measurement to assess size. Clicks are labeled as directional and the $x,y,t$ 
    points are saved.
    }
    \label{fig:annotation_gui}
\end{figure*}

\begin{figure}[t]
    \centering
    \includegraphics{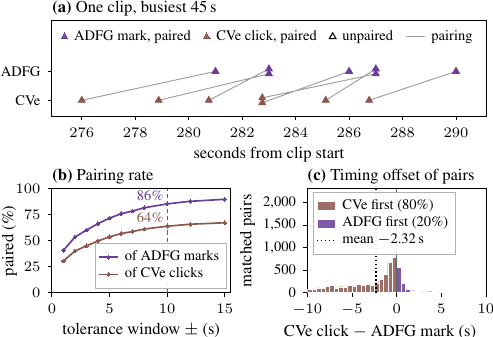}
    \caption{\textbf{CVe clicks run about 2\,s ahead of their ADFG clicks, and $\frac{1}{3}$ of them have no ADFG match.}
    Clicks are matched one-to-one within the same direction on the 1{,}485 paired clips without an $F$-cap (\cref{sec:annot-effects_supp}).
    \textbf{(a)} The busiest 45\,s of one clip. Near-coincident clicks are spread vertically.
    \textbf{(b)} Share of each annotator's clicks that are paired, versus the tolerance window.
    \textbf{(c)} Signed offset of every pair at $\pm$10\,s.}
    \label{fig:hungarian}
\end{figure}

\section{Dataset comparison: row definitions and derivations}
\label{sec:datasets_supp}

\begin{figure}
    \centering
    \includegraphics[width=\linewidth]{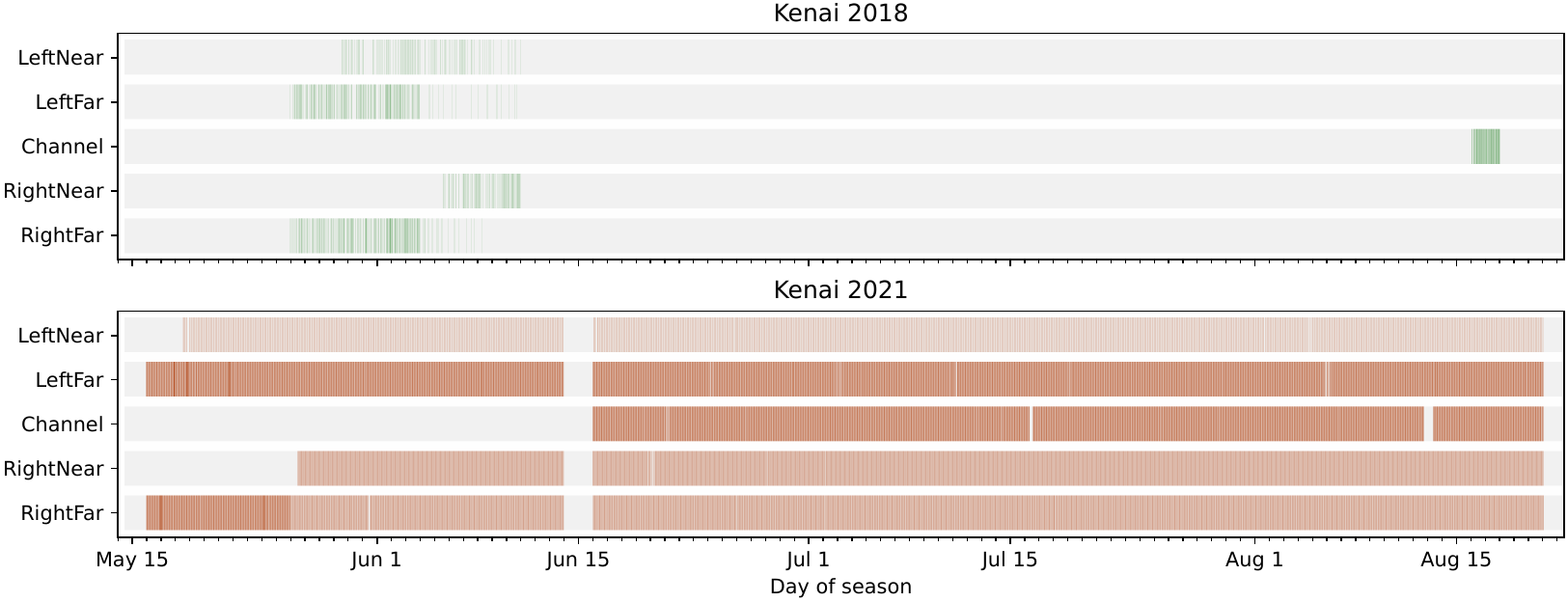}
    \caption{\textbf{\Dataset prioritizes temporal diversity over geographic breadth of other sonar counting datasets\cite{kay2022cfc,cfc26}}. 
    Every row is a camera.
    Every tick is a clip at 10-minute resolution.
    \textbf{(Top)} CFC26 \cite{cfc26} (Kenai). 
    \textbf{(Bottom)} \Dataset. 
    \Dataset is the only sonar dataset to cover \underline{long videos} over months, which captures seasonal variation of 
    scene appearance, and fish density/morphology (\cref{fig:season_density_background}).}
    \label{fig:cfc22_vs_cfc26_vs_lad}
\end{figure}

This section clarifies some of the rows of \cref{tab:datasets}.
CFC22 and CFC26 sample selected windows out of each deployment. \Dataset is the full 2021 run (May 16--August 20) at Kenai River Mile 13.7. It has clips on 95 of those 97 days.
Compared to all of CFC26 (nine rivers, the current largest and most diverse sonar dataset), \Dataset has 5.2$\times$ the clips, 5.3$\times$ the Kenai recorded days, 5.3$\times$ the unique fish, 83$\times$ the hours, and 96$\times$ the frames.
\cref{fig:cfc22_vs_cfc26_vs_lad} instead compares against the Kenai subsets, 1{,}419 clips and 13.93h in CFC26 \cite{cfc26} and 1{,}272 clips and 12.94h in CFC22 \cite{kay2022cfc}, both on the same 18 days from 2018. 

\noindent\textbf{\# Sensors (All).} Sensors are deployment locations (distinct sonar mounting positions) as reported in CFC26's Table 1 \cite{cfc26}. 
CFC22's 7 locations include Elwha, Nushagak, and the 5 Kenai locations in \cref{fig:sonar_setup} \cite{kay2022cfc}.
CFC26's 13 locations are CFC22's locations plus 6 additional ones at Eel, Dungeness, Chemainus, Klamath, Mad, and Nanaimo.
\Dataset's five are the 5 Kenai locations in \cref{fig:sonar_setup}.

\noindent\textbf{Unique days (Kenai).} Calendar days with at least one Kenai clip. 
CFC22 and CFC26 sample the same 18 days of 2018.
\Dataset's five cameras cover 93 (LN), 95 (LO), 66 (CH), 85 (RN), and 95 (RO) of its 95 recorded days.

\noindent\textbf{Hours and frames.} 
Hours are computed from the frames of the clips, not from the source ARIS recordings. (CFC22 and CFC26 do not release the source ARIS recordings.)
Each clip contributes its frame count divided by the frame rate recorded in the metadata of its recording. 
This gives 17.07h for CFC22 (527{,}215 frames) \cite{kay2022cfc}, 43.66h for CFC26 \cite{cfc26}, and 3{,}623h for \Dataset, over the 22{,}522 clips that have a video file. 
The Kenai clips account for 12.94h of CFC22 and 13.93h of CFC26 (406{,}322 and 434{,}594 frames). 
\Dataset includes 109{,}415{,}728 frames.
It is the sum of the frame counts in the ARIS headers of the 22{,}522 clips that have a video file.

\noindent\textbf{Fully and partially annotated clips.} CFC22 \cite{kay2022cfc} and CFC26 \cite{cfc26} box every fish in every frame of every clip. 
A \Dataset clip is fully annotated when it has CVe clicks or an expert count that did not hit the $F$-cap.
\Dataset full annotations cover only crossing-fish, so fish that are present but that do not cross are not clicked.
The 4{,}508 partially annotated clips hit the $F$-cap and have no CVe clicks (\cref{sec:fcap}). 
Fifteen clips have no annotation, and are not part of any train, val, calibration, or test set.
We include them in the data, though, for completeness.

\noindent\textbf{Unique fish tracks.} 
This row counts distinct fish as they were annotated, with no extrapolation.
For CFC22 and CFC26, it is the number of MOT track identities.
\Dataset has no track IDs, so each click on a fish crossing the centerline counts as one fish.
ADFG clicks total 55{,}003 over all 22{,}511 ADFG clips, and CVe clicks total 27{,}661 over the 1{,}752 CVe clips.
The 1{,}744 clips with both kinds of click hold 7{,}782 of the ADFG clicks.
The row leaves these out because the CVe clicks already count those fish, which gives 74{,}882.
These clicks were matched via the Hungarian matching assignment detailed in \cref{sec:annot-effects_supp}.
ADFG clicks carry $(x,y,t,\ell,\text{dir})$ information and cover 99.9\% of \Dataset's clips. $x,y,t$ is x position, y position and frame. $\ell$ is length, dir is direction.
CVe clicks carry $(x,y,t,\text{dir})$ and cover 7.8\% of \Dataset's clips.

\section{CVe Annotations}
\label{sec:scs_supp}
To annotate CVe clips, we built an in-browser tool (screenshot in \cref{fig:annotation_gui}) that 
plays the 10-minute video, sped up 3x, and lets the annotator pause and click on each visible fish.
Each click is stored as $(x,y,t,\text{direction})$ where $t$ is the
ARIS-native frame index. There is no length filter, though the tool shows fish lengths in the camera view. 
We will release the annotation tool with the dataset and code.

\emph{Count $\times$ Week Batch (CxW).} Cells $C$ are five count buckets on the
ADFG clip total $n$ ($n{=}0$; $1$--$2$; $3$--$10$; $11$--$30$; $n\geq31$,
chosen from the corpus quartiles) crossed with week. 
Camera and time-of-day are not controlled. 
The sample runs in two stages. 
\underline{Stage 1}: Bucket all videos by their counts. 
Select uniformly over these count-buckets up until 5\% of videos from each bucket have been selected. 
This results in 1{,}119 clips. 
\underline{Stage 2}: re-stratifies the count buckets on the $F$-cap-corrected count rather than the raw ADFG count and adds whatever each bucket needs to reach 5\% of its corrected-bucket population. 
This sampled an additional 282 clips to recover clips that the truncated ADFG track had misfiled into the ``total $=5$'' spike and that a raw-count stratification would otherwise have treated as sparse.

\emph{Pilot blocks.} 351 clips (343 of which also carry an
ADFG count) were annotated before the sampling plan was decided. They are
contiguous whole-day single-camera blocks: all Channel hours on
June 16--18 2021, all RightFar hours on May 16--18 2021, all
RightNear hours on May 26--30 2021, all LeftNear hours from May 18--19 2021, 
all LeftFar hours from May 16--18 and July 28 2021, and three isolated clips. 
These are clustered rather than randomized. 
We note them because we did not want to get rid of them, but they technically make the CVe set a stratified-plus-cluster sample.

\textit{The batches were not planned all at once. The pilot blocks came first and the two stages in CxW followed.}
The Pilot's 351 videos were annotated before any sampling plan existed. 
Stage 1's CxW clips were then sampled against the raw ADFG count,
1{,}119 clips.
Stage 2's clips followed once the $F$-cap correction existed,
re-stratifying on the corrected count and topping up each corrected cell to have 
a comparable order of magnitude of clips per bucket. CxW stage 2 sampled 282 clips.
The CVe annotation consists of
$351 + 1{,}119 + 282 = 1{,}752$ clips ($1{,}744$ have ADFG counts).

\begin{figure*}[t]
    \centering
    \includegraphics{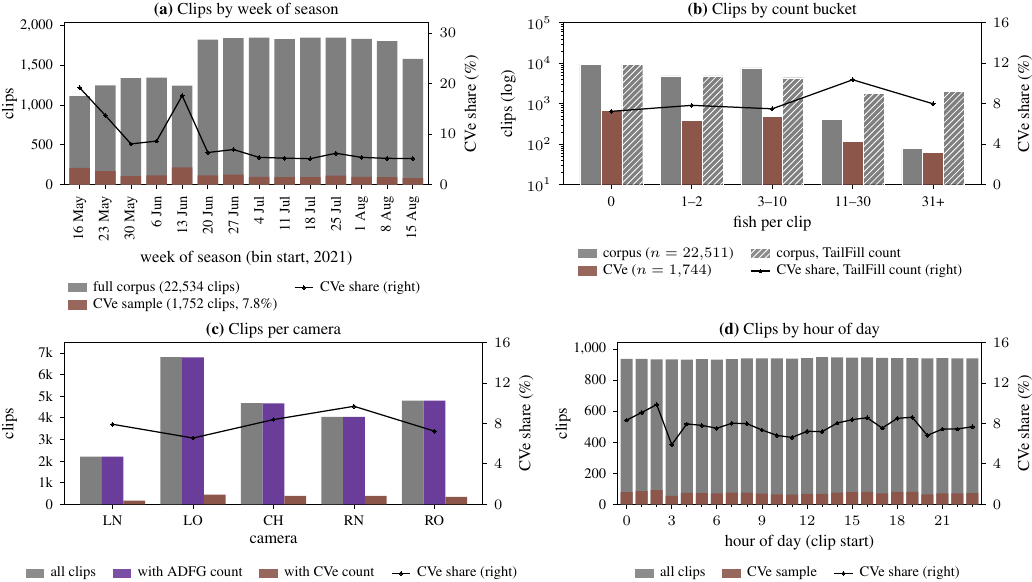}
    \caption{\textbf{CVe over-samples dense clips by design; week, camera, and hour of day come out nearly uniform.}
    CVe sample (brown) against the full corpus (grey), by \textbf{(a)} week, \textbf{(b)} count bucket on the raw (solid) and \Correction (hatched) count, \textbf{(c)} camera and \textbf{(d)} hour.
    Sorted by raw ADFG count, few clips reach 31 fish, and CVe annotates 80\% of them. Sorted by \Correction count, many more clips reach 31 fish, and CVe annotates 7--10\% of every bucket.}
    \label{fig:sampling}
\end{figure*}

Our sampling picks clips for CVe annotation by their raw ADFG count, so clips with a high raw count are picked at a higher rate than clips with a low one.
\cref{tab:count_samples} gives the share of clips in each count bucket that received CVe clicks, with the buckets formed on the raw ADFG count and on the \Correction count.
On the raw count, the $\geq$31 bucket holds only 80 clips, and 64 of them (80\%) have CVe clicks.
On the \Correction count, the same bucket holds 2{,}014 clips, and 161 of them (8\%) have CVe clicks.
Of the 1{,}752 clips with CVe clicks, 259 are $F$-cap clips, $1{,}485$ have a full ADFG count that did not hit the $F$-cap, and 8 have no ADFG annotation.
Camera and hour are not controlled at all, but ended up being sampled nearly uniformly (\cref{fig:sampling}c,d), because the acquisition schedule already samples 10 minutes of every hour on every camera.

\noindent\textbf{Protocol differences and their effects.}
\label{sec:annot-effects_supp}
For CVe-annotations, the annotator clicks every fish that looks like a salmon, 
regardless of length, that crosses the center line.  
There is no rule for when a fish is clicked, so long as eventually it does cross. 
There is no length minimum or maximum threshold and there is no $F$-cap. 
On clips where there are a lot of fish, annotations can be done in bursts: click the batch of fish
visible in the current frame, let them clear the field of view, then click the next batch. 
In this case, a click marks when the annotator caught up with a fish rather than the instant it crossed any particular line.
The goal for both annotations is to count fish as they cross the center line. Their protocols, however, differ slightly.

\textbf{CVe clicks, on average, 2.3 seconds ahead of ADFG.}
Matching CVe clicks to ADFG clicks one-to-one (Hungarian assignment on $|\Delta
t|$, direction-aware, measured with a $\pm$10~s window) over the $1{,}485$
non-$F$-cap-hit paired clips, we get 5{,}508 pairs, 86\% of the ADFG marks and 64\% of the
CVe clicks (\cref{fig:hungarian}). A CVe click leads its matched ADFG mark by
$-2.32$~s on average. 
Eighty percent of matched pairs have the CVe click first. 
This is largely due to CVe's burst protocol. In very bursty clips, the CVe-annotator clicks several fish in a frame at once as their burst crosses the center line
while the ADFG-annotator marks a fish at the centerline crossing as the head hits the center line.

\begin{figure*}[t]
    \centering
    \includegraphics{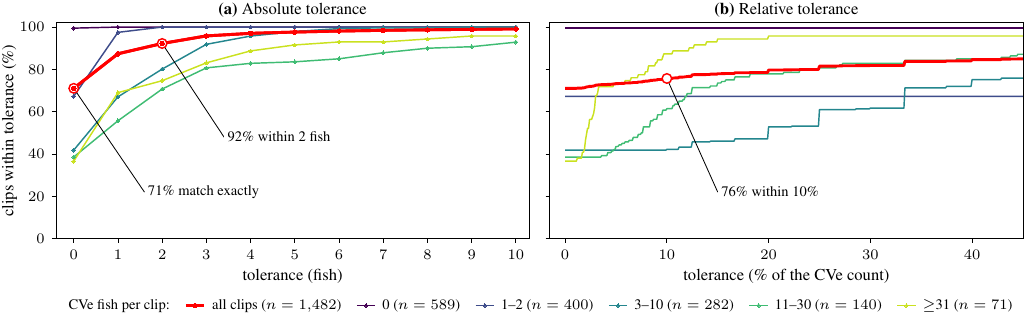}
    \caption{\textbf{Sparse clips agree to the fish, dense clips agree in percent.}
    Share of non-$F$-cap clips whose ADFG count is within a tolerance of the CVe count (i.e. within 2 fish), in \textbf{(a)} fish and \textbf{(b)} percent, for all clips (thick \textcolor{red}{red}) and by CVe count (colors).
    \cref{sec:scs_supp} gives the reading.}
    \label{fig:annot-agreement-by-count}
\end{figure*}

\noindent \textbf{Annotators agree for counts on non-$F$-cap clips.} When the $F$-cap clips are 
removed and we compare annotations (\textcolor{blue}{blue} in \cref{fig:fcap-correction-effect}(c)),
annotators $R^2$ value is 0.960. 
How close the two annotators are depends on how the tolerance is stated (\cref{fig:annot-agreement-by-count}).
Counted in fish, sparse clips agree best. Every clip with at most two CVe-marked fish is within two fish.
Counted in percent, dense clips agree best. Of the 71 clips with at least 31 CVe-marked fish, 87\% are within 10\% of the CVe count, yet only 37\% match exactly.
Over all clips, 76\% are within 10\% of the CVe count, and almost all of those are exact matches.

\begin{table}[t]
    \centering
    \footnotesize
    \caption{\textbf{The CVe sample is count-biased on the \rawc{raw} ADFG count and nearly uniform on the \adjc{\Correction} count.}
    Clips are bucketed by week $\times$ count and sampled per bucket (\cref{sec:scs_supp}).
    Each column pair buckets on the \rawc{raw} ADFG count and on the \adjc{\Correction} count (\cref{sec:fcap-correction}). A non-colored entry is the same under both.
    The two rare buckets are sampled at 4--12$\times$ the rate of the common ones on the \rawc{raw} count, and every bucket at 7--10\% on the \adjc{\Correction} count.
    Eight CVe clips without an ADFG count are excluded.}
    \label{tab:count_samples}
    \setlength{\tabcolsep}{4pt}
    \begin{tabular}{@{}lrrrrrr@{}}
    \toprule
     & \multicolumn{2}{c}{Corpus clips} & \multicolumn{2}{c}{CVe clips} & \multicolumn{2}{c}{sampled} \\
    \cmidrule(lr){2-3}\cmidrule(lr){4-5}\cmidrule(lr){6-7}
    Count $n$ & \rawc{raw} & \adjc{\Correction} & \rawc{raw} & \adjc{\Correction} & \rawc{raw} & \adjc{\Correction} \\
    \midrule
    $0$         & \multicolumn{2}{c}{9{,}389} & \multicolumn{2}{c}{681} & \multicolumn{2}{c}{7.3\%} \\
    $1$--$2$    & \multicolumn{2}{c}{4{,}907} & \multicolumn{2}{c}{385} & \multicolumn{2}{c}{7.8\%} \\
    $3$--$10$   & \rawc{7{,}720} & \adjc{4{,}398} & \rawc{495} & \adjc{330} & \rawc{6.4\%}  & \adjc{7.5\%}  \\
    $11$--$30$  & \rawc{415}     & \adjc{1{,}803} & \rawc{119} & \adjc{187} & \rawc{28.7\%} & \adjc{10.4\%} \\
    $\geq$31    & \rawc{80}      & \adjc{2{,}014} & \rawc{64}  & \adjc{161} & \rawc{80.0\%} & \adjc{8.0\%}  \\
    \midrule
    all         & \multicolumn{2}{c}{22{,}511} & \multicolumn{2}{c}{1{,}744} & \multicolumn{2}{c}{7.7\%} \\
    \bottomrule
    \end{tabular}
\end{table}

\begin{figure*}[t]
    \centering
    \includegraphics{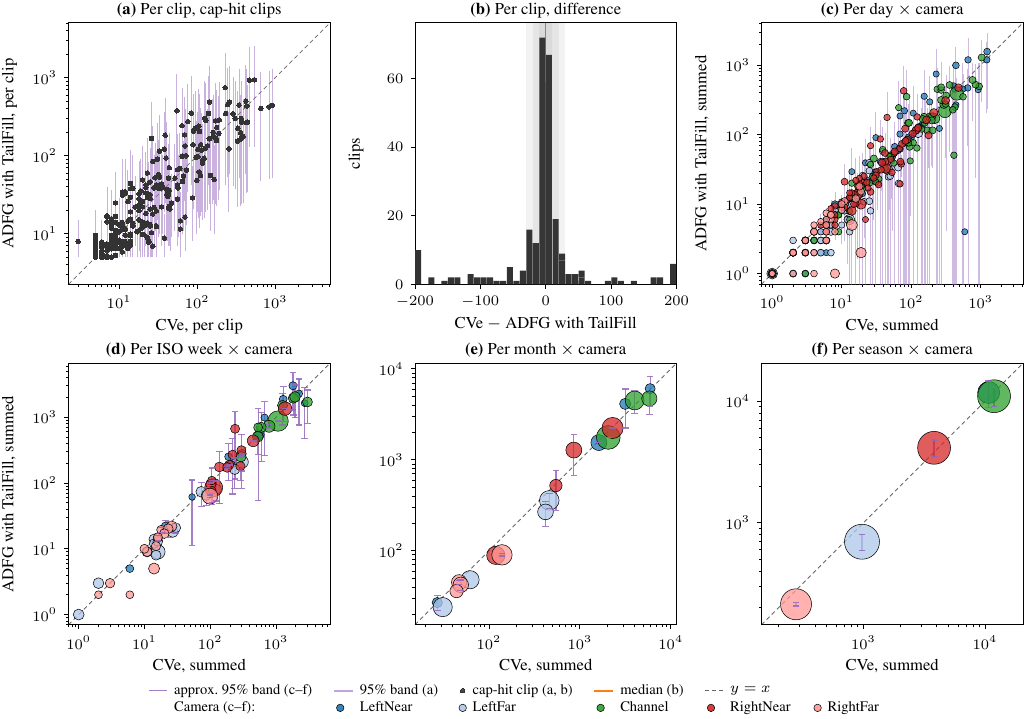}
    \caption{\textbf{CVe and ADFG-$F$-cap-corrected counts differ by 56\% (nMAE) per clip but agree to 0.5\% over the season.} 
    The ADFG count is the raw ADFG total, or on $F$-cap clips the \Correction count: the mean count of the model's simulations, 
    with the middle 95\% of those simulations as its confidence interval (\cref{sec:fcap-correction,fig:fcap-error-bars-calibration}). 
    Purple bars are those 95\% confidence intervals.
    CVe is on $x$-axis throughout. 
    \textbf{(a,\,b)}~The 259 cap-hit clips: (a) per clip, 91\% of CVe counts fall inside the ADFG-simulated band; 
    (b) the difference between the $F$-cap-simulations mean and the CVe count per clip.
    \textbf{(c--f)}~All 1{,}744 paired clips summed per camera and day, week, month, and season. 
    nMAE (\cref{sec:methods-metrics}, CVe as the reference) falls from 56\% per clip to 38\% per camera-day, 25\% per camera-week, 14\% per camera-month, and 9\% per camera-season.}
    \label{fig:acceptable_variance}
\end{figure*}

\section{Fish Crossing Statistical Model, Detailed}
\label{sec:stats_supp}

\begin{figure}[t]
    \centering
    \includegraphics{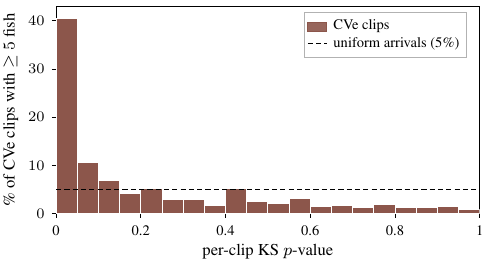}
    \caption{\textbf{Arrival times within a clip are not uniform.}
    Per-clip $p$-values of a Kolmogorov--Smirnov test against uniform arrival times, over the 587 CVe clips with at least five fish.
    Clips in the leftmost bar ($p<0.05$) reject uniform arrivals.
    If fish arrived independently at a constant rate, every bar would hold 5\% of the clips (dashed line).
    Instead, the leftmost bar holds 41\%.}
    \label{fig:uniformity}
\end{figure}

\begin{figure}[t]
    \centering
    \includegraphics{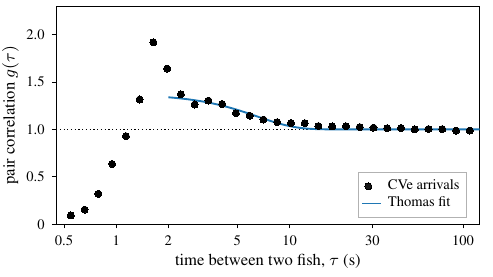}
    \caption{\textbf{Fish arrive in clusters.}
    Pair correlation $g(\tau)$ of CVe click times, pooled over the 420 clips with at least 10 fish.
    $g = 1$ (dotted) means two fish $\tau$ apart are exactly as common as under independent arrivals;
    $g > 1$ means they are more common, so fish bunch.
    The Thomas fit (\cref{eq:thomas}) uses only pairs at least 2\,s apart, since closer pairs might be an artifact of bunched click timing.}
    \label{fig:dispersion}
\end{figure}

\begin{figure*}[t]
    \centering
    \includegraphics{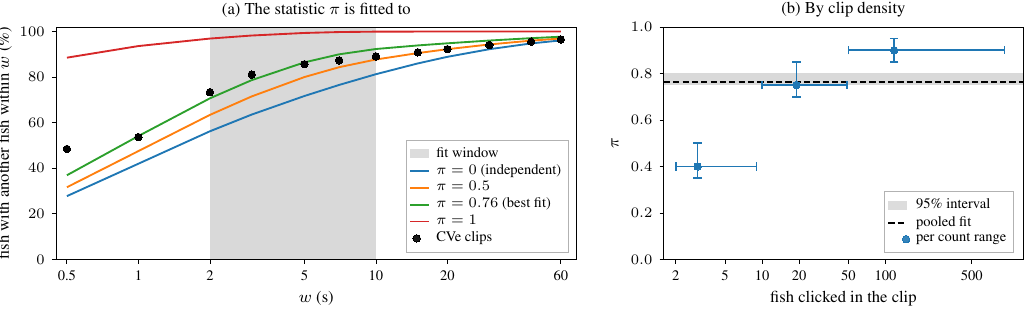}
    \caption{\textbf{Three fish in four arrive with a cluster-mate ($\pi = 0.76$), and the share rises with clip density.}
    \Correction does not use the pooled value of 0.76. It uses $\pi(\lambda)$, a line fit through the three density-specific values of (b), evaluated at each clip's crossing rate $\lambda$ (\cref{sec:stats_supp}).
    We fit $\pi$ (\cref{eq:pi}) on the 899 CVe clips with two or more fish.
    The fit matches one number, the share of fish with another fish within $w$ seconds, for $w$ from 2 to 10s (shaded).
    Outside the shaded window the curves are the same model, not refitted. Below 2s click timing may influence the data,
    and above 10s nearly every fish has a neighbor whatever $\pi$ is.
    \textbf{(a) Best-fit $\pi$ when fit to 2-10s windows}. That statistic for the clips (points) and for the cluster model simulated on the same clips at four values of $\pi$.
    \textbf{(b) Fish densities have different $\pi$ values}. $\pi$ fitted separately to clips with 2--9, 10--49, and 50+ fish.
    Each point sits at the median fish count of its range (3, 19, and 118 fish).
    The horizontal bar spans the range's limits and the vertical bar the fits at $\sigma = 2$ to 5s.
    The dashed line and band are the pooled fit and its 95\% interval.}
    \label{fig:pi-variation}
\end{figure*}

This section gives the measurements behind the \Correction confidence interval (band) of \cref{sec:fcap-correction}. 
This section discusses that arrival times within a clip are not uniform (\cref{fig:uniformity}), 
that a cluster process with a group spread $\sigma$ best describes the arrival times (\cref{eq:thomas}, \cref{fig:dispersion}), 
and how we find the share of fish with a group-mate, $\pi$, which depends on fish density (\cref{eq:pi}, \cref{fig:pi-variation}). 
We create a statistical model of fish arrival and use the resulting model to create synthetic arrivals from the $F$-cap clips.
These synthetic arrivals result in our predicted mean and confidence intervals for the $F$-cap-corrected annotations.

\textbf{Within a clip, fish arrive in clusters.}
Fish do not arrive independently. Roughly three of four arrive within a few seconds of another fish.
This matters for the labels. 
\Correction (\cref{sec:fcap-correction}) estimates a count from the part of a clip the reviewer watched to the whole clip, and two things set how wide the error bar on that count has to be.
The first is how much of the clip is left unwatched, which the protocol decides for us and which we can simply read off. 
The second is whether fish cross independently. 
We measure this. 
If they cross one at a time, independently of one another, the unwatched part should be close to its $T/t_F$ expected number (i.e. a simple extrapolation based on how much time is left in the clip). 
If they cross in groups, the same expected number should have a wider confidence interval. 
Before calculating any interval, we measure how fish are spread in time.

The measurements are timestamps. 
Each CVe click is roughly the moment one fish crosses the center. 
So, a clip with $n$ fish gives $n$ moments between 0 and the clip length. 
The standard model for such times is a Poisson process: fish cross at some rate, and each crossing is independent of the others. 
If that rate is constant over the clip, the model predicts the shape of the times themselves. 
Given that a clip holds $n$ fish, those $n$ times behave like $n$ independent draws from a uniform distribution over the clip, for any rate. 
So, we test this uniformity assumption.

\begin{figure}[t]
    \centering
    \includegraphics{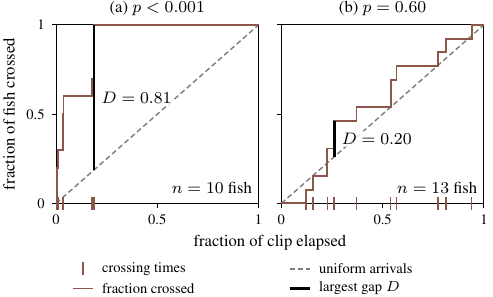}
    \caption{\textbf{What one Kolmogorov--Smirnov $p$-value measures.}
    Two CVe clips.
    The ticks along the bottom are the clip's crossing times as a fraction of the clip. 
    The staircase records the fraction of the clip's fish that have crossed by each moment.
    Uniform arrivals would follow the dashed diagonal.
    $D$ is the largest vertical gap between the staircase and the diagonal, and $p$ is the probability that uniform arrivals would produce a gap at least this large.
    (a) All fish crossed in the first fifth of the clip, so the staircase leaves the diagonal, $D$ is large and the test rejects.
    (b) Fish spread over the clip, so the staircase hugs the diagonal and the test does not reject.}
    \label{fig:ks-example}
\end{figure}

We test uniformity with the one-sample Kolmogorov--Smirnov test \cite{massey1951kolmogorov}.
The test asks one question of each clip: do its crossing times look like $n$ points dropped at random along the clip, or do they bunch?
For a clip of length $T$ with crossing times $t_1, \dots, t_n$, divide each time by $T$ so that the times run from 0 to 1.
Then draw the staircase that records, at each moment, the fraction of the clip's fish that have crossed so far. 
This is the empirical cumulative distribution of the $t_i/T$.
Under uniform arrivals that staircase hugs the diagonal from $(0,0)$ to $(1,1)$, which is the cumulative distribution of the uniform law on $[0,1]$: 30\% of the way through the clip, about 30\% of the fish should have crossed.
The statistic $D$ is the largest vertical gap between the staircase and the diagonal.
If a clip has 10 fish and all 10 fish cross in the first minute, the staircase reaches 1 while the diagonal is still at 0.1, so $D = 0.9$.
The $p$-value is the probability that $n$ uniform times would produce a gap at least this large.
A small $p$ says that random scatter almost never looks this bunched.
\cref{fig:ks-example} works through the test on two clips.

To test for uniformity, we require clips to have at least five fish in them. 
This leaves 587 of the 1{,}752 CVe-annotated clips.
The test assumes continuous data, but clicks in the same frame are exact ties, so we spread all ties out by a small epsilon.

We reject at the 5\% level, $p < 0.05$.
In \cref{fig:uniformity}, each of the 587 clips contributes one $p$-value, and the $p$-values are sorted into twenty bins each 0.05 wide.
If fish arrivals are uniform, the $p$-value is by construction a random number uniformly distributed on $[0, 1]$.
This would look like a flat histogram over the bins, where each 0.05-wide-bin held 5\% of the clips.
This uniform arrivals is depicted by the dashed line in \cref{fig:uniformity}. Non-conformity to the dashed-line also indicates the level of rejection.
We can see that the $p<0.05$ bin holds 41\% of the 587 clips -- fish arrivals are not uniform.

We model the arrivals with a two-step process modeled by 2 parameters.
First, group centers are independently scattered along the clip at rate $\kappa$.
Each center then produces $m$ fish on average, and each of those fish is offset from its center by a Gaussian with standard deviation $\sigma$. 
This is the Thomas process \cite{thomas1949generalization}, introduced for ecological counts that clump more than Poisson allows. 
Its structure matches how fish cross the center line -- groups are unrelated to one another, and the fish in a group cross within a few seconds. 
It also separates the three things the $F$-cap extrapolation needs, namely (1) how often groups arrive, (2) how many fish they hold, and (3) how tightly they stay together.

We fit the Thomas process to the pair correlation $g(\tau)$. 
Take any two fish in the same clip and call the time between their crossings $\tau$. 
The pair correlation counts how many pairs of fish in a clip are $\tau$ seconds apart, relative to how many a constant-rate Poisson process with the same number of fish would give. 
It equals 1 when arrivals are independent, and rises above 1 when fish bunch. 
The Thomas process has a closed form for it,
\begin{equation}
  g(\tau) = 1 + \frac{1}{2\sqrt{\pi}\,\sigma\kappa}
  \exp\!\Big(-\frac{\tau^{2}}{4\sigma^{2}}\Big).
  \label{eq:thomas}
\end{equation}
Fitting \cref{eq:thomas} to the pairs at least 2\,s apart ($\tau \geq 2$\,s) gives $\sigma = 3.25$\,s and $m = 1.9$ fish per group. 
We drop the pairs closer than 2\,s because the shape of $g$ there could be an artifact of CVe clicking in bursts (\cref{sec:scs}). 
A rate that rises and falls within the clip would also make arrival times non-uniform while keeping them independent.
Dividing $g$ by the pair correlation of such a drifting rate (each clip's rate smoothed over 60\,s) and refitting gives $\sigma = 2.96$\,s and $m = 1.7$, so the excess at 2--15\,s is clustering, not drift.
Groups are compact in space as well as in time.
Two fish that cross one after the other, less than 1\,s apart, are a median of 0.50\,m apart in distance from the sonar.
If we shuffle the distances among the fish of each clip, the same pairs are a median of 0.91\,m apart.
So fish that cross together swim about half as far apart as chance would give.

If the Thomas groups held a Poisson number of fish with mean $m = 1.9$, 15\% of fish would be alone, 28\% paired, and 57\% in groups of three or more.
That split is an assumption about group sizes, not a measurement, so we fit the share of fish with a group-mate directly in the geometric model of \cref{eq:pi} below, which gives 24\% alone, 24\% paired, and 52\% in groups of three or more.

A single parameter, $\pi$, measures how clustered arrivals are.
The Thomas fit describes the groups themselves. 
Its $\sigma$ says how far apart in time the fish of one group cross, and its $m$ says how many fish an average group holds. 
Neither answers the question the extrapolation actually asks, which is what share of the fish are in a group at all. 
So, we fit one further number, $\pi$. 
We simulate each clip with its own fish count $n_i$ and length $T_i$. 
We uniformly place group centers over the clip and offset every fish from its center by a Gaussian with $\sigma = 3.25$\,s. 
Group sizes $K$ are geometric,
\begin{equation}
\begin{aligned}
  P(K = k) &= (1-q)\,q^{k-1}, \quad k \geq 1,\\
  \pi &= 1 - (1-q)^{2}.
\end{aligned}
\label{eq:pi}
\end{equation}
Here $\pi$ is the share of fish that arrive with at least one group-mate rather than alone. 
$\pi = 0$ means independent arrivals and $\pi = 1$ means no fish arrives by itself. 

We fit $\pi$ to the share of fish whose nearest other fish is within $w$ seconds, for $w \in \{2, 3, 5, 7, 10\}$. 
A fish needs a second fish in its clip to have a nearest neighbor, so the fit pools the 899 CVe-annotated clips (of 1{,}752) with at least two clicked fish (27{,}399 fish total). 
For each $\pi$ on a grid from 0 to 1 in 0.05 increments, we simulate every clip six times and compare the simulated share with the observed one. 
The root-mean-square error over the five windows has a single minimum, 2.6\%, and interpolating around it gives the fit.
One value fits all of them: $\pi = 0.76$, so about three fish in four have a group-mate (\cref{fig:pi-variation}a). 

The fitted model lands close to the CVe-clip data (\cref{fig:pi-variation}a). 
In all of the CVe-clip data, 73\% of fish have another fish arrive/cross within 2-seconds.
The fitted model's simulation with each clip's count and length gives 70\% of fish having such a group-mate-pairing.
Meanwhile, simulating $\pi=0$ (independent arrivals) with the same clip counts and lengths gives 56\%.

$\pi$ is not one constant of the river. 
It rises with density (\cref{fig:pi-variation}b). The best-fitting $\pi$ is 0.40 on clips with 2--9 fish, 0.75 with 10--49, and 0.90 with 50+. 
It is highest on the dense cameras (0.85 on LeftNear and Channel) and lowest on the sparse ones (0.40 on LeftFar, 0.30 on RightFar).
\Correction therefore does not use the pooled value of 0.76.
It uses a $\pi$ that rises with the clip's crossing rate $\lambda$ (fish per second).
We fit a line in $\log\lambda$ through the logit of the three density-bin values above, which gives $\operatorname{logit}\pi(\lambda) = 2.64 + 0.61\log\lambda$, and we clip $\pi(\lambda)$ to $[0.02, 0.95]$.

\begin{figure}[t]
    \centering
    \includegraphics{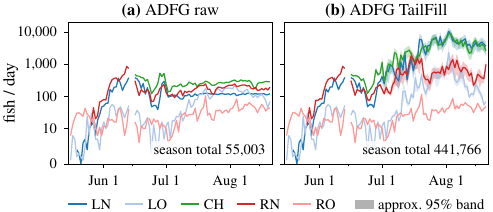}
    \caption{\textbf{\Correction restores the late-season peak that the $F$-cap flattens.}
    Daily ADFG counts per camera over all 22{,}511 annotated clips, \textbf{(a)} raw and \textbf{(b)} the \Correction mean with an approximate 95\% band per camera.
    Counts are clip totals (up + down).
    The cap stops marking small fish after the $F$th, so raw counts flatten from July on (\cref{sec:fcap}).}
    \label{fig:fcap-daily-by-camera}
\end{figure}

\begin{figure}[t]
    \centering
    \includegraphics{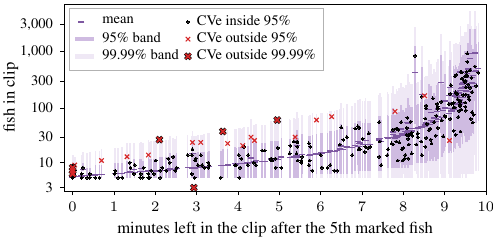}
    \caption{\textbf{\Correction counts on $F$-cap clips come with confidence intervals.} The ADFG annotator stops annotating small fish after the $F$th fish, so on $F$-cap clips we estimate the true total with a statistical model of fish arriving in clusters (\cref{sec:fcap-correction}).
    To test the statistical model, we compare its estimates with full CVe counts on the 259 $F$-cap clips that have complete CVe annotations.
    Each clip sits at the time left in it after the $F$th fish is marked; the less of the clip the annotator watched, the wider the band.
    The band is the model's 95\% interval over its simulated counts.
    The band contains the CVe count on 91\% of clips (median width 48 fish), close to the intended 95\%.
    We train and evaluate with this mean count and with this confidence interval in our experiment.}
    \label{fig:fcap-error-bars-calibration}
\end{figure}

\textbf{\Correction: building the count and the confidence intervals.}
We get the count and the confidence interval of each $F$-cap clip with \Correction, which keeps the reviewer's first $F$ marks and fills in the tail of the clip, after the $F$-th mark, with simulated arrivals.
We build 13 million synthetic clips with the geometric cluster model (Supp.~\cref{eq:pi}).
To build one, we pick a fish rate. We drop group centers at random along the clip at that rate.
We give each center a random group size.
We spread the fish of each group around its center by $\sigma = 3.25$\,s, the group spread fitted in \cref{eq:thomas}.
The group sizes follow $\pi$, which depends on the fish rate (\cref{fig:pi-variation}b).
We use 130 fish rates, from 0.001 to 10 fish per second, and build 100{,}000 synthetic clips at each rate.
We build this set once and reuse it for every $F$-cap clip.
For one real $F$-cap clip, we look at when the reviewer marked the fifth fish.
We keep every synthetic clip whose fifth fish crossed in that same second.
Each kept synthetic clip stops 40\,s after its fifth fish.
We fill in the rest of the real clip's length with new groups drawn at that synthetic clip's fish rate.
The fill-in is random, so we do it 12 times per kept clip.
Each fill-in gives a total including the 5 marked fish plus the synthetic fish after the 5 marked fish.
The \Correction count is the mean of all totals, 12 per kept clip.
We calculate our confidence interval from the middle 95\% of totals.
This interval contains the CVe count on 91\% of the $F$-cap CVe clips (\cref{fig:fcap-error-bars-calibration}).
An interval that assumes fish arrive one by one contains it on only 74\%.
Over the season, \Correction restores the late-season peak that the cap flattens in the raw counts (\cref{fig:fcap-daily-by-camera}).

\section{\texorpdfstring{$F$-cap}{F-cap} estimates: comparing four approaches}
\label{sec:ci_approaches_supp}

\begin{figure*}[t]
    \centering
    \includegraphics{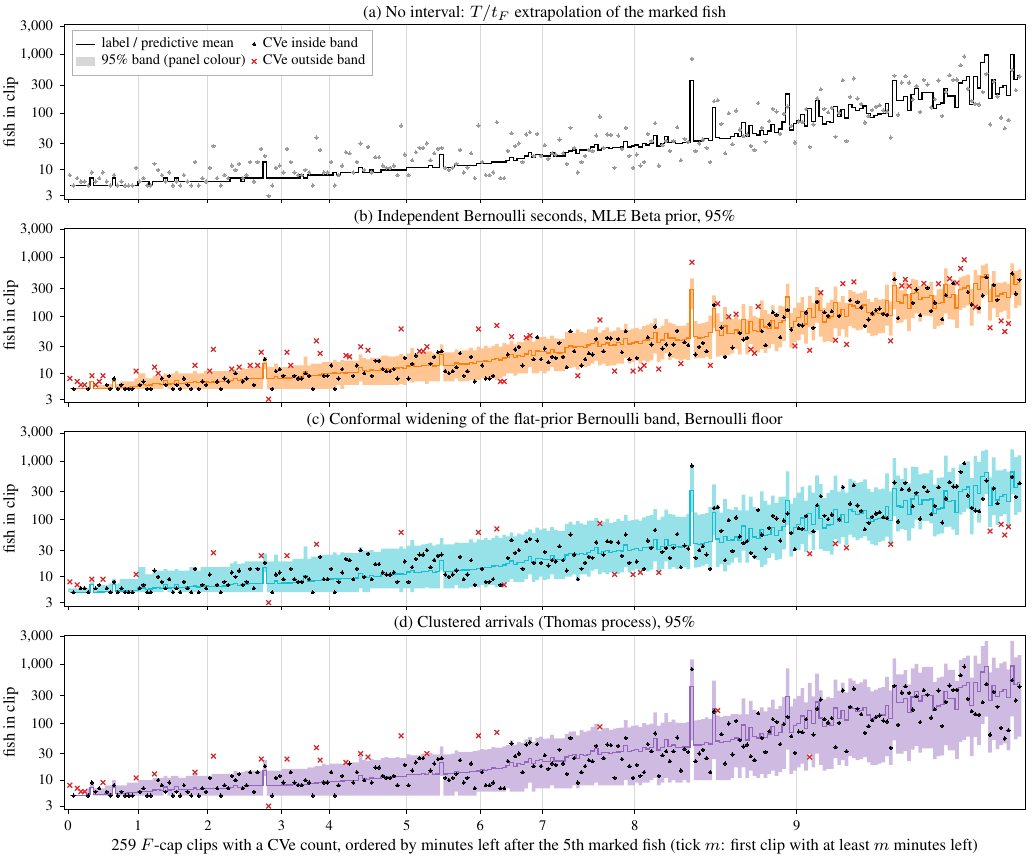}
    \caption{\textbf{Only the clustered and conformal bands hold the CVe count about as often as a 95\% band should.}
    The four $F$-cap labels on the 259 $F$-cap clips with a CVe count (grey dots).
    Clips are ordered by the time left after the fifth fish is marked, and the bands widen as that time grows.
    \textbf{(a)} The $T/t_F$ count, with no band.
    \textbf{(b)} Bernoulli band.
    \textbf{(c)} Conformal band.
    \textbf{(d)} Clustered band.
    Coverage and width of each band are in \cref{tab:ci_approaches}.
    Bands (b) and (c) were partly fitted on these clips.}
    \label{fig:ci_approaches_bands}
\end{figure*}

\begin{figure*}[t]
    \centering
    \includegraphics{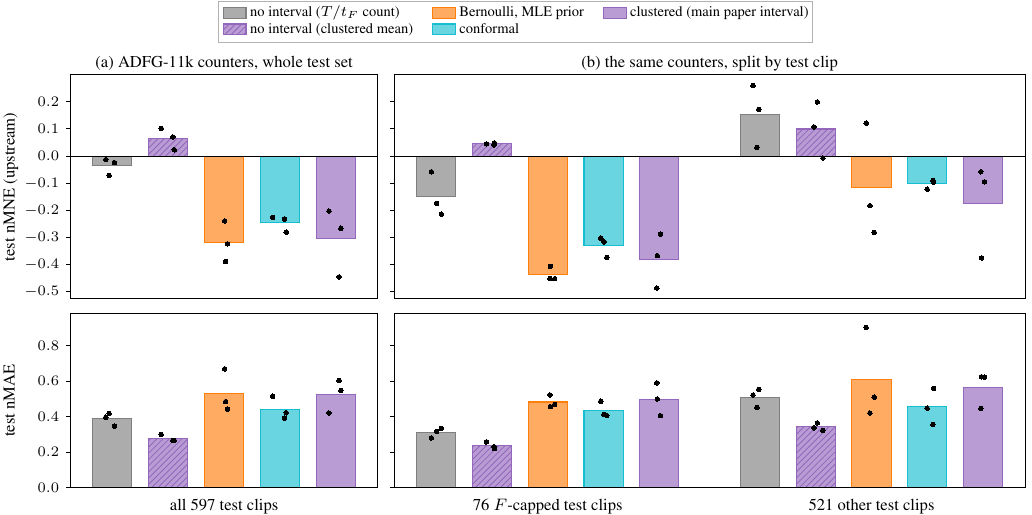}
    \caption{\textbf{Training on any of the three intervals makes the ADFG-11k counter undercount. Training the count loss on the clustered mean does not.}
    Test nMNE (top) and nMAE (bottom) of ADFG-11k counters trained with each $F$-cap label. Bars are the mean over three seeds and dots are single seeds.
    The hatched bar is the count loss on the clustered mean.
    \textbf{(a)}~The whole test set.
    \textbf{(b)}~The 76 $F$-cap test clips and the 521 others.
    The $T/t_F$ counter's near-zero net error in (a) hides an undercount on the first group and an overcount on the second.}
    \label{fig:ci_approaches_training}
\end{figure*}

On an $F$-cap clip the ADFG annotator marks the first $F{=}5$ small fish, at time $t_F$, and then stops. The clip runs to $T$.
The training label must say how many fish the whole clip held, or must only train on the segment of time when all fish were marked. 
We compare four ways of building that label,
first as estimates against the CVe counts of the 259 $F$-cap clips that have them (\cref{fig:ci_approaches_bands}),
then as training targets for \Method on ADFG-11k and ADFG-574 (\cref{fig:ci_approaches_training}, \cref{tab:ci_approaches}).
For these comparisons, we report nMNE and nMAE.
Every interval experiment uses the same corpus, recipe and seeds as the main interval experiment; only the bounds change.

\noindent\textbf{(1) No interval.} This is the simplest approach, which extrapolates the fish clicks purely by time:
$\hat N = \mathrm{round}(s\,T/t_F) + k$, per direction ($s$ small marks, $k$ kings, which are never capped).
s is the number of small marks (usually 5, because F=5 in the F-cap), T is the total length of the clip, $t_F$ is the 
time at which the $F$th small fish was clicked. 
It gives a number with no uncertainty. 
The count model trains on it with just the count loss and no interval loss.

\noindent\textbf{(2) Independent Bernoulli seconds, MLE prior.} 
We model every second of the clip as active (i.e. has a fish crossing) with probability $p$, independent of every other second. 
The watched window $[0, t_F]$ has $s_a$ active seconds and $t_F - s_a$ quiet ones.
These update a Beta$(a, b)$ prior on $p$, with $(a, b) = (2.27, 3.62)$ fitted as described next, to the
Beta$(a + s_a,\; b + t_F - s_a)$ posterior. Integrating over that posterior gives a beta-binomial prediction for the number $A$ of active seconds among the
$T - t_F$ unwatched ones. We convert active seconds to fish at the watched window's rate of $F/s_a$ fish per active second,
so the clip total is $F + k + (F/s_a)\,A$, and the band edges are this total at the 2.5\% and 97.5\% quantiles of $A$.

\noindent\textit{How the prior was fitted.} The prior is fitted by maximum likelihood to CVe counts, on a random half of the
259 $F$-cap clips. The clips are split randomly into 130 calibration clips that fit the prior and 129 held-out clips to score it.
The likelihood of $(a, b)$ on a calibration clip is the probability that the band's own predictive distribution puts on the clip's CVe count $y$. 

The model predicts active seconds, not fish, so we first turn the CVe count $y$ into active seconds.
The model's total is $F + k + (F/s_a)\,A$, so a total of $y$ corresponds to $A^\ast = \mathrm{round}\big((y - F - k)\,s_a / F\big)$ active seconds in the unwatched part of the clip.
A prior $(a, b)$ scores well on a clip when the clip's beta-binomial prediction gives $A^\ast$ a high probability.
We choose the $(a, b)$ that maximizes the mean log of this probability over the calibration clips.

The model cannot predict more fish than $F + k + (F/s_a)(T - t_F)$, the total when every unwatched second is active.
Four calibration clips have a CVe count above this ceiling, so no prior can give them any probability, and we remove them from the fit.

We search a $57 \times 61$ log-spaced grid with $a \in [0.03, 100]$ and $b \in [0.1, 10^4]$.
We then refine the best grid point in $(\log a, \log b)$ with the Nelder--Mead simplex method \cite{nelder1965simplex}, using the SciPy implementation \cite{virtanen2020scipy}.
The result is Beta$(2.27, 3.62)$.

The coverage in \cref{fig:ci_approaches_bands}b is measured on all 259 clips, and 130 of them fitted the prior.
So that coverage is partly in-sample, like the conformal band's.

\noindent\textbf{(3) Conformal band on the Bernoulli estimate.} The flat-prior Bernoulli 95\% band $[\ell, h]$ covers the CVe count on only 72.6\% (188 of 259) of the $F$-capped clips.
57 CVe counts are above the band, 14 CVe counts are below it. We widen it with conformal prediction, which sets the band width empirically.
We measure how wrong the band actually is on clips whose true count is known, and widen it just enough to cover 95\% of them.
The width $w = h - \ell$ is not fitted. It is each clip's own Bernoulli band width, so it differs from clip to clip.
The one number we fit is the multiplier $\hat q$, which is shared by all clips.
On each of 136 CVe $F$-cap clips from train days, we measure how far the CVe count falls outside $[\ell, h]$, in units of that clip's $w$.
The 95th percentile of that distance is $\hat q = 1.0$.
Widening each side by $\hat q\,w$, which is one band width, to $[\ell - w,\; h + w]$, would have caught 95\% of these counts.
We widen only the top, so the conformal band is $[\ell,\; h + w]$.
Widening the bottom pushes the lower bound to zero on 87\% of clips, and a lower bound of zero would let the counter predict zero fish without penalty.
 The training band becomes $[\ell,\; h + \hat q w]$.

\noindent\textbf{(4) Clustered arrivals, \Correction.} This is the geometric clustered-arrivals band of \cref{sec:fcap-correction} (\cref{sec:stats_supp}).
Simulated clips are drawn with geometric group sizes and with $\pi$ rising with density, kept when their
$F$-th fish falls in the clip's second $t_F$, and filled in to $T$. The middle 95\% of the totals is the band.
The mean of the same simulated totals is also a single number. The \emph{clustered mean} experiment trains the count loss on it
in place of $T/t_F$, with the count-only experiment's corpus, recipe and seeds.

\noindent\textbf{As estimates, the clustered and conformal bands are calibrated and the Bernoulli band is not.}

\noindent\textbf{As training targets on ADFG-11k, every interval makes the counter undercount. The clustered mean, used as a count, does not.}
On ADFG-11k (2{,}484 $F$-cap train clips, 24\% of the corpus), the count-only counter scores $-0.04$ nMNE.
Each interval experiment scores lower: Bernoulli-MLE (w=29) nMNE $-0.32$, clustered (w=45) nMNE $-0.30$, conformal nMNE (w=54) $-0.25$.
Narrower bands undercount slightly more, but the differences are within seed noise ($\sigma \in [0.03, 0.13]$).
The count-only experiment's near-zero nMNE is partly cancellation. It undercounts the 76 $F$-capped test clips ($-0.15$),
which hold 63\% of the test set's net upstream fish, and overcounts the other 521 ($0.15$).
Every interval experiment undercounts the $F$-capped clips more, by $-0.33$ to $-0.44$ (\cref{fig:ci_approaches_training}b).
The hinge is zero anywhere inside the band, so nothing pushes a band clip's prediction above the floor,
while thousands of empty train clips push every prediction down.

The last counter keeps the count loss and has no interval loss. It only changes the label of the $F$-cap train clips from $T/t_F$ to the \Correction mean.
Compared to CVe counts on corresponding clips, the \Correction means summed are 25\% larger.
With $T/t_F$ labels the counter undercounts the $F$-capped test clips (nMNE $-0.15$) and overcounts the other 521 (nMNE $0.15$).
With $T/t_F$ labels, the counter has nMAE $0.39 \pm 0.04$.
With \Correction-mean labels, the count model overcounts both groups slightly (nMNE $0.05$ for $F$-cap clips and nMNE $0.10$ for others).
For \Correction-mean labels, the counter has nMAE $0.28 \pm 0.02$.

On ADFG-574, which has only 134 $F$-cap train clips, training on the \Correction mean instead of $T/t_F$ improves nMNE from $-0.16 \pm 0.01$ to $-0.02 \pm 0.03$
and nMAE from $0.44 \pm 0.03$ to $0.35 \pm 0.03$.
\textbf{None of the intervals (\cref{fig:ci_approaches_bands}) improves on the $T/t_F$ counter beyond seed noise, in nMNE or in nMAE (\cref{fig:ci_approaches_training}, \cref{tab:ci_approaches}).}

\begin{table*}[t]
    \centering
    \small
    \setlength{\tabcolsep}{3pt}
    \caption{\textbf{$F$-cap labels as estimates and as training targets.}
    Coverage and median width of the 95\% band on the 259 CVe $F$-cap clips. Median band width on the
    2{,}484 ADFG-11k $F$-cap train clips. Reports test nMNE and nMAE, mean $\pm$ s.d.\ over kept seeds (number of seeds, the same for both metrics).
    The two no-interval rows train the count loss on the $F$-cap clips' $T/t_F$ count or on the clustered process's mean total.
    Numbers in \tabtwo{green} are the results of \cref{tab:baselines}.
    On ADFG-574 the $T/t_F$ and conformal rows are the runs of \cref{tab:all_results}.}
    \label{tab:ci_approaches}
    \begin{tabular}{lccccccc}
    \toprule
                         & \multicolumn{2}{c}{259 CVe clips} & train & \multicolumn{2}{c}{test nMNE} & \multicolumn{2}{c}{test nMAE} \\
    \cmidrule(lr){2-3}\cmidrule(lr){5-6}\cmidrule(lr){7-8}
    label                & cover & width & width & ADFG-11k & ADFG-574 & ADFG-11k & ADFG-574 \\
    \midrule
    no interval ($T/t_F$) & ---    & ---  & ---  & $-0.04 \pm 0.03$ (3) & $-0.16 \pm 0.01$ (3) & $0.39 \pm 0.04$ & $0.44 \pm 0.03$ \\
    no interval (\Correction mean) & --- & --- & --- & \tabtwo{$0.07 \pm 0.04$ (3)} & \tabtwo{$-0.02 \pm 0.03$ (3)} & \tabtwo{$0.28 \pm 0.02$} & \tabtwo{$0.35 \pm 0.03$} \\
    Bernoulli, MLE prior  & 70.3\% & 31   & 29   & $-0.32 \pm 0.08$ (3) & $-0.19 \pm 0.06$ (3) & $0.53 \pm 0.12$ & $0.40 \pm 0.10$ \\
    conformal             & 89.6\% & 58   & 54   & $-0.25 \pm 0.03$ (3) & $-0.28 \pm 0.07$ (3) & $0.44 \pm 0.06$ & $0.43 \pm 0.05$ \\
    clustered (\Correction) & 90.7\% & 48   & 45   & $-0.30 \pm 0.13$ (3) & $-0.15 \pm 0.07$ (3) & $0.52 \pm 0.09$ & $0.43 \pm 0.07$ \\
    \bottomrule
    \end{tabular}
\end{table*}

\section{Additional Splits details}
\label{sec:splits_supp}

\begin{figure*}
    \centering
    \includegraphics{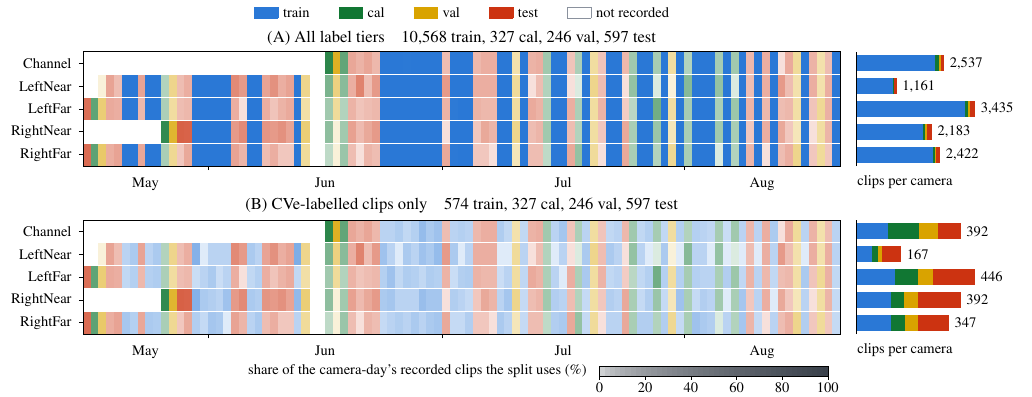}
    \caption{Train, Val, Calibration, Test splits defined by date for a set of data trained on CVe-annotated clips, trained on corresponding ADFG-annotated clips, and
    trained on a larger corpus of 11k ADFG-annotated clips.}
    \label{fig:splits_camera_date}
\end{figure*}

\begin{figure}[t]
    \includegraphics{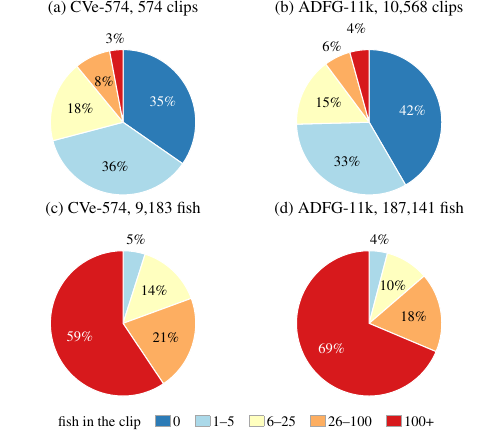}
    \caption{\textbf{Small, Large training sets have majority sparse clips, yet the dense clips contain the majority of fish.}
    Each training set by clips \textbf{(a,\,b)} and by fish \textbf{(c,\,d)} in the same count buckets, cool for sparse and warm for dense. (d) uses the $F$-cap-corrected counts.
    The two sets have nearly the same shape.
    A uniformly sampled epoch therefore spends most of its updates on clips that carry few of the fish, which motivates sampling by count (\cref{sec:mass_data_sampling_app}).}
    \label{fig:trainset-counts}
\end{figure}

\begin{figure}[t]
    \centering
    \includegraphics{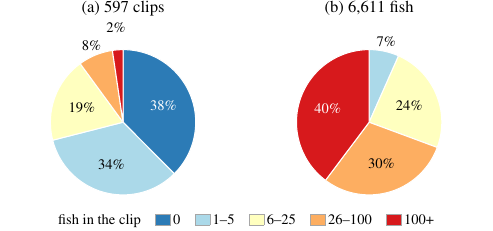}
    \caption{\textbf{The test set is mostly sparse clips, but most of its fish are in the few dense ones.}
    The 597 test clips, every label an exact CVe count, by clips \textbf{(a)} and by fish \textbf{(b)} in the buckets of \cref{fig:trainset-counts}.
    38\% of the clips are empty, while the 2\% holding 100 or more fish carry 40\% of the fish.}
    \label{fig:testset-composition}
\end{figure}

\noindent\textbf{Splitting by day across the whole season also keeps the density mix the same in every split.}
We split by day so that clips from the same day, which share river conditions and often the same fish, never fall in different splits.
Spanning the whole season has a second benefit.
Fish density rises 50-fold from May to August (\cref{tab:test-by-month}), and a counter's bias depends on the density of the clips it is scored on (\cref{tab:density_bins}).
A split by date range, \eg training on May--July and testing on August, would confound counter error with that shift.

\begin{table}[t]
\centering
\footnotesize
\caption{\textbf{Fish density in the test set rises 50-fold over the season.}
\Dataset test clips by month, with CVe counts.
Fish per minute assumes 10-minute clips.
Dense clips have at least 5 fish/min, the density at which the same-year CFC26-trained counter starts to undercount (\cref{tab:density_bins}).}
\label{tab:test-by-month}
\setlength{\tabcolsep}{4pt}
\begin{tabular}{@{}lrrrrrr@{}}
\toprule
Month & Days & Clips & Fish & Fish/clip & Fish/min & Dense clips \\
\midrule
May    & 6  & 178 & 125   & 0.7  & 0.07 & 0.0\% \\
June   & 10 & 199 & 2{,}067 & 10.4 & 1.04 & 2.0\% \\
July   & 9  & 135 & 1{,}452 & 10.8 & 1.08 & 3.7\% \\
August & 6  & 85  & 2{,}978 & 35.0 & 3.50 & 16.5\% \\
\bottomrule
\end{tabular}
\end{table}

\begin{table}[t]
\centering
\footnotesize
\caption{\textbf{The CFC26 counter undercounts dense clips more than the \Dataset counter.}
Error within bins of true fish per minute, each counter on its own test set, pooled over three seeds.
-- = no fish in this bin.
The lower block is the YOLOv5 + ByteTrack pipeline trained on CFC26's Kenai boxes, scored on both test sets.
Tested same-year, it has almost no error.
On \Dataset it reads the dense clips better than the count model and overcounts the near-empty ones.
}
\label{tab:density_bins}
\setlength{\tabcolsep}{2pt}
\begin{tabular}{@{}l rrrr rrrr@{}}
\toprule
& \multicolumn{4}{c}{CFC26 Kenai} & \multicolumn{4}{c}{\Dataset} \\
\cmidrule(lr){2-5}\cmidrule(l){6-9}
Fish/min & Clips & \makecell{nMNE\\(up)} & \makecell{nMANE\\(up)} & nMAE & Clips & \makecell{nMNE\\(up)} & \makecell{nMANE\\(up)} & nMAE \\
\midrule
\multicolumn{9}{@{}l}{\emph{\Method, trained same-year}} \\
0--0.5 & 1 & -- & -- & -- & 409 & $1.06$ & $0.52$ & 1.11 \\
0.5--2 & 4 & $-0.40$ & $-0.33$ & 0.46 & 103 & $0.10$ & $0.09$ & 0.27 \\
2--5 & 47 & $0.01$ & $-0.07$ & 0.46 & 62 & $0.07$ & $0.07$ & 0.26 \\
5--10 & 90 & $-0.08$ & $-0.08$ & 0.35 & 9 & $0.04$ & $0.04$ & 0.23 \\
10--20 & 79 & $-0.16$ & $-0.16$ & 0.27 & 9 & $0.08$ & $0.08$ & 0.20 \\
20--60 & 26 & $-0.37$ & $-0.37$ & 0.38 & 5 & $-0.13$ & $-0.13$ & 0.18 \\
\midrule
\multicolumn{9}{@{}l}{\emph{YOLOv5\cite{yolov5} + ByteTrack\cite{bytetrack}, trained on CFC26 Kenai boxes}} \\
0--0.5 & 1 & -- & -- & -- & 409 & $9.25$ & $7.35$ & 36.26 \\
0.5--2 & 4 & $0.00$ & $0.00$ & 0.00 & 103 & $-0.18$ & $-0.18$ & 0.38 \\
2--5 & 47 & $-0.01$ & $-0.07$ & 0.16 & 62 & $-0.07$ & $-0.07$ & 0.15 \\
5--10 & 90 & $0.00$ & $0.00$ & 0.04 & 9 & $-0.01$ & $-0.01$ & 0.10 \\
10--20 & 79 & $-0.02$ & $-0.02$ & 0.02 & 9 & $0.01$ & $0.01$ & 0.13 \\
20--60 & 26 & $-0.02$ & $-0.02$ & 0.04 & 5 & $0.06$ & $0.06$ & 0.11 \\
\bottomrule
\end{tabular}
\end{table}

\begin{figure*}[t]
    \centering
    \includegraphics{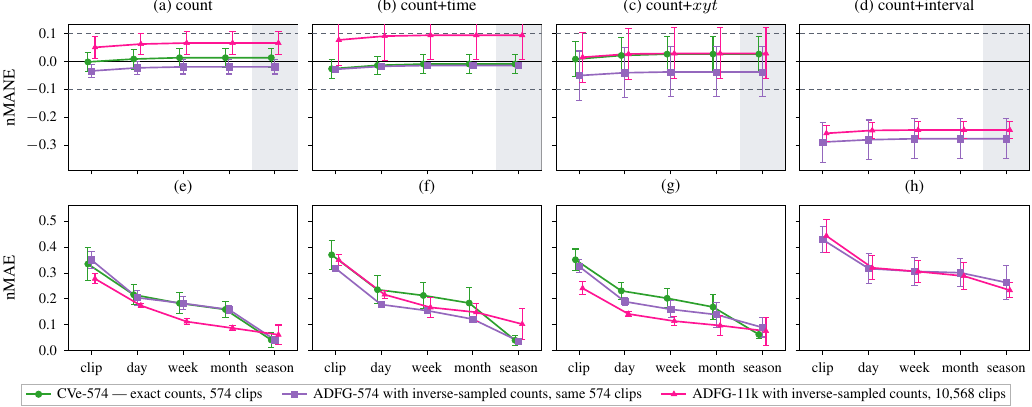}
    \caption{\textbf{nMANE is stable across time scales; nMAE falls.} Predictions and ground truth are summed within each clip, day, week, month, and season, then re-scored.
    Columns are supervision levels; lines are training sets. Mean $\pm$ s.d.\ over seeds. At the season scale nMANE equals nMNE by definition (shaded).
    The ADFG count lines train on \Correction counts.
    The ADFG count+time and count+$xyt$ lines also train the count on \Correction\ counts and stop the time and $xyt$ losses at $t_F$. ADFG-574 count+time is one seed.}
    \label{fig:ladder-supervision}
\end{figure*}

\section{Foreground posteriors}
\label{sec:posteriors_supp}
This section gives the three per-pixel foreground posteriors that \Method reads instead of raw brightness (\cref{sec:crosscount}).

\noindent \textbf{Probability of pixels as fish}.  
We first convert every video to a 3-channel foreground posteriors of pixels being fish. 
The three channels correspond to three timescales.

Let $I_t$ be the spatially smoothed intensity of a pixel at frame $t$.
Let $\mu,\sigma$ be that pixel's mean and standard deviation, re-estimated every N frames
(N defaults to 512). Let $z\in\{0,1\}$ be the per-pixel latent label, where z=1
indicates foreground (fish) and z=0 indicates background.

\noindent\underline{Green channel}: $s=I_t$ (instantaneous movement).
The background likelihood is a Gaussian $\mathcal{N} (\mu, \sigma^2)$.

\noindent\underline{Red channel}: $s=|I_t - \mu | + | I_t - I_{t-1} | + | I_t - I_{t+1} |$ (short-term motion). 
The background likelihood is a half-normal $\mathcal{N} (\mu, \sigma^2)$.

\noindent\underline{Blue channel}: $s=10\times$ the pixel's exponentially-weighted standard deviation over an M-frame window (M defaults to 10).
This models longer-term motion. We cap s $\in [0,240]$. The $10\times$ multiplier is meant to exaggerate the signal. The background likelihood is also a half-normal.

All posteriors are set to zero when $I_t < \mu$ to prevent motion detection in shadows.
The foreground prior is set to $\rho = P(z=1) = 10^{-2}$. 
The likelihood of s is set to $L(s) = P(s \mid z=1) = 10^{-2}$ for $s \in [150,250)$ and otherwise $\varepsilon$, encoding 
``the foreground is bright, but within a brightness band''. These are the same for all three channels.
The channels differ only in $s$ and the background likelihood $P(s \mid z=0)$.
We apply Bayes rule to each pixel's evidence value: 
\begin{equation}
    P(z=1 \mid s) = \frac{\rho L(s)}{\rho L(s) + (1-\rho)P(s \mid z{=}0)}
\end{equation}
The three posteriors are stacked as the three channels in an RGB image.
\textbf{We store these probability frames as one mp4 video per clip, and we will release the mp4s with the dataset.
The $xt$ and $yt$ space-time images that \Method reads (\cref{sec:crosscount}) were computed from these mp4s.}

\section{\Method training details}
\label{sec:counter_setup_supp}

\noindent\textbf{Architecture.} (\cref{fig:crosscount})
Each space-time image ($xt$ and $yt$) passes through its own three-layer 2D CNN
(32, 64, and 64 channels).
A temporal 1D CNN head turns each into a 64-dimensional embedding per time
step.
The head also sees the camera (an 8-dimensional learned embedding) and the
clip's range limits in meters.
Cross-attention fuses the two embeddings, and a small 1D head outputs the
upstream and downstream densities.

\noindent\textbf{Input.}
Frames are subsampled by an integer step to the rate closest to 5~fps, which gives 4 to 7~fps depending on the recording rate; the loss uses each clip's own rate.
Each training sample is one whole 10-minute clip.

\noindent\textbf{Loss.}
The count loss (\cref{eq:count}) weighs the log term twice the linear one.
The consistency and smoothness weights are $\lambda_{\text{mv}}=0.1$ and
$\lambda_{\text{tv}}=0.05$.
Variants add a per-frame click loss (weight 1.0), an interval loss on
$F$-cap clips, or mass sampling, which draws each clip with probability
proportional to $\sqrt{1+N}$ for $N$ fish.

\begin{figure*}
  \centering
  \includegraphics[width=\linewidth]{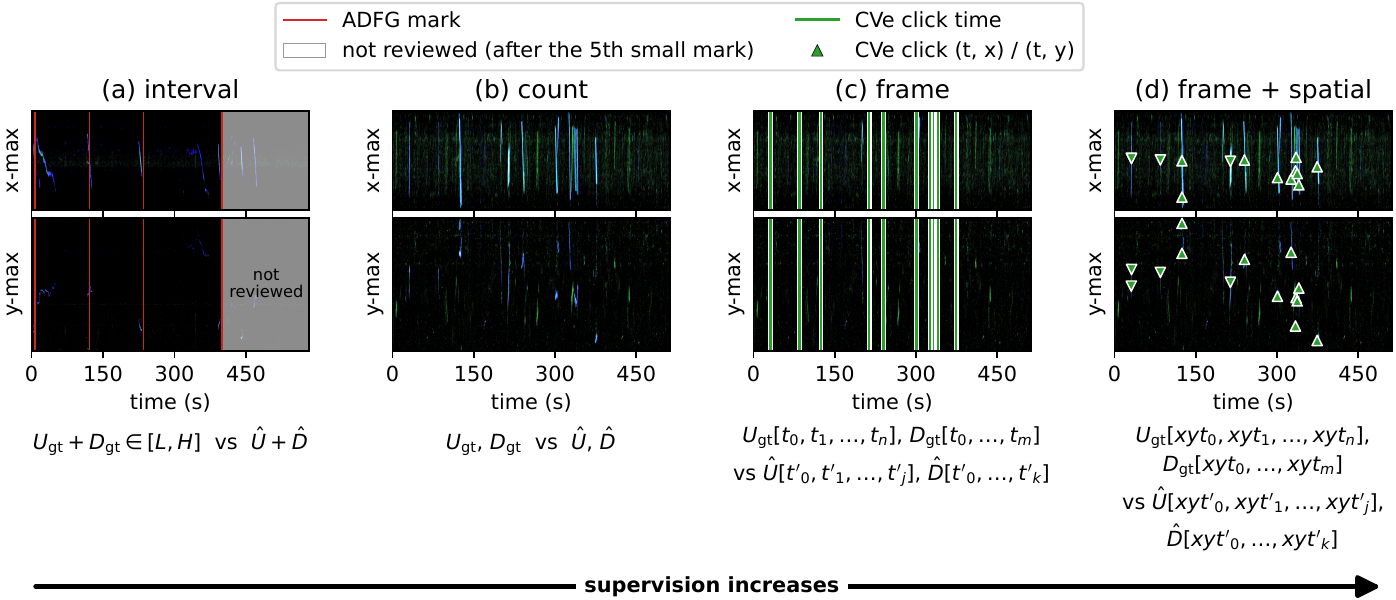}
  \caption{Count targets, ordered from the weakest supervision (a) to the strongest (d).}
  \label{fig:count_targets}
\end{figure*}

\noindent\textbf{Supervision variants.}
The count targets of \cref{sec:experiments} are drawn in \cref{fig:count_targets}.
The main text defines the count+interval, count+time and count+$xyt$ losses (\cref{sec:crosscount}). This paragraph adds the details it leaves out.

\noindent\textit{Count+time and count+$xyt$ losses.}
We place a Gaussian at each click because annotators differ in when they click a crossing (\cref{sec:annot-effects}).
The count+time target is the sum of these Gaussians over the click times.
For count+$xyt$, the $xt$ branch predicts the fish's $x$ position and the $yt$ branch its $y$ position, each with a small extra head on the first CNN, before fusion.
Each target is a Gaussian around the click's position ($\sigma=0.3$\,m), weighted in time by the count+time Gaussians, and it is trained with cross-entropy.
On $F$-cap clips the count loss covers the whole clip by default, and \cref{tab:all_results} marks the experiments where it stops at the 5th mark instead.

\noindent\textbf{Optimization.}
We use Adam with learning rate $3\!\times\!10^{-4}$, batch size 1, and
gradient-norm clipping at 1.0.

Batch size 1 is used to train without padding on varying-length, height, width clips.
Space-time images differ in height across cameras, so a larger batch would have to pad every clip to the largest one.
It is left as future work to explore this training strategy.

The learning rate halves after 5 epochs without validation improvement, down to $10^{-6}$.
The 574-clip sets train for up to 120 epochs, validated every epoch, with early-stopping patience 25 and no stopping before epoch 40.
The 10{,}568-clip set trains for up to 7 epochs, validated every 1{,}000 iterations, with patience 16 validations (about 1.5 epochs).
Both budgets are about 70k iterations.

\noindent\textbf{Model selection and seeds.}
We keep the checkpoint with the lowest validation nMAE, and early stopping
uses the same metric.
Every experiment uses the same validation clips, the 246 CVe-annotated clips on the 9 validation days.
The experiments differ in which label scores them.
CVe-574 and ADFG-11k experiments select on the CVe counts of these clips.
ADFG-574 experiments select on the ADFG counts of the same clips, so that they see no CVe label before the test set.
Each model is trained with three seeds, and we report their mean and
standard deviation.
Training is deterministic given the seed.
All bash commands to rerun experiments will be in the release code.

\section{Space-time image examples}
\label{sec:stimages_supp}
\begin{figure}
    \centering
    \includegraphics[width=\linewidth]{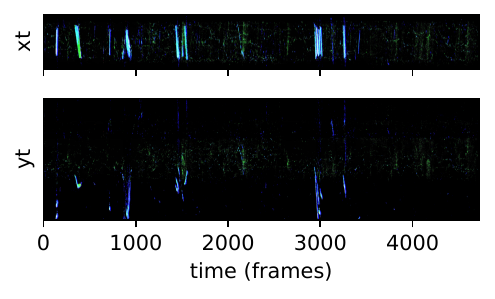}
    \caption{Sample of $xt$ and $yt$ images of the 3-channel background-subtracted frames. 
    Supplementary Materials \cref{fig:kymograph_bayes_supp} contains more examples}
    \label{fig:kymographs_bayes}
\end{figure}

\begin{figure*}
    \centering
    \includegraphics[width=\linewidth]{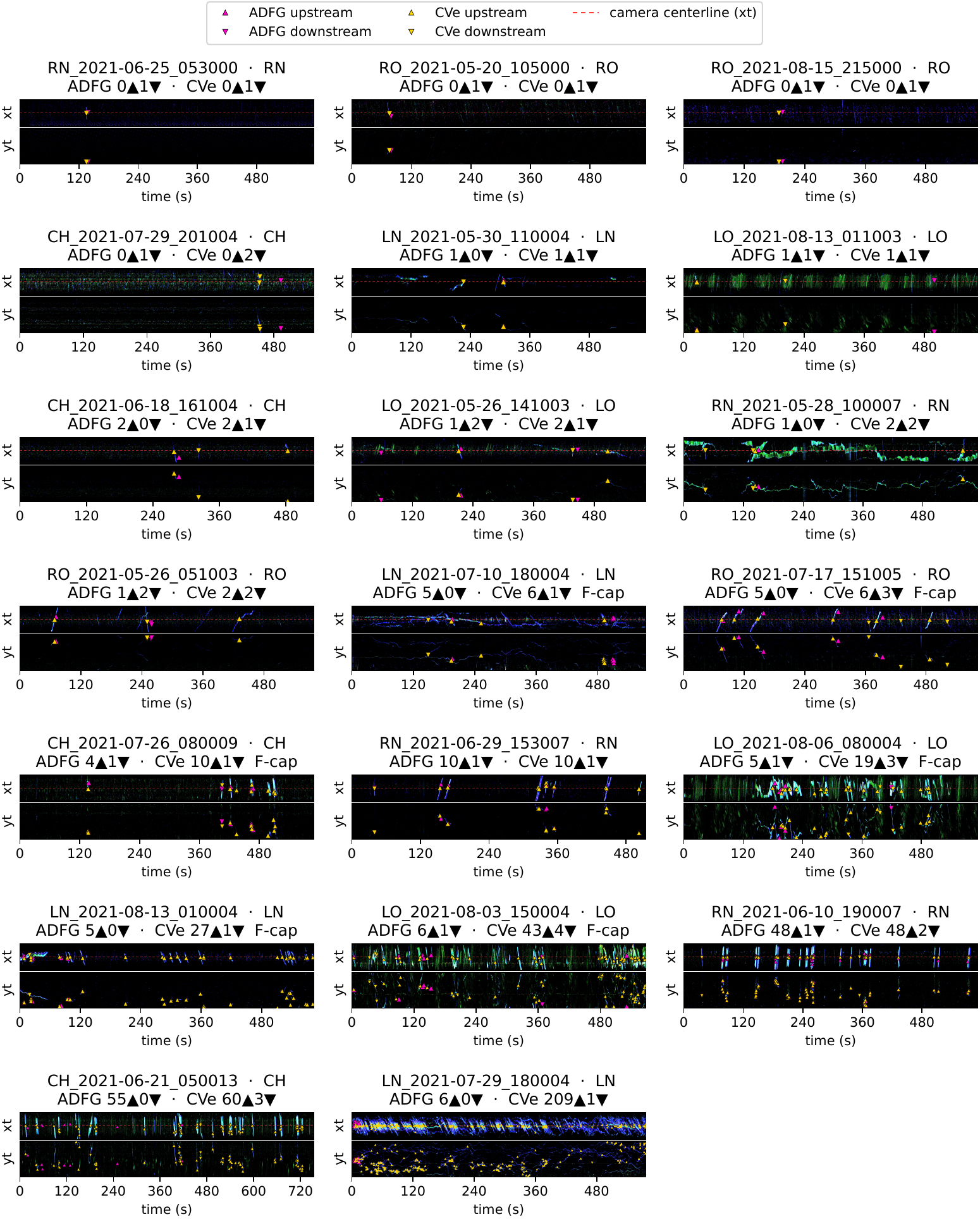}
    \caption{Space-time image examples with ADFG-annotated crosses and CVe-annotated crosses.}
    \label{fig:kymograph_bayes_supp}
\end{figure*}

\begin{figure*}
    \centering
    \includegraphics[width=\linewidth]{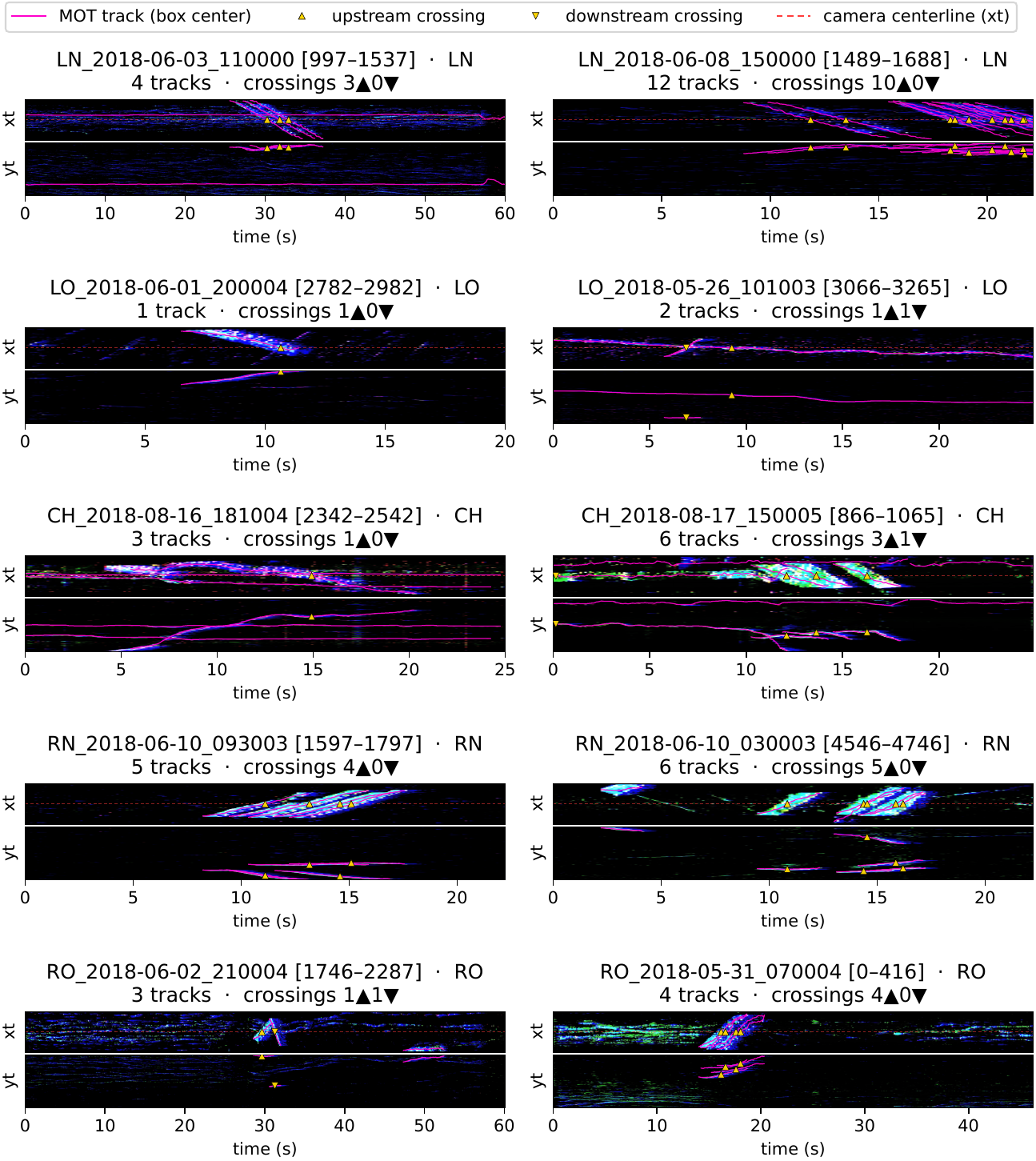}
    \caption{\textbf{CFC26 clips are short windows cut around fish, so their space-time images are dense where \Dataset's are mostly background.}
    Two random CFC26 Kenai 2018 clips per camera, rendered exactly as \Dataset's space-time images in \cref{fig:kymograph_bayes_supp}.
    Magenta lines are CFC26's box tracks; triangles mark where each track crosses the centerline, upstream or downstream.
    Each clip here spans 20--60\,s, against 600\,s for a \Dataset clip: the ``mass'' contrast of \cref{sec:results}.}
    \label{fig:kymograph_cfc26_supp}
\end{figure*}

\Cref{fig:kymographs_bayes} shows the two space-time images of one clip, \cref{fig:kymograph_bayes_supp} more \Dataset examples with both annotations, and \cref{fig:kymograph_cfc26_supp} CFC26 clips rendered the same way.

\section{Experiments: Baseline implementation details}
\label{sec:baselines_supp}
The existing counters of \cref{sec:experiments} in full; \cref{sec:related} describes the methods themselves.
All are scored with the same crossing rule and metrics as \Method (\cref{sec:methods-metrics}).

\noindent\textbf{YOLOv5 + ByteTrack.}
We mirror CFC26's detect-then-track setup\cite{cfc26}.
The detector is YOLOv5s\cite{yolov5}, initialized from COCO weights and fine-tuned at 896\,px with batch size 32 on CFC26's Kenai (2018) training boxes, drawn on the three-channel background-subtracted frames of CFC22\cite{kay2022cfc}. We train over two epochs the full box set and seven subsampled box budgets of \cref{sec:crossseason_supp}, three seeds each.
ByteTrack\cite{bytetrack} links the detections at the native frame rate with the CFC26 settings (IoU threshold 0.001, min\_hits=5, max\_age = 20, and tracks shorter than 0.3\,m are discarded).
A track is a crossing when its first and last box centers lie on opposite sides of the center line. 
The direction is upstream or downstream from the camera's configuration.
The detector never sees a \Dataset frame.

\noindent\textbf{CountGD + ByteTrack.}
CountGD\cite{countgd} replaces the YOLOv5 detector in the same pipeline, and nothing is trained.
Frames are sampled at 3\,fps, as CountVid's benchmark wrappers do.
We prompt CountGD in two ways: zero-shot, with the text ``white blob'' (``fish'' yields almost no detections), or with three visual exemplars per camera.
Our labels are points, not boxes, so each exemplar is the bounding box of the bright blob left after median-background subtraction at an isolated labeled crossing, with no other label within $\pm3$\,s, in a \Dataset training clip of that camera. 
We first discard blobs of implausible size, keeping boxes 12 to 200 pixels wide and 8 to 120 pixels tall with a blob area of 40 to 4{,}000 pixels.
We rank the remaining blobs by their mean brightness above the background, minus twice their distance in pixels from the labeled point.
A high rank therefore means a bright blob that sits on the label.
We take the three top-ranked blobs, each from a different clip, and paste them into one frame-sized exemplar image, so that they are resized exactly as the video frames are.
CVe-574 exemplars come from CVe clicks, while ADFG-574 and ADFG-11k share exemplars from ADFG-574 training clicks.
At CountGD's default confidence threshold of 0.23 the exemplar prompt fires on sonar speckle everywhere, hundreds of boxes per frame on the far cameras. 
To mitigate this, we run the detector once per clip and keep every box scored above 0.5. 
For each threshold on a grid from 0.5 to 0.999, we drop the boxes below it and re-run only ByteTrack.

CountGD is not trained, so a training set enters this pipeline only through its exemplars and through a sample of its labels used to choose the threshold.
For each training set we draw 150 clips at random from its training split and score them with that set's labels.
We call these the tuning clips, to keep them apart from the calibration split.
The threshold is the one with the lowest nMAE on the tuning clips among those at which no tuning clip floods (over 100 boxes per frame on average).
Thresholds are chosen per-camera.
With the CVe-574 exemplars the chosen thresholds are 0.7 on LeftNear, 0.98 on Channel, and 0.999 on LeftFar, RightFar and RightNear.
The value 0.999 is the top of the grid, so on those three cameras no threshold that avoids flooding beats predicting almost no fish.

\noindent\textbf{CountVid.}
CountVid\cite{countvid} tracks the same CountGD detections with SAM~2\cite{sam2} instead of ByteTrack.
We run its code unchanged (CountGD-Box, SAM~2.1 hiera-large, its temporal filter with $w{=}3$) with two adaptations forced by 10-minute clips.
First, CountVid's memory and time grow quadratically with clip length.
It restarts SAM~2 tracking at every new object and keeps every mask.
We therefore track in overlapping 60-second chunks: a 40-second core with 10 seconds of context on each side.
Each crossing is counted only by the chunk whose core contains it.
Second, CountVid counts unique objects, so we derive directional crossings from its tracks as from ByteTrack's: a track is a crossing when its first and last mask centroids lie on opposite sides of the center line.
Its detection threshold is chosen on the same tuning clips by the same rule, with the flooding limit at 30 boxes per frame.
With the CVe-574 exemplars, the rule selects 0.999 as the single threshold for all cameras, which is the top of the grid.
We report CountVid at this threshold. No test clip has a CountGD box above it, so CountVid predicts zero fish on every clip.
Chosen per camera, the thresholds would be 0.5 on LeftNear, 0.97 on Channel, and 0.999 on LeftFar, RightFar and RightNear.

\noindent\textbf{SAM~3 + ByteTrack.}
SAM3\cite{sam3} replaces CountGD in the same pipeline, prompted with the text ``white blob''.
Unlike CountGD, it has seen sonar.
Its detector head carries a LoRA (rank 8) fine-tuned for 20 epochs on the boxes of CFC22's Kenai (2018) training clips, and the prompt, the score floor and ByteTrack's high and low score gates (0.0145 and 0.0096) were chosen on that data.
We change nothing for \Dataset.
Every box above 0.005 is kept, ByteTrack runs with the CFC26 settings on the sampled frames, and counts are calculated from tracks that have crossed the center line.

\noindent\textbf{Echogram counter.}
Each clip's raw frames are mean-subtracted, thresholded (20/40/60), and cleaned with connected components (component size 100), then collapsed to a two-channel echogram.
One channel represents the maximum intensity over beams, i.e. a $yt$ image and another channel represents the lateral position of the maximum.
Every clip is oriented so that upstream is to the right.
An ImageNet-pretrained ResNet-18, its first convolution re-made for two channels, reads non-overlapping 200-frame windows resized to $800\times200$ and regresses an upstream and a downstream count per window with an MSE loss. 
A clip's prediction is the sum over its windows.
A window's label is the number of marked crossings inside it, upstream and downstream.
Training uses Adam (learning rate $10^{-5}$, batch size 256) with the two augmentations that helped in \cite{vanbrunt2024echogram}'s Table~3, 
a vertical flip along range and a ``realistic'' horizontal flip that reverses time and inverts the lateral channel so that the direction 
label is unchanged. We train for 100 epochs without early stopping and keep the checkpoint with the lowest validation clip-level nMAE. We train on 3 seeds.
We use this recipe in three settings, described next. Two train on \Dataset and one trains on CFC26 train sets.

\noindent\textbf{Echogram counter trained on \Dataset's $yt$ images (same year, same $yt$-input as \Method)}.
The first setting trains the same ResNet-18 on \Dataset itself. Its input is not the two-channel echogram but \Dataset's own $yt$ space-time image, in three renderings, the three-channel posterior image of \cref{sec:crosscount}, the raw frames, and the background-subtracted frames.
Windows are 200 frames wide and resized to $800\times200$. This is the CVe-574 echogram row of \cref{tab:baselines}.

\Cref{tab:echogram_supp} compares the models' performance on a subset of 369 test clips. All test clips include at least 1 fish.
We also compare the echogram models' performance when trained with additional labels from ADFG on the same training days where none of the clips are $F$-cap clips.

\noindent\textbf{Two-channel echogram counter trained on \Dataset (same year, \cite{vanbrunt2024echogram} input).}
We also train the two-channel echogram counter itself on \Dataset, with the recipe of the first paragraph and the input the same as described just on the \Dataset training set.
The two-channel echograms of every training, validation and test clip are built from the raw frames with the same thresholds.
We train on each of the three training sets, CVe-574, ADFG-574 and ADFG-11k, with three seeds each.
On CVe-574 every window carries its exact count.
On the ADFG sets a window's label is the number of ADFG marks inside it.
On $F$-cap clips only the windows that end before $t_F$ are labelled, and the rest of the clip is left out of the loss.
The 574-clip models train for up to 100 epochs and stop after 10 epochs without a better validation nMAE.
The ADFG-11k models train for up to 40 epochs and stop after 5.
All three are scored on the 597 test clips and are the two-channel rows of \cref{tab:all_results}.

\noindent\textbf{Echogram counter trained on CFC26 (cross-year).}
The second setting tests transfer across years. We train the two-channel echogram counter above on CFC26's 2018 clips and evaluate it on \Dataset's test set, with no \Dataset training.
We train one model on the Kenai-2018 clips only and one on the clips of all CFC26 rivers.
The two-channel echograms of the \Dataset test clips are built from their frames with the same thresholds.
The Kenai-trained model is the CFC26 echogram row of \cref{tab:baselines}, and \cref{tab:echogram_supp} reports both models on the subset of non-empty test clips.

\noindent\textbf{TaRDIS.}
TaRDIS\cite{tardis} is a YOLO26-m segmentation network trained for 1{,}000 epochs at 1{,}280\,px on TaRDIS echograms of the CFC26 clips (background-subtracted intensity, beam angle, and raw intensity), with one instance mask per fish passage labelled by its crossing direction.
Echograms of the \Dataset test clips are built the same way from their frames.
TaRDIS predicts segmentations, and its count is the number of predicted crossing segments per direction.
Results on \Dataset's test set are in \cref{tab:baselines} and results on the non-zero subset are in \cref{tab:echogram_supp}.

\noindent\textbf{CSRNet density map on space-time images.}
CSRNet \cite{csrnet}, a dot-supervised crowd counter, reads the $xt$ image \Method reads (rows are beam pixels, columns are frames) and predicts a two-channel density map, upstream and downstream, at one eighth of the input resolution. 
CSRNet predicts one channel. We use two because the benchmark scores each direction. 
As published, the network is an ImageNet-pretrained VGG16 front end to conv4\_3, six dilated $3\times3$ convolutions, and a $1\times1$ output convolution.
The target puts a unit-mass Gaussian ($\sigma=8$\,px) at every click, as CSRNet does at every annotated head, 
in the column of its crossing frame, the row of its beam position, and the channel of its direction, pooled by eight so that each map sums to its count. 
The loss is the MSE between maps, and a clip's count is the sum of each channel over the whole image, both as in CSRNet. 
We add two things. We scale the targets by 100, because a few unit-mass fish spread over a mostly empty image give a loss 
too close to zero to train on. We clamp the count at zero, because a count cannot be negative.

CSRNet trains on random crops of each image, and so do we.
Each training sample is a crop of the $xt$ image that is 640 columns wide and keeps the full height.
Half of the crops are placed at random, as in CSRNet.
The other half are placed around a click, by picking a random labeled clip and then a random click in it.
We need the second half because fish are sparse. With random placement alone, most batches held no fish and the network stayed at the all-zeros solution.
A batch has eight crops. 
Crops from different cameras differ in height, so we pad them with zero to a common height and leave the padding out of the loss.

The optimization departs from CSRNet's recipe (SGD, uniformly placed crops, mirrored copies), which did not learn here.
We use Adam (learning rate $10^{-4}$) and clip gradient norms at 1, because crops of a hundred fish otherwise dominate the updates.
We use no flip augmentation, because mirroring an $xt$ image along either axis reverses the direction of every crossing.
We train for up to 60 epochs with patience 10 on validation clip-level nMAE, the selection metric of \Method, and with three seeds.
On ADFG clips a mark gives the frame and the midline row, and on $F$-cap clips the loss is masked beyond the reviewed prefix.

\noindent\textbf{CountGD on space-time images.}
CountGD\cite{countgd} reads 800-column tiles of the $xt$ image (overlap 80 columns), on which a fish is a streak rather than a moving blob.
Its exemplars are streaks at CVe-574 training clicks.
Each camera has two exemplar sets, an upstream set of three streaks of upstream fish and a downstream set of three streaks of downstream fish.
Each is the connected bright component at an isolated click (no other click within $\pm3$\,s), boxed, and a set with fewer than three is filled by mirroring streaks of the other direction along the beam axis.
The exemplar image is a tile of the first exemplar's clip with the other crops pasted into dark regions, so that it is resized like the inputs.
Each tile is scored once with the upstream set and once with the downstream set, every box above CountGD's default confidence of 0.23 is kept, and a box counts only in the tile whose central region holds it.
Each box needs a direction.
A box found with the upstream set is an upstream fish, and a box found with the downstream set is a downstream fish.
We also tried reading the direction from the tilt of the streak inside each box, after merging the boxes of the two passes.
The confidence threshold is chosen per camera on the same 150 CVe-574 tuning clips, by nMAE, as for CountGD + ByteTrack.

\noindent\textbf{Foreground posterior + ByteTrack.}
The detector of the CFC pipeline\cite{kay2022cfc} is replaced by the per-pixel Bayesian fish posterior that \Dataset's space-time images are built from (\cref{sec:crosscount}), with nothing trained.
On every sampled frame (3\,fps, as for CountGD) the three posterior channels are collapsed to their maximum, we find connected components on pixels with probabilities above 0.2.
We call each component of at least 0.004\,m$^2$ one detection, and deem its score as the mean posterior inside it.
ByteTrack\cite{bytetrack} then runs with the CFC26 settings on the sampled frames (maximum age 20, minimum hits 5, IoU 0.001, tracks shorter than 0.3\,m dropped) and the center-line crossing rule counts.
The score threshold is chosen per camera on the 150 CVe-574 tuning clips over a grid from 0.3 to 0.98, with the same flooding limit of 100 boxes per frame.
This threshold is ByteTrack's high score threshold.
Detections at or above it start and extend tracks.
ByteTrack's low score threshold is set 0.05 below it, and detections between the two can only extend an existing track.
Detections below the low threshold are dropped.
The chosen high thresholds are 0.3 on Channel, 0.6 on LeftNear, 0.7 on RightNear, and 0.8 on LeftFar and RightFar.
The low thresholds are therefore 0.25, 0.55, 0.65, and 0.75.
No tuning clip reaches the flooding limit at any threshold.

\noindent\textbf{Video-language model.}
Qwen3-VL-8B-Instruct\cite{qwen3vl} is prompted, without any training, on the probability video (\cref{sec:crosscount}) sampled at 2\,fps of clip time and cut into 30\,s chunks of 60 frames (at most $448\times704$ pixels each).
Each chunk is one query.
The exact prompt follows: \texttt{You are watching a 30-second imaging-sonar (ARIS) video of a river, rendered as a per-pixel fish-probability map: the background is black and each fish is a bright coloured elongated blob, roughly 20-80 pixels long, that drifts across the frame over a few seconds. Many fish can be in view at once. Near the bottom of the frame there is also fine speckle that flickers in place and is not a fish. Count the fish whose blob crosses the vertical center line of the frame (half the frame width) during the video, separately for the two directions: LEFTWARD = the blob moves from the right half into the left half; RIGHTWARD = the blob moves from the left half into the right half. First describe, in at most three sentences, the moving blobs you see and where they cross. Then give the final answer on the last line as JSON: \{"leftward": <integer>, "rightward": <integer>\}.}

A clip's prediction is the sum over its chunks, and leftward and rightward become upstream and downstream through the camera's flow direction, as for the trackers.
The prompt was chosen on nine tuning clips, where two direct-answer prompts returned zero on nearly every chunk, including a clip with 920 fish.

\section{All results}
\label{sec:all_results}
\Cref{tab:all_results} lists every counter we trained, evaluated on the 597-clip test
set, including each \Method variant, the echogram counter \cite{vanbrunt2024echogram}, CSRNet\cite{csrnet}, CountGD\cite{countgd} + ByteTrack\cite{bytetrack}, SAM3\cite{sam3}, CountVid \cite{countvid}, Qwen3-VL-8B\cite{qwen3vl}, and TaRDIS\cite{tardis}.
\Cref{tab:echogram_supp} compares further inputs and training sets of the echogram models on a 369-clip subset of the test set that contains no empty clips.

\Method rows are grouped by loss (\cref{sec:counter_setup_supp}), and the variant says what differs from the default counter of its group.
Sampling dense clips more often draws training clips in proportion to the square root of their count (\cref{sec:mass_data_sampling_app}).
CVe-574 clips are annotated in full, so the default CVe-574 counter of each group trains on the complete labels.
ADFG labels stop at $t_F$ on $F$-cap clips, so every ADFG row names the label it uses there.
The count-loss counters of \cref{tab:baselines} train on the \Correction count over the whole clip.
The $T/t_F$ variant labels $F$-cap clips with the time-extrapolated count $T/t_F$ instead of the \Correction count.
The count up to $t_F$ compares the prediction up to $t_F$ with the $F$ ADFG-clicks of an $F$-cap clip.
Adding later large fish uses the large fish clicked after $t_F$ as a lower bound on the rest of the clip.
The linear variant weights the linear count error twice the log error, the reverse of the default.
The \texttt{count+time} and \texttt{count + $xyt$} groups have three ADFG rows per training set.
All apply the time or $xyt$ loss only up to $t_F$, because no fish are clicked after it.
The default trains the count on the \Correction count over the whole clip (\cref{fig:v3_exps}).
The $T/t_F$ row instead trains the count on $T/t_F$ over the whole clip.
The row with the count up to $t_F$ also stops the count loss at $t_F$ on $F$-cap clips.
It compares the predicted count up to $t_F$ with the $F$ fish clicked by then, so no loss touches the unlabelled rest of the clip.
Interval rows replace the count loss on $F$-cap clips with a hinge that is zero inside the 95\% confidence interval band (\cref{sec:ci_approaches_supp}). They also carry the time loss up to $t_F$.

\input{tables/all_results}

\section{Existing counters in detail}
\label{sec:baselines_results_supp}
The per-baseline reading of \cref{tab:baselines}, which has the numbers plotted in \cref{fig:baselines}. Numbers are in \cref{tab:baselines,tab:all_results}.

\begin{table}[h]
\centering
\footnotesize
\caption{\textbf{Counters' performance on the \Dataset benchmark.}
nMNE, nMANE, and nMAE (\cref{sec:methods-metrics}) are reported on the \Dataset test set. Negative indicates undercount.
Mean $\pm$ s.d.\ over three seeds. Rows with no training have no seeds.
\textbf{Bold} is the best mean in each column.}
\label{tab:baselines}
\setlength{\tabcolsep}{1.5pt}
\begin{tabular}{@{}llll@{}}
\toprule
Method, trained on & nMNE & nMANE & nMAE \\
\midrule
\multicolumn{4}{@{}l}{\textbf{Video: detect, track, count line crossings}} \\
\multicolumn{4}{@{}l}{\textit{YOLOv5\cite{yolov5} + ByteTrack\cite{bytetrack}}} \\
\quad CFC26 boxes (Kenai-2018) & 0.30 $\pm$ 0.37 & 0.30 $\pm$ 0.37 & 2.17 $\pm$ 0.16 \\
\multicolumn{4}{@{}l}{\textit{CountGD\cite{countgd} + ByteTrack\cite{bytetrack}}} \\
\quad CFC26 exemplars, no training & -0.98 & -0.98 & 1.05 \\
\multicolumn{4}{@{}l}{\textit{CountVid\cite{countvid}}} \\
\quad CFC26 exemplars, no training & -1.00 & -1.00 & 1.00 \\
\multicolumn{4}{@{}l}{\textit{Foreground posterior (\cref{sec:crosscount}) + ByteTrack\cite{bytetrack}}} \\
\quad no training & -0.27 & -0.27 & 0.33 \\
\midrule
\multicolumn{4}{@{}l}{\textbf{Video: text-prompted, no \Dataset training}} \\
\multicolumn{4}{@{}l}{\textit{CountGD\cite{countgd} + ByteTrack\cite{bytetrack}}} \\
\quad prompt ``white blob'' & -0.97 & -0.97 & 1.04 \\
\multicolumn{4}{@{}l}{\textit{SAM~3\cite{sam3} + ByteTrack\cite{bytetrack}}} \\
\quad prompt ``white blob'' & -1.08 & -1.22 & 22.95 \\
\multicolumn{4}{@{}l}{\textit{Qwen3-VL-8B\cite{qwen3vl}}} \\
\quad prompt in Supp. Mat. & -1.04 & -0.99 & 9.84 \\
\midrule
\multicolumn{4}{@{}l}{\textbf{Space-time images ($xt$, $yt$)}} \\
\multicolumn{4}{@{}l}{\textit{Echogram counter\cite{vanbrunt2024echogram}}} \\
\quad CFC26 counts (Kenai-2018) & -0.14 $\pm$ 0.14 & -0.14 $\pm$ 0.13 & 0.79 $\pm$ 0.12 \\
\quad CVe-574 counts & -0.04 $\pm$ 0.04 & -0.07 $\pm$ 0.03 & 0.35 $\pm$ 0.00 \\
\multicolumn{4}{@{}l}{\textit{TaRDIS\cite{tardis}}} \\
\quad CFC26 (2018) & -0.14 $\pm$ 0.03 & -0.15 $\pm$ 0.03 & 0.39 $\pm$ 0.02 \\
\multicolumn{4}{@{}l}{\textit{CSRNet\cite{csrnet} density map}} \\
\quad CVe-574 clicks & 0.06 $\pm$ 0.13 & 0.04 $\pm$ 0.12 & 0.41 $\pm$ 0.06 \\
\quad ADFG-574 clicks & -0.34 $\pm$ 0.01 & -0.35 $\pm$ 0.01 & 0.60 $\pm$ 0.04 \\
\quad ADFG-11k clicks & -0.14 $\pm$ 0.09 & -0.16 $\pm$ 0.09 & 0.50 $\pm$ 0.01 \\
\multicolumn{4}{@{}l}{\textit{CountGD\cite{countgd}}} \\
\quad exemplars, no training & -1.01 & -1.01 & 1.02 \\
\multicolumn{4}{@{}l}{\textit{\Method (ours)}} \\
\quad CVe-574 counts & \textbf{0.01 $\pm$ 0.03} & \textbf{0.00 $\pm$ 0.04} & 0.33 $\pm$ 0.06 \\
\quad ADFG-574 counts & -0.02 $\pm$ 0.03 & -0.03 $\pm$ 0.02 & 0.35 $\pm$ 0.03 \\
\quad ADFG-11k counts & 0.07 $\pm$ 0.04 & 0.05 $\pm$ 0.04 & \textbf{0.28 $\pm$ 0.02} \\
\bottomrule
\end{tabular}
\label{tab:count_results}
\end{table}

\noindent\underline{Echogram}.
The echogram counter\cite{vanbrunt2024echogram} is the closest existing method to \Method. It regresses a count per window of one $yt$ image.
Trained on the exact CVe-574 labels, it counts about as well as \Method.
Trained on CFC26's Kenai clips alone, it transfers poorly to \Dataset.
\Cref{tab:echogram_supp} compares its inputs and training sets on a subset of the test clips, none of them empty (\cref{sec:baselines_supp}).
Adding the ADFG clips that did not reach the $F$-cap lowers the error, mostly on the far cameras, and deepens the undercount.
Training on all CFC26 rivers is worse than training on the Kenai clips alone.

The same counter trained on \Dataset's two-channel echograms, the input of \cite{vanbrunt2024echogram}, is worse on every training set (\cref{tab:all_results}).
On CVe-574 its nMAE is $0.47 \pm 0.03$, against $0.35$ for the $yt$-image input and $0.33 \pm 0.06$ for \Method.
Its net error stays small because a large overcount on the right far camera offsets an undercount on the other four.
On the ADFG sets it learns the undercount of the labels.
Its windows are labelled only up to $t_F$, and it undercounts by about 40\% on both ADFG-574 and ADFG-11k.
Eighteen times more ADFG clips barely lower its nMAE, from $0.57 \pm 0.01$ to $0.53 \pm 0.01$.
\Method trained on the \Correction counts of the same clips has $0.35 \pm 0.03$ and $0.28 \pm 0.02$.

\input{tables/echogram_supp}

\noindent\underline{TaRDIS} \cite{tardis}, trained on CFC26's Kenai clips, transfers better than the echogram counter and the YOLOv5 pipeline trained on the 2018 sonar data.
Its nMAE matches that of \Method trained on ADFG-11k.
It still overcounts on the far cameras, and it needs tracked boxes to train.

\underline{Det-Track-Count}.
\textit{YOLOv5-ByteTrack-Count}: Trained on CFC26's Kenai boxes, the pipeline overcounts in both directions.
Boxes read dense traffic better than any count-trained model (\cref{tab:density_bins}), but the detector has never seen a 10-minute clip of empty river, and speckle on the far cameras becomes tracks.

\textit{CountGD-ByteTrack-Count}: No detection threshold separates fish from sonar speckle.
Low thresholds flood every camera but LeftNear with boxes, and the thresholds that stop the flood predict almost no fish.
Choosing the threshold per camera does not change this.
We use three exemplars per camera, following FSC-147\cite{ranjan2021fsc147}. One or five do no better, and neither does the text prompt ``white blob''.

\underline{SAM3 + ByteTrack}.
At its CFC22 gates the fine-tuned SAM3 floods every camera.
It predicts far more fish than the test set holds, but equally in both directions. This makes the net metrics cancel to predicting close to 0 fish.
The ``white blob'' the fine-tune learned on 2018 frames is any bright speckle on 2021 frames.
Even the best score gate, found by sweeping on the test clips themselves, undercounts more than the \Method counters.

\underline{Foreground posterior + ByteTrack}.
With no training and one threshold per camera, this pipeline matches the nMAE of the CVe-574 \Method counter, but it has a net undercount.
The near cameras carry it.
On the far cameras and Channel the posterior's blobs are small and tracks break.
It also undercounts the densest clips.

\underline{CountGD on space-time images}.
The streak exemplars do not help.
CountGD draws thousands of boxes on a clip's $xt$ image at its default confidence and almost none at the threshold the tuning rule selects.
Reading the direction from the streak slope instead of the exemplar set changes nothing.
As on the video frames, there is no confidence at which CountGD separates fish streaks from sonar speckle.

\underline{CSRNet on space-time images}.
Trained on the CVe-574 clicks, the density map is close to \Method on the near cameras and Channel.
The far cameras carry the error and the seed spread.
There the map puts mass on speckle.

Trained on ADFG clicks, CSRNet undercounts, and it misses most on dense clips.
Training on ADFG-11k recovers only part of the miss.
The misses are due to the training labels.
The dense training clips are $F$-cap clips, so their ADFG clicks stop at the fifth fish and the loss is masked after it.
The map therefore never sees a dense clip past its first five fish.
\Method trains on the \Correction count of those clips instead.

\underline{Video-language model}.
Qwen3-VL-8B\cite{qwen3vl} reports a few crossings in each direction on nearly every chunk, regardless of what was in the clip.
Every empty clip therefore receives a count, and the densest clips receive no more fish than the empty ones.
The two directions are near equal, so almost no net passage is left.
Its descriptions report fish crossing the center line on every chunk of an empty clip. The answer appears to follow the prompt rather than the video.

\section{Per-frame and interval supervision in detail}
\label{sec:supervision_supp}
\noindent\textbf{(Weaker) interval supervision is worse than count supervision. Click time supervision helps little.
Adding crossing location supervision helps at scale.}
The numbers behind this section are in \cref{tab:all_results} and \cref{fig:v3_exps}.
Each comparison starts from the counter trained with the count loss alone. On ADFG sets' $F$-cap clips, the count is the mean from the \Correction count.

\begin{figure*}[t]
    \centering
    \includegraphics{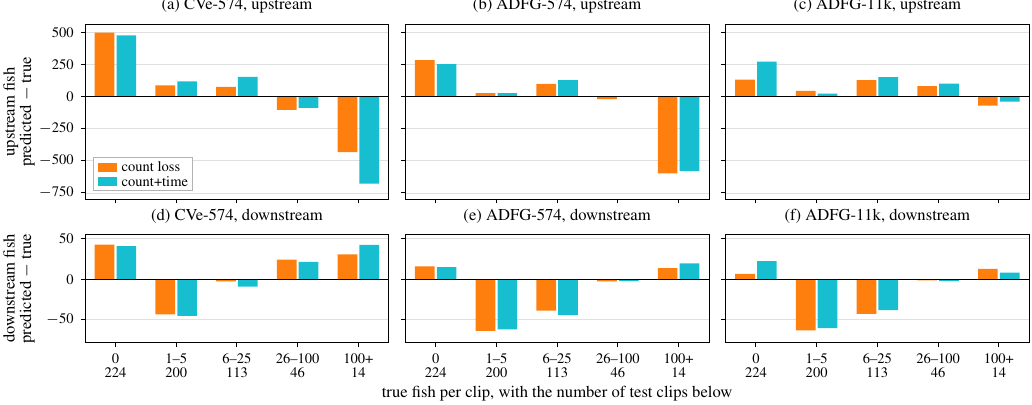}
    \caption{\textbf{Count+time barely changes where the counters net under or overcount.}
    We show count-loss vs. count+time-loss' performance across clips with increasing fish counts.
    Both fail in similar ways. For 574-trained sets, count+time tends to overcount less on sparse clips and upstream-undercount/downstream-overcount more.
    For 11k-trained sets, count+time is better on clips with higher fish counts, but overcounts more on sparse clips.}
    \label{fig:per_frame_sup}
\end{figure*}

\underline{Count+time} adds the per-frame click loss (\cref{fig:count_targets}c).
It gives no consistent gain.
The absolute error improves slightly on ADFG-574 and gets worse on CVe-574 and on ADFG-11k.
The net error barely moves on either ADFG set.
The counters also fail on the same kinds of clips with and without it (\cref{fig:per_frame_sup}).
On the ADFG sets these counters use the \Correction count over the whole clip for the count loss, and the time loss stops at $t_F$.
When the count loss also stops at $t_F$, both ADFG counters undercount.

\begin{figure*}[t]
    \centering
    \includegraphics{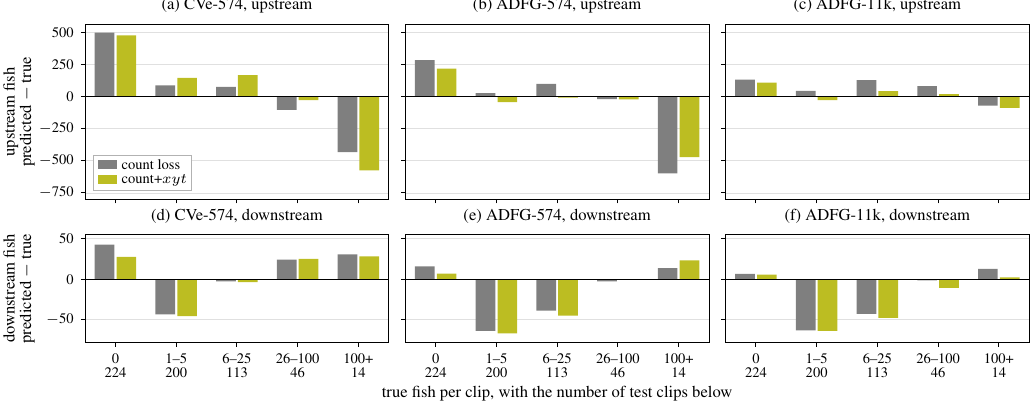}
    \caption{\textbf{Count+$xyt$ removes the overcount on sparse clips for the ADFG-trained counters.}}
    \label{fig:spt_sup}
\end{figure*}

\underline{Count+$xyt$} adds \textit{where} each fish crossed (\cref{fig:count_targets}d).
On CVe-574 it changes nothing, and on ADFG-574 it changes little.
\textbf{On ADFG-11k it gives the lowest absolute error of any counter here, with almost no net error.}
It removes the overcount of the ADFG-trained counters on sparse clips (\cref{fig:spt_sup}).

\begin{figure*}[t]
    \centering
    \includegraphics{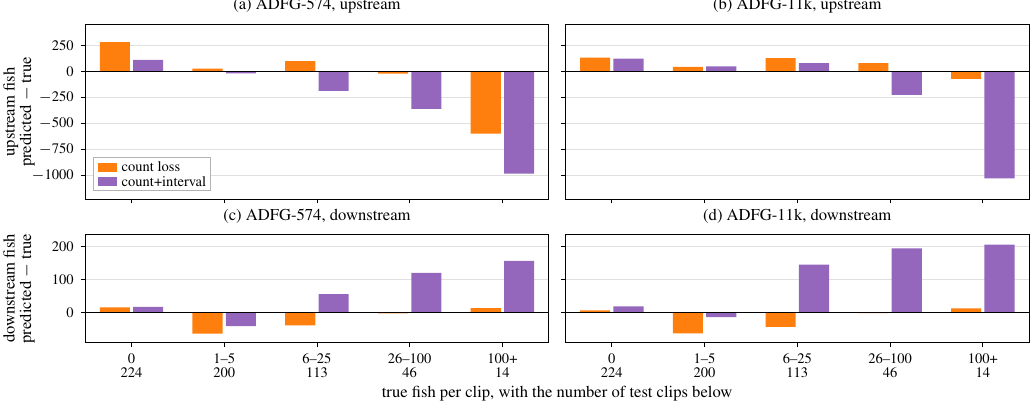}
    \caption{\textbf{Count+interval misses upstream fish on the dense clips and adds downstream fish.}
    (a, b) Upstream and (c, d) downstream predicted minus true fish per true-count bin of the test set, ADFG-574 left and ADFG-11k right.
    The count loss is the \Correction\ counter of \cref{tab:baselines} and count+interval is the conformal band of \cref{tab:all_results}. Mean over 3 seeds.}
    \label{fig:interval_direction}
\end{figure*}

\underline{Interval supervision} worsens the net error and the absolute error on both ADFG training sets.
Both counters go from a small net error to a clear undercount.
The loss is on the dense clips (\cref{fig:interval_direction}).
There the interval-trained counters miss more upstream fish than the count-trained ones, and they count more downstream fish than there are.

\clearpage
\makeatletter\global\@colroom\@colht\global\vsize\@colht\makeatother
\section{Does the architecture change the conclusions? Backbone and fusion ablation}
\label{sec:backbone_supp}

\begin{figure*}[!tp]
    \centering
    \includegraphics{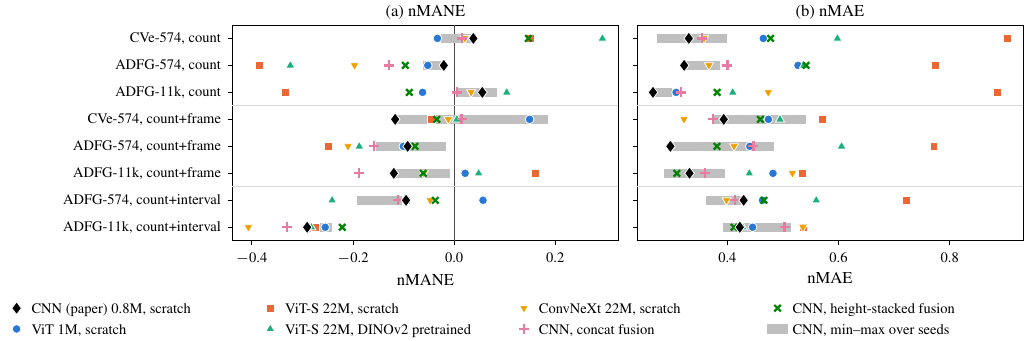}
    \caption{\textbf{No backbone or fusion variant is better than the CNN with cross-attention, and every variant undercounts in the same rows.}
    (a) Every variant has a negative nMANE when trained on ADFG-574 counts and with interval supervision on ADFG-11k, so the undercount follows the labels and the loss.
    (b) The CNN (black) has the lowest nMAE or is close to it in every row.
    One seed (1)) per variant. The grey band is the range of the CNN over its seeds.}
    \label{fig:backbone_ablation}
\end{figure*}

\noindent\textbf{Setup.}
All main-text results use one architecture, two CNN branches fused by per-timestep cross-attention (\cref{sec:methods}).
We retrain the eight (training set, supervision) cells under six variants (\cref{tab:backbone_ablation}, \cref{fig:backbone_ablation}).
Four variants replace the per-view CNN (0.8\,M parameters) and keep the fusion and the head.
They are (1) a small ViT (width 128, 4 blocks, 1.0\,M), (2) a ViT-S (width 384, 12 blocks, 22\,M) trained from scratch, (3) the same ViT-S initialized with DINOv2 ViT-S/14 weights\cite{oquab2023dinov2}, and (4) an isotropic ConvNeXt\cite{liu2022convnet} (width 384, 18 blocks, 22\,M) trained from scratch.

These four cut each space-time image into patches that are 64\,px tall and 8 frames long, since one column of the image is one frame.
They therefore produce one feature for every 8 frames.
The head needs one feature per frame, as the CNN gives it.
We average the patch features over the height axis and upsample them by 8 in time with a learned transposed convolution.
For DINOv2 the $14\times14$ patch kernel is resized to that patch, and the two branches are fine-tuned at 0.1 times the learning rate of the head.
Two variants keep the CNN and change the fusion.
They are (5) channel concatenation and (6) one branch that reads the $xt$ and $yt$ images stacked along the height axis, which has no multi-view consistency term.
Every other setting of a cell is that of the CNN run for the same cell.
Each variant is trained once per cell, at seed 1.
The CNN entry is the paper's run at that seed (seed 2 for CVe-574 count+frame, which has no seed 1).
\cref{tab:backbone_ablation} gives its mean over seeds in brackets, and \cref{fig:backbone_ablation} its seed spread as a grey band.

\noindent\textbf{The supervision conclusions hold under every variant.}
Interval supervision still never clearly beats count+frame, and ADFG-574 counts cost little against exact CVe-574 counts.
The undercount appears under every variant with the same labels and losses, so it comes from the labels and the loss and not from the CNN.

\noindent\textbf{The effect of the frame loss and of more clips depends on the architecture.}
Neither helps consistently across the variants.

\noindent\textbf{The CNN with cross-attention remains the best choice.}
Convolutional backbones lead when clips are few, and no variant is better than the CNN overall.
The larger ViT trained from scratch does worse than the small one, and DINOv2 pretraining recovers part of the loss.
Neither alternative fusion is better than cross-attention.

\input{tables/backbone_ablation}

\section{Sampling during training}
\label{sec:mass_data_sampling_app}

\noindent\textbf{Mass sampling overcounts on every training set and raises nMAE} (\cref{tab:mass_sampling}).
Under uniform sampling every training clip is seen once per epoch.
Most clips have five fish or fewer, and a few percent of clips have more than 100 crossing fish (\cref{fig:trainset-counts}).
The dense clips decide the test metrics, yet they are a small share of the updates.
Mass sampling changes which clips are drawn and leaves the loss and the model unchanged.

Clips are drawn with replacement.
Clip $i$ has the weight $w_i = (1 + n^{(i)}_{up} + n^{(i)}_{dn})^p$, where $n^{(i)}_{up}$ and $n^{(i)}_{dn}$ are its upstream and downstream counts.
We set $p=0.5$, so a 400-fish clip is drawn 20 times as often as an empty one.
The random seed is fixed per run (0, 1 or 2).

Mass sampling does not lower the error on any training set.
It makes the counter add fish on sparse clips, which are most of the test set.
On the two 574-clip sets it recovers the densest clips and overcounts the rest.
On ADFG-11k the uniform counter already recovers the densest clips, so mass sampling only adds fish to the sparse ones.

\begin{table}[t]
\centering
\footnotesize
\caption{\textbf{Mass sampling turns a small net error into an overcount and raises nMAE on every training set. It recovers the densest clips only where the uniform counter misses them.}
Pred./true is predicted over true fish on the 14 test clips with more than 100 fish.
Mean $\pm$ s.d.\ over the seeds in brackets. The ADFG rows train on \Correction counts.
Numbers in \tabtwo{green} are the results of \cref{tab:baselines}.}
\label{tab:mass_sampling}
\setlength{\tabcolsep}{3pt}
\resizebox{\linewidth}{!}{%
\begin{tabular}{@{}llrrrr@{}}
\toprule
Train set & Sampling & \makecell{Pred./true\\($>$100 fish)} & \makecell{nMNE\\(up)} & \makecell{nMANE\\(up)} & nMAE \\
\midrule
CVe-574 (3) & uniform & $0.85 \pm 0.07$ & \tabtwo{$0.01 \pm 0.03$} & \tabtwo{$0.00 \pm 0.04$} & \tabtwo{$0.33 \pm 0.06$} \\
CVe-574 (3) & mass    & $0.98 \pm 0.11$ & $0.14 \pm 0.16$ & $0.11 \pm 0.15$ & $0.45 \pm 0.18$ \\
ADFG-574 (3) & uniform & $0.72 \pm 0.29$ & $-0.07 \pm 0.19$ & $-0.09 \pm 0.20$ & $0.41 \pm 0.15$ \\
ADFG-574 (3) & mass    & $1.07 \pm 0.12$ & $0.18 \pm 0.08$ & $0.14 \pm 0.08$ & $0.52 \pm 0.05$ \\
ADFG-11k (3) & uniform & $0.98 \pm 0.05$ & \tabtwo{$0.07 \pm 0.04$} & \tabtwo{$0.05 \pm 0.04$} & \tabtwo{$0.28 \pm 0.02$} \\
ADFG-11k (3) & mass    & $0.99 \pm 0.08$ & $0.15 \pm 0.07$ & $0.13 \pm 0.07$ & $0.59 \pm 0.18$ \\
\bottomrule
\end{tabular}}
\end{table}

\section{Cross-season transfer in detail}
\label{sec:crossseason_supp}
\begin{figure*}[t]
    \centering
    \includegraphics{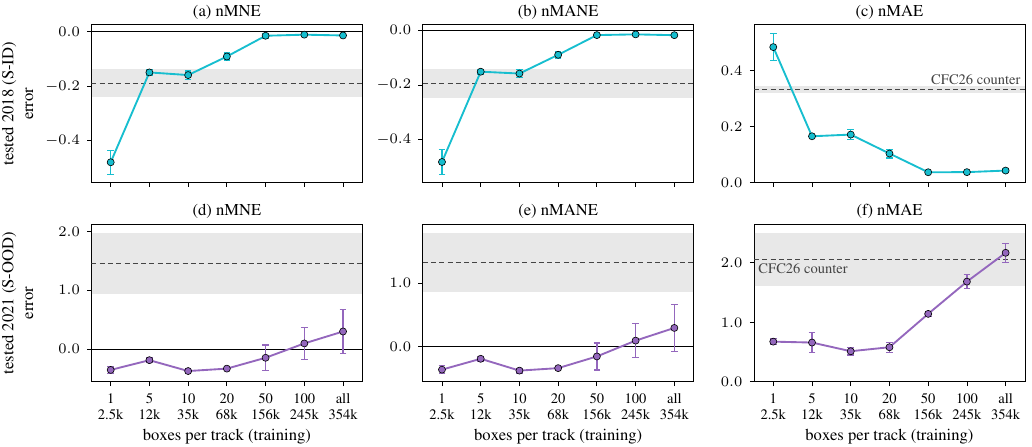}
    \caption{\textbf{More boxes help same-year but hurt cross-year.}
    Detectors train on 2018 clips with more and more boxes per track (x-axis), and are
    tested on 2018 (top, S-ID) and 2021 (bottom, S-OOD). The dashed line is the count model trained on
    2018, scored on the same test season as the row, so the bottom row is entirely S-OOD.
    Its band and the error bars show s.d. over three seeds.
    On 2018, 5 boxes per track already beats the count model.
    On 2021, every box budget beats the 2018 count model on net error, but error grows as boxes are added,
    and the full-box model's nMAE reaches the count model's.}
    \label{fig:box_budget}
\end{figure*}

\noindent\textbf{Box budgets within a season (S-ID).}
A moderate box budget does nearly as well as all boxes on the training season.
The absolute error keeps improving with more boxes, but the net error stops improving after roughly 20 boxes per track (\cref{fig:box_budget}).

\begin{figure}[t]
    \centering
    \includegraphics{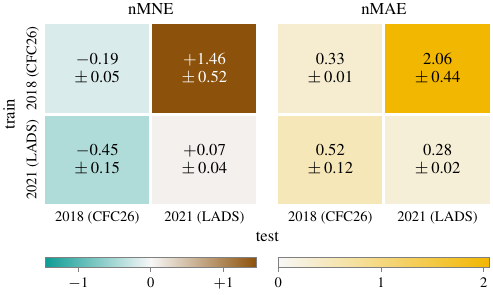}
    \caption{\textbf{Automated counting does not generalize to a different year.}
    Rows are the training season year, columns the test season year.
    The diagonal is same-year and the off-diagonal cross-year.
    Left, nMNE. \textcolor{tzDivPos}{Brown} is over-counting and \textcolor{tzDivNeg}{turquoise} under-counting.
    Right, nMAE. Deeper \textcolor{tzSeqText}{yellow} is a larger error.
    Cells are mean $\pm$ s.d.\ over three seeds. The 2021 row is the ADFG-11k counter.}
    \label{fig:cross_season}
\end{figure}

\noindent\textbf{Cross-season (S-OOD) transfer.}
\textit{Within a season every approach works, and across seasons every approach degrades.}
Count models and detect-then-track models both come close to the true totals on their own season, and all of them miss on the other one (\cref{fig:cross_season}, \cref{fig:box_budget}).

\textit{The sign of the cross-season error follows the density of the training season.}
Counters trained on 2018 overcount 2021, and the counter trained on 2021 undercounts 2018 (\cref{fig:cross_season}).
CFC26 clips are short snippets cut around fish (\cref{fig:kymograph_cfc26_supp}), while \Dataset's clips are full recordings, many of them mostly empty (\cref{fig:kymograph_bayes_supp}).
Per unit of time the counter sees, 2018's data is about 9 times as dense as 2021's.
Each counter seems to carry the density it was trained on over to the new season.
For the 2018 $\rightarrow$ 2021 overcount this is a hypothesis only.
The experiments below test the 2021 $\rightarrow$ 2018 direction.

\textit{Extra box supervision trades cross-year accuracy for same-year accuracy.}
Evaluated on the 2021 test set and trained with increasingly more boxes, the per-clip error grows.
The detector trained on all boxes from 2018 is as poor per clip as the 2018 counter model (\cref{fig:box_budget}).
More boxes appear to fit the source season more tightly, so their transfer degrades.

\textit{Detectors beat counters across seasons on the net count, but not on the clip count.}
The full-box detector's net error on 2021 is much smaller than the 2018 counter's, but its per-clip error is no smaller (\cref{fig:box_budget}).
The net count comes out close largely because overcounts and undercounts cancel across clips.

\noindent\textbf{Matching CFC26's density on the test set.}
Same-year, the ADFG-11k counter slightly overcounts on \Dataset, while the CFC26 Kenai counter undercounts on its own test set (\cref{tab:cfc26_matched}).
CFC26 clips are short snippets cut around fish, while \Dataset is not curated (median 8.1 fish/min vs.\ 0.1 for \Dataset).
\textbf{We ask whether density explains the difference.}
We do not change the counter, but we re-draw the test clips to mimic the CFC26 test set.
Restricting the \Dataset test set to CFC26's count range (at most 18 fish per clip) raises the overcount.
Resampling it to CFC26's density gives the lowest error of any test set in \cref{tab:cfc26_matched}.
\textbf{A test set as dense as CFC26's is therefore easier than a full season.
It leaves out most of the near-empty clips that the counter overcounts.}
Density also does not explain the CFC26 counter's undercount.
At the same densities the \Dataset counter undercounts only the densest bin, and by much less than the CFC26 counter (\cref{tab:density_bins}).

\begin{table}[t]
\centering
\footnotesize
\caption{\textbf{Matching CFC26's density does not reproduce its undercount.}
The ADFG-11k counter re-scored on subsets of the \Dataset test set, against the CFC26 Kenai counter on its own test set.
Mean $\pm$ s.d.\ over three seeds; resampled rows draw 247 clips (the CFC26 test size) with replacement 2{,}000 times; we report mean and s.d. over the draws.
Numbers in \tabtwo{green} are the results of \cref{tab:baselines}. Bold is the lowest error.}
\label{tab:cfc26_matched}
\setlength{\tabcolsep}{2pt}
\begin{tabular}{@{}lrrrr@{}}
\toprule
Test set & Clips & \makecell{nMNE\\(up)} & \makecell{nMANE\\(up)} & nMAE \\
\midrule
CFC26 Kenai & 247 & $-0.19 \pm 0.05$ & $-0.19 \pm 0.05$ & $0.33 \pm 0.01$ \\
\midrule
\Dataset, all & 597 & \tabtwo{$0.07 \pm 0.04$} & \tabtwo{$0.05 \pm 0.04$} & \tabtwo{$0.28 \pm 0.02$} \\
\quad count $\leq 18$ & 507 & $0.28 \pm 0.15$ & $0.18 \pm 0.14$ & $0.50 \pm 0.05$ \\
\quad count 1--18 & 284 & $0.17 \pm 0.14$ & $0.08 \pm 0.13$ & $0.40 \pm 0.05$ \\
\quad count-matched & 247 & $0.22 \pm 0.17$ & $0.10 \pm 0.15$ & $0.47 \pm 0.07$ \\
\quad density-matched & 247 & $\mathbf{0.01 \pm 0.03}$ & $\mathbf{0.01 \pm 0.03}$ & $\mathbf{0.20 \pm 0.00}$ \\
\bottomrule
\end{tabular}
\end{table}

\noindent\textbf{Matching CFC26's density in training.}
\label{sec:cfc26-matched-density}
The density-matched row of \cref{tab:cfc26_matched} re-draws the test clips.
This experiment re-draws the training clips instead, and scores the new counter on the CFC26 Kenai test set.
It asks whether the same-year gap between the two counters comes from the density each one trains on.
We keep the 10{,}568 clips, labels, loss, budget, validation set and test set of the ADFG-11k counter and change only the sampling.
Fish per minute is binned into nine fixed bins ($0$--$0.5$, $0.5$--$1$, $1$--$2$, $2$--$3$, $3$--$5$, $5$--$8$, $8$--$12$, $12$--$20$, $>20$).
A training clip in bin $b$ is drawn with probability $p_{\text{ref}}[b] / n_{\Dataset}[b]$, where $p_{\text{ref}}[b]$ is the share of CFC26 Kenai's 951 training clips in bin $b$ and $n_{\Dataset}[b]$ is the number of \Dataset clips in bin $b$.
One epoch is 10{,}568 draws with replacement.

\begin{figure*}[t]
    \centering
    \includegraphics{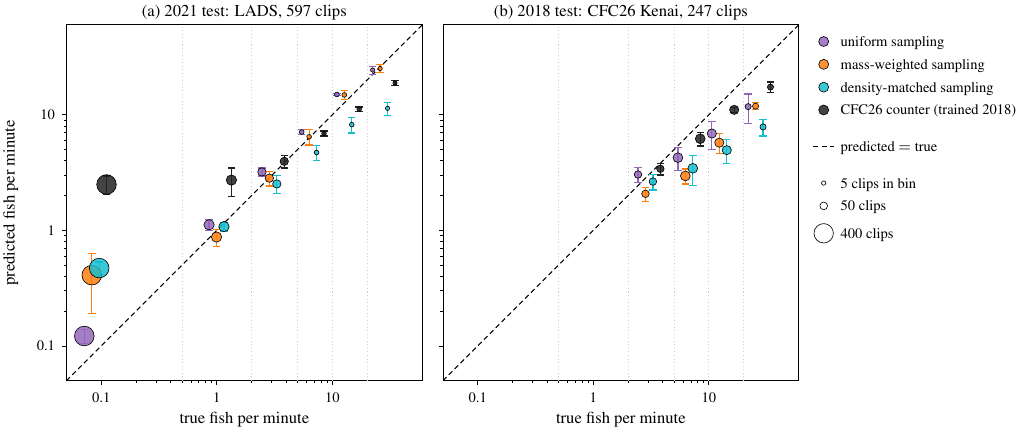}
    \caption{\textbf{Does training density explain the cross-season gap? No.}
    Predicted vs. true fish per minute for the ADFG-11k-trained counter trained with uniform, mass-weighted and density-matched sampling, and for the CFC26 counter. Dots on the dashed line are correct.
    (a) On the 2021 test set, uniform sampling stays closest to the truth on the sparse clips, which are most of the test set. Mass-weighted sampling is as close on the denser bins, density matching undercounts them, and the CFC26 counter overcounts the sparse clips by far the most.
    (b) On the 2018 test set, every \Dataset-trained counter undercounts dense clips more than the same-year CFC26 counter, and neither resampling scheme changes that.
    Details are in \cref{sec:cfc26-matched-density}.} 
    \label{fig:cfc26_density_match}
\end{figure*}

\textbf{Density matching does not reduce the cross-season gap.}
On the CFC26 Kenai test set every \Dataset-trained counter undercounts dense clips more than the same-year CFC26 counter (\cref{fig:cfc26_density_match}b).
Neither density-matched sampling nor mass sampling narrows this gap, and both score slightly worse than uniform sampling.

\begin{figure*}[t]
    \centering
    \includegraphics{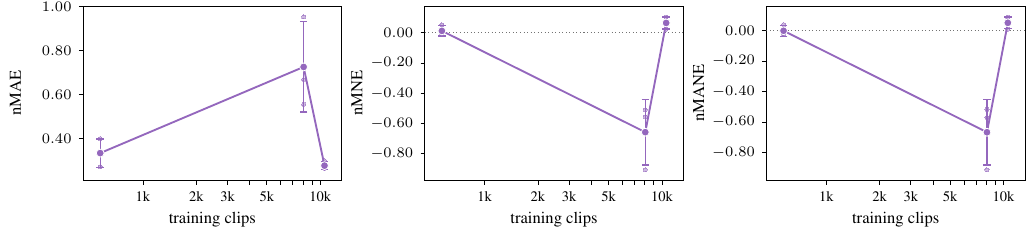}
    \caption{\textbf{Adding only the ADFG clips below the $F$-cap makes the counter miss most fish. Adding the $F$-cap clips with \Correction counts removes the undercount}.
    Test error vs. training clips (log $x$) on the three training sets of \cref{tab:label_budget}. Three seeds, bars $\pm 1$ s.d.}
    \label{fig:label_budget}
\end{figure*}

\begin{table}[t]
\centering
\footnotesize
\caption{\textbf{Adding only the ADFG clips below the $F$-cap makes the counter undercount heavily. Adding the $F$-cap clips with \Correction counts gives the lowest nMAE.}
\Dataset test set, mean $\pm$ s.d.\ over three seeds.}
\label{tab:label_budget}
\setlength{\tabcolsep}{2.5pt}
\begin{tabular}{@{}lrccc@{}}
\toprule
Training set & Clips & nMAE & nMNE & nMANE \\
\midrule
CVe-574 & 574 & \tabtwo{$0.33 \pm 0.06$} & \tabtwo{$0.01 \pm 0.03$} & \tabtwo{$0.00 \pm 0.04$} \\
\quad + non-$F$-cap & 8{,}057 & $0.73 \pm 0.20$ & $-0.66 \pm 0.22$ & $-0.67 \pm 0.22$ \\
ADFG-11k (all) & 10{,}568 & \tabtwo{$0.28 \pm 0.02$} & \tabtwo{$0.07 \pm 0.04$} & \tabtwo{$0.05 \pm 0.04$} \\
\bottomrule
\end{tabular}
\end{table}

{
\section{Training labels vs.\ upstream error}
\label{sec:label_budget_supp}
How much do more count-labelled clips help?
We train \Method on three nested subsets of the \Dataset training set and score every model on the same 597-clip test set (\cref{fig:label_budget}, \cref{tab:label_budget}).

\noindent\textbf{Training sets.}
The first set is CVe-574.
The second adds the 7{,}483 ADFG-labelled training clips that are not $F$-cap clips, so every count in it is exact (8{,}057 clips).
\textit{This second set, known non-$F$-cap clips, though is known to be more sparse than $F$-cap clips in terms of counts.}
The third is ADFG-11k, which adds the remaining 2{,}511 $F$-cap clips with their \Correction counts (10{,}568 clips).
The validation, calibration and test sets are those of the main paper.

\noindent\textbf{Recipe.}
The 8{,}057-clip set uses the ADFG-11k recipe and its optimizer budget, which is 9 epochs.
The validation set is scored every 1{,}000 steps, and training stops after 16 evaluations without an improvement in validation nMAE.

\noindent\textbf{Result.}
The ADFG clips below the $F$-cap hurt on their own, and the $F$-cap clips are what make the ADFG labels useful (\cref{tab:label_budget}).
The non-$F$-cap clips are mostly sparse (\cref{tab:count_samples}), so adding them makes the dense clips a small share of the training set.
The counter then misses most of the fish on the test clips with more than 30 fish, which hold two thirds of the test fish.
Adding the $F$-cap clips with their \Correction counts brings the dense clips back and gives the lowest error.
}

\begin{figure*}[!tp]
    \centering
    \includegraphics{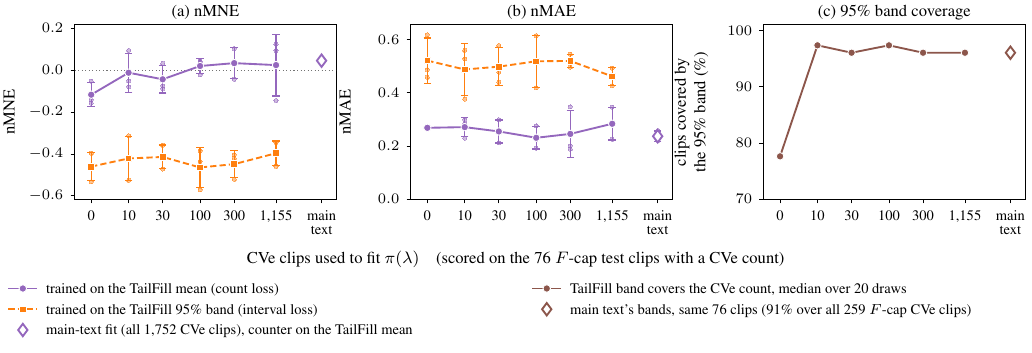}
    \caption{\textbf{Ten CVe clips calibrate \Correction as well as a thousand.}
    We trained ADFG-11k models and scored them on the 76 $F$-cap test clips in \Dataset's test set. 
    \textbf{(a,b)} We plot the number of CVe clips $\pi(\lambda)$ is fit on vs. the nMNE (a) and nMAE (b). 
    x=0 is uncalibrated ($\pi=0$).
    We train each model 3$\times$ and plot the mean and standard deviation of the runs.
    Orange are models trained with count+interval loss and purple are models trained with just the inverse-sampled mean as the target.
    \textbf{(c)} We plot the coverage of the calibration band on the 76 $F$-cap test clips. From 10 calibration clips on, the band 
    covers 96--97\% of the clips CVe counts.}
    \label{fig:calibration_budget}
\end{figure*}

\section{How many CVe clips are needed to calibrate \Correction?}
\label{sec:calibration_budget_supp}
About ten.
Beyond ten clips the counter trained on the \Correction mean stops improving, and the one trained on the band is equally poor at every budget (\cref{fig:calibration_budget}).

\noindent\textbf{Setup.}
\Correction takes two numbers from the CVe annotations, the offset spread $\sigma{=}3.25$\,s and the clustering fraction $\pi$, which rises with the crossing rate $\lambda$ (\cref{sec:fcap-correction}, \cref{sec:stats_supp}).
We hold $\sigma$ fixed and refit $\pi(\lambda)$ on $x \in \{0, 10, 30, 100, 300, 1155\}$ CVe clips, drawn at random and nested, from the 1{,}155 CVe clips outside the test set.
The main text's fit uses all 1{,}752 CVe clips.
Only clips with at least two fish enter the fit.
At $x{=}10$ and $30$ these are too few to bin by density, so $\pi$ is one pooled value ($0.84$ and $0.73$).
At $x{=}0$ there is no calibration and $\pi{=}0$, which treats all fish as independent.
For each $x$ we rebuild the \Correction count and band of the 2{,}484 $F$-cap training clips of ADFG-11k and leave every other label unchanged.
We then retrain \Method with the count loss on the mean and with the interval loss on the band (\cref{sec:ci_approaches_supp}), three seeds each.
Seeds that collapse (test nMAE above 0.8) are dropped.
We score on the 76 $F$-cap test clips with a CVe count.

\noindent\textbf{Ten clips are as good as a thousand.}
Trained on the \Correction mean, the counter has about the same net and absolute error at every $x$ from 10 up (\cref{fig:calibration_budget}a,b).
It is better than the counter trained on the $T/t_F$ label and comparable to the main text's counter.
Without calibration the counter undercounts, because the $F$-cap training labels then sum to 22\% fewer fish.

\section{Future work}
\label{sec:future_supp}
Three directions follow from the results (\cref{sec:conclusion}).

\noindent\textbf{Learn from the structure of weak labels.}
On an $F$-cap clip the ADFG count is a guaranteed lower bound, because the annotator stopped marking 40--75~cm fish after the fifth one (\cref{sec:fcap}).
Our interval loss (\cref{sec:crosscount}) uses this lower bound along with a theoretical upper bound, but it makes the counter undercount on both ADFG training sets (\cref{tab:all_results}).
How to use the definite lower bound and the fish statistics in training remains an open problem.

\noindent\textbf{Correct bias at the scale decisions are made.}
Managers act on daily, weekly and season totals, not on single clips.
When counts are summed across clips, random per-clip errors largely cancel, but a systematic overcount or undercount adds up.
From clip to season the absolute error falls sharply while the net error barely changes (\cref{fig:ladder-supervision}), so what is left at the season scale is mostly bias.
Counters could therefore be trained or corrected against daily or season totals, not only against per-clip counts.
A counter could also report a range on each total, \eg a 95\% interval on the season's upstream count, so that a manager can tell how certain it is that a target is met.

\noindent\textbf{Adapt to a new year without its labels.}
Every model we test degrades across years.
A new year changes both the cameras' conditions and how many fish pass.
With 2018 as the labeled source and 2021 as the unlabeled target, \Dataset is a testbed for unsupervised and test-time domain adaptation under joint appearance and label shift, in long, low-SNR video.

%% file: tables/all_results.tex
\begin{table*}[t]
\centering
\footnotesize
\caption{\textbf{Every counter on the 597-clip test set.} Mean $\pm$ s.d.\ over seeds
(no $\pm$ for one seed). Negative nMNE and nMANE (\cref{sec:methods-metrics}) mean a net undercount.
Numbers in \tabtwo{green} are the results of \cref{tab:baselines}.
\Cref{sec:all_results} explains the variants.
}
\label{tab:all_results}
\setlength{\tabcolsep}{4pt}
\renewcommand{\arraystretch}{0.84}
\begin{tabular}{@{}llllll@{}}
\toprule
Training set & Variant & Seeds & nMNE & nMANE & nMAE \\
\midrule
\multicolumn{6}{@{}l}{\emph{\Method, count loss}} \\
CVe-574 & exact CVe counts (\cref{tab:baselines}) & 3 & \tabtwo{0.01 $\pm$ 0.03} & \tabtwo{0.00 $\pm$ 0.04} & \tabtwo{0.33 $\pm$ 0.06} \\
CVe-574 & exact CVe counts, dense clips sampled more often & 3 & 0.14 $\pm$ 0.16 & 0.11 $\pm$ 0.15 & 0.45 $\pm$ 0.18 \\
ADFG-574 & whole-clip count, \Correction\ count on $F$-caps (\cref{tab:baselines}) & 3 & \tabtwo{-0.02 $\pm$ 0.03} & \tabtwo{-0.03 $\pm$ 0.02} & \tabtwo{0.35 $\pm$ 0.03} \\
ADFG-574 & whole-clip count, $T/t_F$ count on $F$-caps & 3 & -0.16 $\pm$ 0.01 & -0.18 $\pm$ 0.01 & 0.44 $\pm$ 0.03 \\
ADFG-574 & count up to $t_F$ ($F$ clicks on $F$-caps) & 1 & -0.15 & -0.17 & 0.32 \\
ADFG-574 & whole-clip count, $T/t_F$ count on $F$-caps, linear over log error & 1 & -0.31 & -0.32 & 0.49 \\
ADFG-574 & count up to $t_F$ ($F$ clicks on $F$-caps), later large fish as a floor & 1 & -0.09 & -0.11 & 0.47 \\
ADFG-574 & \Correction\ count on $F$-caps, dense clips sampled more often & 3 & 0.18 $\pm$ 0.08 & 0.14 $\pm$ 0.08 & 0.52 $\pm$ 0.05 \\
ADFG-11k & whole-clip count, \Correction\ count on $F$-caps (\cref{tab:baselines}) & 3 & \tabtwo{0.07 $\pm$ 0.04} & \tabtwo{0.05 $\pm$ 0.04} & \tabtwo{0.28 $\pm$ 0.02} \\
ADFG-11k & whole-clip count, $T/t_F$ count on $F$-caps & 3 & -0.04 $\pm$ 0.03 & -0.05 $\pm$ 0.03 & 0.39 $\pm$ 0.04 \\
ADFG-11k & count up to $t_F$ ($F$ clicks on $F$-caps) & 3 & -0.08 $\pm$ 0.09 & -0.09 $\pm$ 0.08 & 0.37 $\pm$ 0.12 \\
ADFG-11k & whole-clip count, $T/t_F$ count on $F$-caps, linear over log error & 1 & -0.14 & -0.15 & 0.36 \\
ADFG-11k & count up to $t_F$ ($F$ clicks on $F$-caps), later large fish as a floor & 1 & -0.13 & -0.14 & 0.44 \\
ADFG-11k & \Correction\ count on $F$-caps, dense clips sampled more often & 3 & 0.15 $\pm$ 0.07 & 0.13 $\pm$ 0.07 & 0.59 $\pm$ 0.18 \\
\midrule
\multicolumn{6}{@{}l}{\emph{\Method, count + time loss}} \\
CVe-574 & exact CVe counts, time loss on the whole clip & 3 & -0.01 $\pm$ 0.03 & -0.03 $\pm$ 0.03 & 0.37 $\pm$ 0.05 \\
ADFG-574 & count and time loss up to $t_F$ ($F$ clicks on $F$-caps) & 3 & -0.36 $\pm$ 0.20 & -0.37 $\pm$ 0.21 & 0.53 $\pm$ 0.19 \\
ADFG-574 & whole-clip count ($T/t_F$ on $F$-caps), time loss up to $t_F$ & 3 & -0.15 $\pm$ 0.05 & -0.17 $\pm$ 0.03 & 0.45 $\pm$ 0.07 \\
ADFG-574 & default, whole-clip \Correction\ count, time loss up to $t_F$ & 1 & -0.02 & -0.03 & 0.32 \\
ADFG-11k & count and time loss up to $t_F$ ($F$ clicks on $F$-caps) & 3 & -0.14 $\pm$ 0.05 & -0.15 $\pm$ 0.05 & 0.40 $\pm$ 0.08 \\
ADFG-11k & whole-clip count ($T/t_F$ on $F$-caps), time loss up to $t_F$ & 3 & -0.04 $\pm$ 0.06 & -0.05 $\pm$ 0.06 & 0.34 $\pm$ 0.06 \\
ADFG-11k & default, whole-clip \Correction\ count, time loss up to $t_F$ & 3 & 0.09 $\pm$ 0.09 & 0.08 $\pm$ 0.09 & 0.35 $\pm$ 0.02 \\
\midrule
\multicolumn{6}{@{}l}{\emph{\Method, count + $xyt$ loss}} \\
CVe-574 & exact CVe counts, $xyt$ loss on the whole clip & 3 & 0.03 $\pm$ 0.06 & 0.01 $\pm$ 0.06 & 0.35 $\pm$ 0.04 \\
ADFG-574 & count and $xyt$ loss up to $t_F$ ($F$ clicks on $F$-caps) & 3 & -0.15 $\pm$ 0.08 & -0.16 $\pm$ 0.08 & 0.31 $\pm$ 0.02 \\
ADFG-574 & whole-clip count ($T/t_F$ on $F$-caps), $xyt$ loss up to $t_F$ & 3 & -0.09 $\pm$ 0.05 & -0.11 $\pm$ 0.05 & 0.31 $\pm$ 0.03 \\
ADFG-574 & default, whole-clip \Correction\ count, $xyt$ loss up to $t_F$ & 3 & -0.04 $\pm$ 0.09 & -0.05 $\pm$ 0.09 & 0.33 $\pm$ 0.03 \\
ADFG-11k & count and $xyt$ loss up to $t_F$ ($F$ clicks on $F$-caps) & 3 & -0.09 $\pm$ 0.04 & -0.10 $\pm$ 0.04 & 0.34 $\pm$ 0.02 \\
ADFG-11k & whole-clip count ($T/t_F$ on $F$-caps), $xyt$ loss up to $t_F$ & 3 & -0.10 $\pm$ 0.11 & -0.11 $\pm$ 0.11 & 0.39 $\pm$ 0.00 \\
ADFG-11k & default, whole-clip \Correction\ count, $xyt$ loss up to $t_F$ & 3 & 0.03 $\pm$ 0.09 & 0.01 $\pm$ 0.09 & 0.24 $\pm$ 0.02 \\
ADFG-11k & as the row above, dense clips sampled more often & 2 & 0.09 $\pm$ 0.05 & 0.08 $\pm$ 0.04 & 0.33 $\pm$ 0.06 \\
\midrule
\multicolumn{6}{@{}l}{\emph{\Method, count + interval loss (band hinge instead of the count loss on $F$-caps, time loss up to $t_F$; the variant names the band)}} \\
ADFG-574 & conformal band & 3 & -0.28 $\pm$ 0.07 & -0.29 $\pm$ 0.07 & 0.43 $\pm$ 0.05 \\
ADFG-574 & flat-prior lower edge, clustered 95\% upper edge & 3 & -0.28 $\pm$ 0.14 & -0.29 $\pm$ 0.14 & 0.47 $\pm$ 0.12 \\
ADFG-11k & flat-prior Bernoulli band & 1 & -0.35 & -0.36 & 0.44 \\
ADFG-11k & Bernoulli band, MLE prior & 3 & -0.32 $\pm$ 0.08 & -0.33 $\pm$ 0.07 & 0.53 $\pm$ 0.12 \\
ADFG-11k & flat-prior lower edge, MLE-prior upper edge & 1 & -0.30 & -0.31 & 0.42 \\
ADFG-11k & flat-prior lower edge, clustered 95\% upper edge & 3 & -0.25 $\pm$ 0.03 & -0.26 $\pm$ 0.03 & 0.44 $\pm$ 0.11 \\
ADFG-11k & clustered (\Correction) band & 3 & -0.30 $\pm$ 0.13 & -0.32 $\pm$ 0.13 & 0.52 $\pm$ 0.09 \\
ADFG-11k & conformal band & 3 & -0.25 $\pm$ 0.03 & -0.26 $\pm$ 0.03 & 0.44 $\pm$ 0.06 \\
ADFG-11k & flat-prior lower edge, clustered 99.99\% upper edge & 3 & -0.29 $\pm$ 0.05 & -0.31 $\pm$ 0.05 & 0.46 $\pm$ 0.02 \\
ADFG-11k & conformal band, effective-mark direction prior & 3 & -0.37 $\pm$ 0.04 & -0.38 $\pm$ 0.03 & 0.52 $\pm$ 0.07 \\
ADFG-11k & conformal band, hinge added to the $T/t_F$ count loss & 1 & -0.19 & -0.20 & 0.38 \\
ADFG-11k & conformal band, negative-binomial likelihood & 1 & -0.23 & -0.25 & 0.42 \\
\midrule
\multicolumn{6}{@{}l}{\emph{Existing counters, with the method in the first column and its training data and prompt in the second}} \\
YOLOv5~\cite{yolov5} + ByteTrack & CFC26 boxes (Kenai-2018) & 3 & \tabtwo{0.30 $\pm$ 0.37} & \tabtwo{0.30 $\pm$ 0.37} & \tabtwo{2.17 $\pm$ 0.16} \\
CountGD~\cite{countgd} + ByteTrack & no training, exemplars, per-camera threshold & -- & \tabtwo{-0.98} & \tabtwo{-0.98} & \tabtwo{1.05} \\
CountVid~\cite{countvid} & no training, exemplars, global threshold & -- & \tabtwo{-1.00} & \tabtwo{-1.00} & \tabtwo{1.00} \\
Foreground posterior + ByteTrack & no training, per-camera threshold & -- & \tabtwo{-0.27} & \tabtwo{-0.27} & \tabtwo{0.33} \\
CountGD~\cite{countgd} + ByteTrack & no training, ``white blob'' text prompt & -- & \tabtwo{-0.97} & \tabtwo{-0.97} & \tabtwo{1.04} \\
SAM~3~\cite{sam3} + ByteTrack & CFC22 boxes (Kenai-2018), ``white blob'' text prompt & 1 & \tabtwo{-1.08} & \tabtwo{-1.22} & \tabtwo{22.95} \\
Qwen3-VL-8B~\cite{qwen3vl} & no training, text prompt in Supp.~\cref{sec:baselines_supp} & -- & \tabtwo{-1.04} & \tabtwo{-0.99} & \tabtwo{9.84} \\
Echogram counter~\cite{vanbrunt2024echogram} & CFC26 counts (Kenai-2018) & 3 & \tabtwo{-0.14 $\pm$ 0.14} & \tabtwo{-0.14 $\pm$ 0.13} & \tabtwo{0.79 $\pm$ 0.12} \\
Echogram counter~\cite{vanbrunt2024echogram} & CVe-574 counts & 3 & \tabtwo{-0.04 $\pm$ 0.04} & \tabtwo{-0.07 $\pm$ 0.03} & \tabtwo{0.35 $\pm$ 0.00} \\
Echogram counter~\cite{vanbrunt2024echogram} & CVe-574 counts, two-channel echogram & 3 & -0.08 $\pm$ 0.06 & -0.10 $\pm$ 0.06 & 0.47 $\pm$ 0.03 \\
Echogram counter~\cite{vanbrunt2024echogram} & ADFG-574 counts up to $t_F$, two-channel echogram & 3 & -0.37 $\pm$ 0.03 & -0.39 $\pm$ 0.03 & 0.57 $\pm$ 0.01 \\
Echogram counter~\cite{vanbrunt2024echogram} & ADFG-11k counts up to $t_F$, two-channel echogram & 3 & -0.43 $\pm$ 0.02 & -0.44 $\pm$ 0.02 & 0.53 $\pm$ 0.01 \\
TaRDIS~\cite{tardis} & CFC26 (2018) & 3 & \tabtwo{-0.14 $\pm$ 0.03} & \tabtwo{-0.15 $\pm$ 0.03} & \tabtwo{0.39 $\pm$ 0.02} \\
CSRNet~\cite{csrnet} density map & CVe-574 clicks & 3 & \tabtwo{0.06 $\pm$ 0.13} & \tabtwo{0.04 $\pm$ 0.12} & \tabtwo{0.41 $\pm$ 0.06} \\
CSRNet~\cite{csrnet} density map & ADFG-574 clicks & 3 & \tabtwo{-0.34 $\pm$ 0.01} & \tabtwo{-0.35 $\pm$ 0.01} & \tabtwo{0.60 $\pm$ 0.04} \\
CSRNet~\cite{csrnet} density map & ADFG-11k clicks & 3 & \tabtwo{-0.14 $\pm$ 0.09} & \tabtwo{-0.16 $\pm$ 0.09} & \tabtwo{0.50 $\pm$ 0.01} \\
CountGD~\cite{countgd} on $xt$ images & no training, streak exemplars, per-camera threshold & -- & \tabtwo{-1.01} & \tabtwo{-1.01} & \tabtwo{1.02} \\
\bottomrule
\end{tabular}
\end{table*}

%% file: tables/echogram_supp.tex
\begin{table*}[t]
\centering
\footnotesize
\caption{\textbf{Echogram models on 369 non-empty test clips.}
Full-test numbers are in \cref{tab:baselines}. Mean $\pm$ s.d.\ over three seeds.
The echogram counter's CVe-574 rows train on 371 of the 574 clips.
Uncapped ADFG adds 3{,}854 ADFG clips that did not reach the $F$-cap.}
\label{tab:echogram_supp}
\setlength{\tabcolsep}{3pt}
\begin{tabular}{@{}llrrrrrrrr@{}}
\toprule
 & & & & & \multicolumn{5}{c}{nMAE per camera} \\
\cmidrule(l){6-10}
Input & Trained on & nMNE & nMANE & nMAE & LeftNear & RightNear & Channel & LeftFar & RightFar \\
\midrule
\multicolumn{10}{@{}l}{\emph{Echogram counter~\cite{vanbrunt2024echogram}, trained on CFC26 (2018)}} \\
two-channel echogram & Kenai, counts & $-0.12 \pm 0.14$ & $-0.14 \pm 0.13$ & $0.79 \pm 0.15$ & 0.46 & 0.90 & 0.62 & 4.84 & 5.53 \\
two-channel echogram & all rivers, counts & $0.21 \pm 0.17$ & $0.13 \pm 0.15$ & $1.08 \pm 0.22$ & 0.49 & 1.30 & 0.71 & 8.69 & 10.0 \\
\midrule
\multicolumn{10}{@{}l}{\emph{TARDIS~\cite{tardis}, trained on CFC26 (2018)}} \\
TARDIS echogram & Kenai & $-0.08 \pm 0.03$ & $-0.09 \pm 0.03$ & $0.29 \pm 0.02$ & 0.16 & 0.31 & 0.21 & 1.38 & 3.67 \\
TARDIS echogram & all rivers & $-0.04 \pm 0.03$ & $-0.04 \pm 0.03$ & $0.32 \pm 0.04$ & 0.11 & 0.40 & 0.20 & 1.98 & 5.12 \\
\midrule
\multicolumn{10}{@{}l}{\emph{Echogram counter~\cite{vanbrunt2024echogram}, trained on \Dataset $yt$ images}} \\
posterior & CVe-574 & $-0.08 \pm 0.04$ & $-0.10 \pm 0.04$ & $0.30 \pm 0.03$ & 0.23 & 0.31 & 0.26 & 1.04 & 1.91 \\
raw & CVe-574 & $-0.06 \pm 0.04$ & $-0.07 \pm 0.04$ & $0.32 \pm 0.01$ & 0.17 & 0.31 & 0.37 & 1.24 & 1.77 \\
background-subtracted & CVe-574 & $-0.04 \pm 0.04$ & $-0.07 \pm 0.03$ & $0.28 \pm 0.00$ & 0.19 & 0.26 & 0.28 & 1.00 & 1.64 \\
posterior & CVe-574 + uncapped ADFG & $-0.09 \pm 0.04$ & $-0.10 \pm 0.04$ & $0.24 \pm 0.02$ & 0.21 & 0.21 & 0.22 & 0.78 & 0.93 \\
raw & CVe-574 + uncapped ADFG & $-0.10 \pm 0.02$ & $-0.11 \pm 0.02$ & $0.27 \pm 0.00$ & 0.18 & 0.23 & 0.34 & 0.79 & 0.95 \\
background-subtracted & CVe-574 + uncapped ADFG & $-0.10 \pm 0.04$ & $-0.12 \pm 0.04$ & $0.25 \pm 0.00$ & 0.21 & 0.19 & 0.26 & 0.81 & 1.10 \\
\midrule
\multicolumn{10}{@{}l}{\emph{\Method on the same clips}} \\
$xt$ and $yt$ posterior & CVe-574 & $-0.06 \pm 0.02$ & $-0.07 \pm 0.02$ & $0.25 \pm 0.07$ & 0.16 & 0.21 & 0.34 & 0.65 & 0.79 \\
$xt$ and $yt$ posterior & ADFG-574 & $-0.22 \pm 0.04$ & $-0.23 \pm 0.04$ & $0.38 \pm 0.02$ & 0.28 & 0.32 & 0.50 & 0.87 & 0.80 \\
$xt$ and $yt$ posterior & ADFG-11k & $-0.10 \pm 0.05$ & $-0.11 \pm 0.05$ & $0.33 \pm 0.02$ & 0.23 & 0.33 & 0.40 & 0.72 & 0.81 \\
\bottomrule
\end{tabular}
\end{table*}

%% file: tables/backbone_ablation.tex
\begin{table*}[t]
\centering
\footnotesize

\caption{\textbf{Convolutional backbones lead at 574 clips, no variant is better than the CNN overall, and every variant undercounts when trained on ADFG-574 counts and with interval supervision on ADFG-11k.}
nMAE (top) and nMANE (bottom) on the test set, one run per entry at seed~1. Brackets give the CNN's mean over seeds.
The count+frame and count+interval CNN runs share the variants' settings, so their means are not the default rows of \cref{tab:all_results}.
The bracketed means in \tabtwo{green} are the \Method results of \cref{tab:baselines}.}
\label{tab:backbone_ablation}
\setlength{\tabcolsep}{4pt}
\begin{tabular}{@{}llrrrrrrr@{}}
\toprule
Training set & Supervision & CNN & ViT 1M & ViT-S & ViT-S DINOv2 & ConvNeXt & CNN concat & CNN height-stacked \\
\midrule
\multicolumn{9}{@{}l}{\emph{nMAE}} \\
CVe-574 & count & 0.33 \tabtwo{[0.33]} & 0.46 & 0.90 & 0.60 & 0.36 & 0.35 & 0.48 \\
ADFG-574 & count & 0.32 \tabtwo{[0.35]} & 0.53 & 0.77 & 0.54 & 0.37 & 0.40 & 0.54 \\
ADFG-11k & count & 0.27 \tabtwo{[0.28]} & 0.31 & 0.89 & 0.41 & 0.47 & 0.32 & 0.38 \\
CVe-574 & count+frame & 0.39 [0.44] & 0.47 & 0.57 & 0.49 & 0.32 & 0.37 & 0.46 \\
ADFG-574 & count+frame & 0.30 [0.41] & 0.44 & 0.77 & 0.61 & 0.41 & 0.45 & 0.38 \\
ADFG-11k & count+frame & 0.33 [0.34] & 0.48 & 0.53 & 0.44 & 0.52 & 0.36 & 0.31 \\
ADFG-574 & count+interval & 0.43 [0.40] & 0.46 & 0.72 & 0.56 & 0.40 & 0.41 & 0.47 \\
ADFG-11k & count+interval & 0.42 [0.44] & 0.45 & 0.54 & 0.43 & 0.54 & 0.50 & 0.41 \\
\midrule
\multicolumn{9}{@{}l}{\emph{nMANE}} \\
CVe-574 & count & 0.04 \tabtwo{[0.00]} & -0.03 & 0.15 & 0.29 & 0.02 & 0.02 & 0.15 \\
ADFG-574 & count & -0.02 \tabtwo{[-0.03]} & -0.05 & -0.39 & -0.32 & -0.20 & -0.13 & -0.10 \\
ADFG-11k & count & 0.06 \tabtwo{[0.05]} & -0.06 & -0.33 & 0.10 & 0.03 & 0.01 & -0.09 \\
CVe-574 & count+frame & -0.12 [0.01] & 0.15 & -0.04 & 0.01 & -0.01 & 0.01 & -0.03 \\
ADFG-574 & count+frame & -0.09 [-0.09] & -0.10 & -0.25 & -0.19 & -0.21 & -0.16 & -0.08 \\
ADFG-11k & count+frame & -0.12 [-0.05] & 0.02 & 0.16 & 0.05 & -0.06 & -0.19 & -0.06 \\
ADFG-574 & count+interval & -0.09 [-0.14] & 0.06 & -0.09 & -0.24 & -0.05 & -0.11 & -0.04 \\
ADFG-11k & count+interval & -0.29 [-0.26] & -0.25 & -0.27 & -0.28 & -0.41 & -0.33 & -0.22 \\
\bottomrule
\end{tabular}
\end{table*}